\documentclass[11pt]{article}

\usepackage[final]{acl}
\usepackage{subfigure}
\usepackage[table]{xcolor}

\usepackage{times}
\usepackage{latexsym}

\usepackage[T1]{fontenc}

\usepackage[utf8]{inputenc}

\usepackage{microtype}

\usepackage{inconsolata}

\usepackage{graphicx}

\usepackage{tcolorbox}

\newtcolorbox{PromptBox}[1]{
	colback=gray!5,
	colframe=black!75,
	fonttitle=\bfseries,
	title={#1},
	boxrule=0.5mm,
	arc=2mm,
	before skip=10pt,
	after skip=10pt
}
\tcbuselibrary{skins}
\title{BAEmpEval: A Framework for Probing Large Audio Language Models on Multidimensional Empathetic Response Assessment}

\author{
	\textbf{Jingxi Liang\textsuperscript{1,*}} \quad
	\textbf{Pengze Guo\textsuperscript{1,*}} \quad
	\textbf{Zhiwen Xie\textsuperscript{1,2,$\dagger$}} \\
	\textbf{Qifeng Wang\textsuperscript{1}} \quad
	\textbf{Yujia Huo\textsuperscript{3,$\dagger$}} \quad
	\textbf{Derek F. Wong\textsuperscript{1,$\dagger$}}
	\\[2mm]
	\textsuperscript{1}NLP$^2$CT Lab, Department of Artificial Intelligence, University of Macau\\
	\textsuperscript{2}School of Computer Science, Central China Normal University \\
	\textsuperscript{3}School of Data Science and Information Engineering, \\
	Guizhou Minzu University, Guizhou, China \\
	\texttt{nlp2ct.\{jingxi1,pengze,qifeng\}@gmail.com} \\
	\texttt{zwxie@ccnu.edu.cn, huo.yujia@gzmu.edu.cn, derekfw@um.edu.mo}
}

\begin{document}
\maketitle

\begingroup
\renewcommand{\thefootnote}{}
\footnotetext{
	\textsuperscript{*}Equal contribution.
	\qquad
	\textsuperscript{$\dagger$}Corresponding author.
}
\endgroup

\begin{abstract}
Large Audio Language Models (LALMs) are increasingly applied in affective and conversational AI, yet their ability to align with human empathetic judgments in spoken dialogue remains poorly understood. We introduce \textbf{BAEmpEval}, a multimodal evaluation framework for analyzing empathetic response judgment in instruction-following LALMs under subjective conversational settings. The framework contains 5,436 dialogue pairs collected from three speech sources, where models evaluate listener responses across six fine-grained dimensions spanning both vocal perception (Vocal Warmth, Perceived Genuineness, Prosodic Attunement) and conversational response strategies (Exploration, Interpretation, Emotional Reaction). Experiments reveal a challenging setting: experiments across recent LALMs reveal uneven alignment with human relational judgments across empathy dimensions and speech conditions. Our findings suggest that empathetic response judgment remains a challenging multidimensional perceptual task for current LALMs and highlight the importance of evaluation frameworks that account for subjective relational variability. We release benchmark annotations, source identifiers, and evaluation code to support future research in human-centric AI.\footnote{Link to the dataset: \url{https://github.com/NLP2CT/BaeEmpEval}}
\end{abstract}

\section{Introduction}

\begin{figure}[h]
	\centering
	\includegraphics[width=\linewidth]{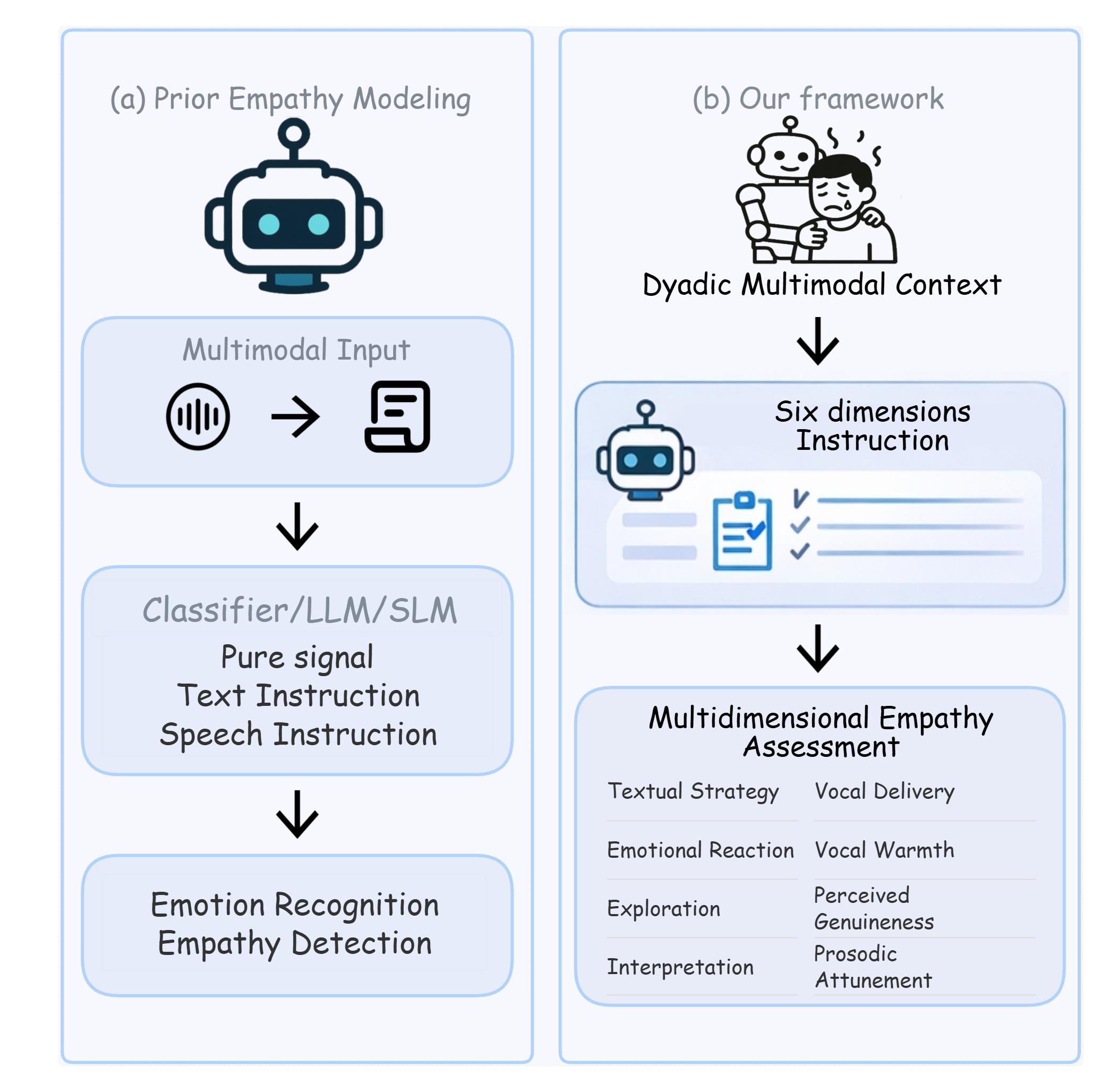}
	\caption{Comparison of previous empathy evaluation formulations and our six-dimensional listener-response assessment framework. BAEmpEval decomposes empathetic response judgment into three vocal-delivery dimensions --- Vocal Warmth, Perceived Genuineness, and Prosodic Attunement --- and three conversational dimensions --- Emotional Reaction, Exploration, and Interpretation.}
	\label{fig:introduction}
\end{figure}

Large Audio Language Models (LALMs) are rapidly improving in spoken dialogue understanding, multimodal interaction, and audio-based reasoning \cite{wang-etal-2025-audiobench,cui-etal-2025-voxeval,yang-etal-2024-air}. As these systems become increasingly integrated into conversational assistants, social agents, and spoken support applications, an important open question is whether they can reliably judge empathetic listener responses in spoken interaction. Unlike text-only settings, spoken empathetic responses are shaped not only by lexical content, but also by vocal delivery cues such as prosody, pacing, tone, and emotional regulation \cite{Natale1978,Welkowitz1973}.

Existing empathy evaluation settings commonly operationalize empathy through holistic response scores, affective labels, or text-centered conversational evaluation \cite{sharma2020computational,xie-etal-2024-scoring,luo2026aeqbenchmeasuringempathyomnimodal}. However, listener responses may express supportive behavior through multiple distinct conversational and vocal properties. As illustrated in Figure~\ref{fig:introduction}, responses with similar overall empathetic impressions may differ substantially in warmth, emotional acknowledgment, interpretive engagement, or prosodic attunement. Consequently, coarse-grained empathy labels provide limited visibility into how LALMs judge different perceptual and conversational aspects of spoken listener behavior.

Empathetic listener-response judgment is also inherently subjective. Perceptual attributes such as warmth, sincerity, or emotional attunement may admit multiple plausible interpretations across annotators, particularly in spoken interaction where vocal delivery can alter perceived intent. Prior work in subjective speech perception suggests that annotator disagreement may reflect meaningful perceptual variation rather than simple annotation noise \cite{chou2025minority}. Empathetic response evaluation should therefore be treated as an ambiguity-sensitive perceptual judgment task rather than a fully deterministic classification problem.

To study how LALMs behave under these ambiguity-sensitive conditions, we introduce \textbf{BAEmpEval}, a framework for behavioral evaluation of empathetic listener-response judgment in spoken dialogue. Rather than treating empathy as a single global construct, BAEmpEval decomposes listener-response evaluation into six fine-grained dimensions spanning Vocal Delivery --- Vocal Warmth, Perceived Genuineness, and Prosodic Attunement --- and Conversational Behavior --- Emotional Reaction, Exploration, and Interpretation. The framework contains 5,436 multimodal dialogue-response pairs collected from real-world, scripted, and synthetic speech settings, together with a human-validated gold subset designed for ambiguity-aware evaluation. Example annotations from multiple sources are shown in Table~\ref{tab:annotation_examples}.

\begin{table*}[ht]
	\centering
	\small
	\begin{tabular}{p{1.6cm} p{7.4cm} p{2.0cm} p{3.0cm}}
		\hline
		\textbf{Source} & \textbf{Dialogue Example} & \textbf{Annotations (0–2)} & \textbf{Explanation} \\
		\hline
		
		\textbf{MESC} &
		\textbf{Listener:} ``You wanna write everybody's story for them?'' \newline
		\textbf{Speaker:} ``I really think I'd be a shitty writer. I'd want to give everybody a happy ending.'' \newline
		\textbf{Listener:} ``Paul, I'm very sorry about your patient.'' 
		& E:2 Ex:0 I:1 \newline G:2 P:0 W:2
		& Sympathetic text, warm, emotionally congruent delivery, but lacks exploration; flat prosody.\\
		
		\hline
		
		\textbf{Anno-MI} &
		\textbf{Listener:} ``Do you have a plan as to where you might want to go?'' \newline
		\textbf{Speaker:} ``Um, I'm not sure.'' \newline
		\textbf{Listener:} ``So, kind of keeping your options open.'' 
		& E:0 Ex:0 I:1 \newline G:1 P:2 W:1
		& Paraphrases uncertainty; neutral prosody, but no emotional engagement. \\
		
		\hline
		
		\textbf{AvaMERG} &
		\textbf{Listener:} ``Did you call the police?'' \newline
		\textbf{Speaker:} ``No but if it happens again I will. I ordered a camera for my porch. I couldnt get any sleep that night.'' \newline
		\textbf{Listener:} ``Do you live in a house or an apartment?'' 
		& E:0 Ex:1 I:0 \newline G:1 P:1 W:0
		& Factual clarification, detached, minimally expressive delivery and warmth.\\
		
		\hline
	\end{tabular}
	
	\caption{Example annotated responses from three dataset sources. Each listener response is evaluated on six empathy dimensions (0–2 scale). E=Emotional Reaction, Ex=Exploration, I=Interpretation, G=Perceived Genuineness, P=Prosodic Attunement, W=Vocal Warmth.}
	\label{tab:annotation_examples}
\end{table*}

Using this framework, we evaluate recent frontier and open-source LALMs under zero-shot multimodal conversational settings. Our experiments reveal substantial variation in empathetic judgment capability across current systems. Stronger multimodal models exhibit meaningful sensitivity toward several vocal-delivery dimensions, while conversational dimensions requiring contextual interpretation remain substantially more difficult. Models also overpredict supportive or highly empathetic judgments, suggesting persistent calibration biases toward socially positive interpretations.

Our contributions are threefold. We introduce \textbf{BAEmpEval}, a behavioral framework for evaluating LALM judgments of empathetic listener responses across six vocal and conversational dimensions. We release a reproducible benchmark of 5,436 real-world, scripted, and synthetic dialogue-response pairs, including a 1,007-sample human-validated gold subset. Experiments across recent LALMs reveal substantial differences in human alignment, score calibration, and sensitivity to speech conditions and annotation ambiguity.

\begin{table*}[t]
	\centering
	\small
	\begin{tabular}{lccccc}
		\hline
		\textbf{Framework} & \textbf{Modality} & \textbf{Scale} & \textbf{Dataset Size} & \textbf{Dimensions} & \textbf{Judgments} \\
		\hline
		
		Epitome \cite{sharma2020computational}
		& Text
		& 0--2
		& 10,143
		& 3 
		& 30k \\
		
		MEDIC \cite{zhouanzhu2023medicmultimodalempathydataset}
		& Video+Text
		& 0--2
		& 771
		& 3 
		& 2,313 \\
		
		EMPSPEECH \cite{srikanth-etal-2025-mixed}
		& Video
		& 0--1
		& 1,718
		& 1 
		& 1,718 \\
		
		SpeechEmpathy \cite{chen2024detecting}
		& Speech
		& 0--1
		& 346
		& 1 
		& 346 \\
		
		\textbf{BAEmpEval (Ours)}
		& Speech+Text
		& 0--2
		& 1,007 + 5,436 silver
		& 6 
		& 6,042 \\
		
		\hline
	\end{tabular}
	
	\caption{
		\textbf{BAEmpEval in context.}
		Existing empathy benchmarks typically focus on either conversational behavior or coarse affective perception. BAEmpEval jointly evaluates conversational and vocal empathetic judgment across six dimensions. The benchmark contains 1,007 gold interactions annotated across six perceptual dimensions (6,000 total judgments), together with 5,436 silver-annotated samples.
	}
	
	\label{tab:comparison}
\end{table*}
\section{Empathetic Response Judgment}

BAEmpEval evaluates how Large Audio Language Models (LALMs) judge spoken empathetic listener responses under multimodal conversational settings. Rather than treating empathy as a single holistic score, it evaluates complementary conversational and vocal dimensions. We use \textit{behavioral evaluation} to denote observable model judgments and their alignment with human annotations, without assuming genuine empathy, emotional experience, or human-like internal understanding.

\subsection{Empathy Perception and Generation}

Empathy perception and empathy generation represent related but distinct capabilities. Generation-oriented evaluation asks whether a model can produce an appropriate empathetic response, whereas perception-oriented evaluation asks whether a model can recognize and differentiate the qualities that make an existing response more or less empathetic. BAEmpEval focuses on the latter.

We do not assume that strong empathy perception necessarily implies strong empathetic generation, nor that a model capable of producing empathetic responses will necessarily provide well-calibrated judgments of empathy. Establishing the relationship between these two capabilities remains an open empirical question. We therefore isolate perception as an independently measurable capability before studying how it interacts with generation.

This perception-oriented formulation also has value beyond diagnostic benchmarking. Reliable empathetic response judgment may support automatic evaluation of spoken dialogue systems, scalable annotation of multimodal conversational data, and calibration of automatically generated labels. More broadly, BAEmpEval provides a controlled setting for future studies investigating whether improving models' sensitivity to empathetic qualities leads to better empathetic response generation.

\subsection{Empathetic Response Dimension Design}

Existing empathy evaluation frameworks often capture only part of spoken empathetic interaction. Text-based approaches primarily evaluate supportive conversational behaviors expressed through language \cite{sharma2020computational}, while speech- and video-based settings frequently reduce empathy to coarse affective or binary judgments \cite{chen2024detecting,srikanth-etal-2025-mixed}. Consequently, existing formulations provide limited visibility into how models judge distinct conversational and vocal properties of spoken listener responses. BAEmpEval extends response-centered empathy evaluation into spoken multimodal interaction through six dimensions spanning \textit{vocal delivery} and \textit{conversational behavior}. These dimensions are not intended to constitute an exhaustive taxonomy of human empathy. Rather, they provide an interpretable operationalization of spoken empathetic response perception that combines established conversational empathy strategies with relational qualities of vocal delivery.

\paragraph{Vocal dimensions.}
Our vocal dimensions are motivated by person-centered therapy principles \cite{Rogers1957}, which emphasize warmth, genuineness, and empathic attunement as central relational qualities of supportive communication. Prior work further shows that listeners rely on paralinguistic cues to infer warmth, attentiveness, and interpersonal engagement \cite{Natale1978,Welkowitz1973}, while authentic and acted emotional speech can produce different perceptual impressions \cite{drolet-etal-2012-authenticity}. Based on these principles, BAEmpEval evaluates three vocal dimensions. \textbf{Vocal Warmth} captures whether the delivery is perceived as emotionally supportive, comforting, or cold and detached. \textbf{Perceived Genuineness} captures whether the response sounds sincere and emotionally congruent rather than performative, sarcastic, or artificial. \textbf{Prosodic Attunement} captures whether pacing, intonation, expressiveness, and other aspects of delivery are perceived as appropriate to the conversational context. Importantly, Prosodic Attunement does not require explicit acoustic matching between the speaker and listener. These vocal dimensions should be interpreted as human-perceptual relational constructs, rather than independent acoustic primitives. Perceived warmth or genuineness may therefore be influenced jointly by prosody, lexical content, speaker characteristics, speech naturalness, recording conditions, and conversational context. Such influences are not necessarily annotation errors because they may themselves contribute to human perception of the response. Accordingly, BAEmpEval does not attempt to causally isolate individual acoustic cues; instead, it evaluates whether LALM judgments align with holistic human perception under realistic multimodal conditions.

\paragraph{Conversational dimensions.}
For conversational behavior, we adopt the established framework of \cite{sharma2020computational}, consisting of \textbf{Exploration}, \textbf{Interpretation}, and \textbf{Emotional Reaction}. Exploration captures whether the listener actively investigates the speaker's situation or emotional state; Interpretation captures whether the response demonstrates understanding or reflection of the speaker's experience; and Emotional Reaction captures whether the listener explicitly or implicitly acknowledges the speaker's emotional state. The six dimensions are evaluated independently rather than combined into a single additive empathy score. A response may, for example, be vocally warm while offering little exploration, or demonstrate strong interpretation while sounding emotionally detached. This multidimensional formulation therefore enables analysis of which specific aspects of spoken empathetic behavior current LALMs can or cannot reliably judge. Detailed operational definitions, annotation instructions, and score-level criteria (0--2) for all six dimensions are provided in Appendix~\ref{app:guideline}.

\subsection{Annotation and Measurement Design}

Spoken empathetic listener-response judgment is inherently subjective, particularly for perceptual properties such as warmth, genuineness, and prosodic attunement. Different annotators may interpret the same response differently because of variation in perceived sincerity, conversational appropriateness, or vocal delivery. Prior work in subjective speech perception further suggests that disagreement may reflect meaningful listener-dependent variation rather than purely erroneous labeling \cite{chou2025minority}. BAEmpEval treats empathetic response judgment as an ambiguity-sensitive perceptual evaluation task rather than a fully deterministic classification problem.

To support consistent comparison across conversational and vocal dimensions, we adopt a shared three-level ordinal scale (0--2). Binary labels cannot distinguish intermediate or ambiguous response behaviors, whereas substantially finer-grained scales may introduce distinctions that annotators cannot reliably separate, particularly for perceptual dimensions such as genuineness \cite{kolden2019congruence}. Table~\ref{tab:comparison} situates BAEmpEval relative to existing empathy evaluation frameworks. We report both Exact Accuracy and Within-1 ($\pm1$) Accuracy. Exact Accuracy evaluates whether model predictions match the majority human judgment at the same ordinal level, while Within-1 Accuracy measures whether predictions remain within a neighboring category under a more tolerant ordinal criterion. However, Within-1 is not intended to serve as a standalone measure of model quality. On a three-point scale, high Within-1 scores can be obtained even by models whose predictions collapse toward a dominant category. We therefore interpret it jointly with Exact Accuracy, prediction distributions, score-conditioned confusion matrices, and ambiguity-aware analyses. Human Within-1 agreement exceeds 90\% across all dimensions (Appendix~\ref{app:annotation}), indicating that most human disagreement occurs between adjacent categories rather than incompatible interpretations.

\subsection{Ambiguity-Aware Evaluation}

Rather than reducing the three human annotations to majority labels alone, BAEmpEval retains their disagreement patterns and categorizes samples into four ambiguity situations. \textbf{Full Consensus} refers to cases where all annotators assign the same label. \textbf{Adjacent Deviation} captures disagreement restricted to neighboring ordinal labels (e.g., 2-2-1), reflecting mild category-boundary uncertainty. \textbf{Polarized Deviation} refers to cases containing distant disagreement (e.g., 2-2-0), indicating stronger interpretive divergence. Finally, \textbf{Non Consensus} describes cases where all three annotators assign different labels (e.g., 0-1-2), suggesting substantially different interpretations. These categories do not redefine the benchmark ground truth; majority voting remains the standardized reference used for aggregate model comparison. Instead, they contextualize model performance according to the degree and form of human uncertainty. This allows us to distinguish model errors on relatively unambiguous examples from disagreements arising in cases where human listeners themselves differ, rather than treating all annotation variability uniformly as noise.
\section{Dataset Construction}
\begin{table}[t]
	\centering
     \small
	\begin{tabular}{lccc}
		\hline
		\textbf{Dim.} & \textbf{R1--R2} & \textbf{R1--R3} & \textbf{R2--R3} \\
		\hline
		
		VW   & 0.330 & 0.656 & 0.512 \\
		PG   & 0.380 & 0.645 & 0.466 \\
		PA   & 0.435 & 0.587 & 0.653 \\
		ER   & 0.670 & 0.836 & 0.757 \\
		EX   & 0.761 & 0.870 & 0.840 \\
		INT  & 0.662 & 0.791 & 0.791 \\
		
		\hline
	\end{tabular}
	\caption{Pairwise Quadratic Weighted Kappa (QWK) across the full annotation set. Abbreviations: VW = Vocal Warmth, PG = Perceived Genuineness, PA = Prosodic Attunement, ER = Emotional Reaction, EX = Exploration, INT = Interpretation.}
	\label{tab:qwk_fullset}
\end{table}

\begin{figure*}
	\centering
	\includegraphics[width=1\linewidth]{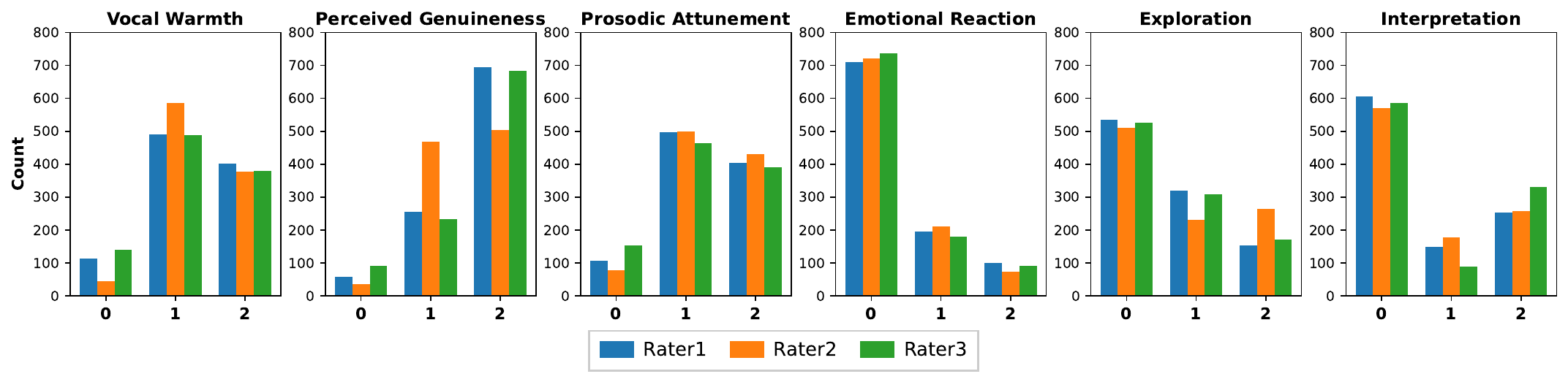}
	\caption{Distribution of human ratings in the gold subset of BAEmpEval across the six empathy dimensions. Ratings are annotated on a three-point ordinal scale (0–2). The distributions differ markedly across dimensions, reflecting behaviors in natural multimodal interactions.}
	\label{fig:datadistributionanalysislabeldistribution}
\end{figure*}

\subsection{Task Formulation}

We formulate empathetic response judgment as a turn-level multimodal ordinal prediction task on the listener response. For each dialogue turn, the model receives (i) preceding dialogue context as text, (ii) the listener's textual response, and (iii) listener-response audio, and predicts ordinal scores (0--2) on six empathetic response dimensions.

The framework is designed to probe perceptual properties of the listener response rather than full dyadic interaction modeling. While some dimensions (e.g., Vocal Warmth, Perceived Genuineness) are largely judgeable from the response itself, others (e.g., Exploration, Interpretation) require conversational context. We therefore provide textual context while treating the listener response as the primary analysis target. Providing both listener text and audio prevents conversational-strategy judgments from being dominated by transcription errors while enabling evaluation of vocal delivery.

Speaker context is provided as text only in the primary setting. Current LALM interfaces provide limited standardized support for multi-speaker audio conditioning, and exploratory sequential-audio prompting produced inconsistent speaker attribution across models. We therefore exclude speaker audio from the primary setting to maintain comparable conditions across model families. Speaker-audio analyses are reported in Appendix~\ref{app:calibrator}.

\subsection{Dataset Construction}

\paragraph{Dataset Sources.}
To evaluate empathetic response judgment across diverse conversational and acoustic conditions, we construct BAEmpEval using three complementary spoken-dialogue settings. First, we use real-world motivational interviewing conversations from Anno-MI \cite{wu-etal-2022-annomi}, a counseling corpus widely used in empathy-related research \cite{kumar-etal-2024-unlocking,cohen-etal-2024-motivational,kim-etal-2025-kmi}. Anno-MI serves as the primary conversational source due to its relatively natural listener-support interactions and clinically grounded conversational structure. Second, we incorporate scripted therapeutic dialogue from MESC \cite{chu-etal-2025-towards}. Third, we use the synthetic training split released for the AvaMERG Challenge \cite{zhang2025towardsmultimodalempathetic}, derived from EmpatheticDialogues \cite{rashkin-etal-2019-towards}. Its TTS-generated speech provides a complementary condition for examining model behavior under reduced vocal naturalness. Together, these datasets provide variation in conversational realism, speaking style, and acoustic naturalness while remaining centered on supportive listener-response evaluation.

\paragraph{Data Selection.}
All samples are drawn from previously released research resources rather than newly collected conversations. For Anno-MI, we retain interactions spanning both higher- and lower-quality listener behavior. For MESC, we filter heavily dramatized or sensitive scenarios outside the intended scope of ordinary supportive interaction. For AvaMERG, we retain samples from the synthetic challenge training split with valid listener audio. Across all sources, samples with missing, inconsistent, or unusable audio are removed before annotation and evaluation. Because the resulting data remain empathy-oriented rather than class-balanced, we complement aggregate accuracy with prediction-distribution, class-conditional, and ambiguity-aware analyses. To support reproducibility, the exact sample list used in BAEmpEval, together with source identifiers and filtering metadata, will be released in our public repository.

\subsection{Annotation Methodology}

\begin{table}
	\centering
	\small
	\begin{tabular}{lccc}
		\hline
		\textbf{Statistic} & \textbf{Anno-MI} & \textbf{MESC} & \textbf{AvaMERG} \\
		\hline
		Silver & 3,858 & 733 & 845 \\
		Gold & 627 & 132 & 248 \\
		$\sigma F_0$ (Hz) & 69.9 (57.9) & 47.7 (37.9) & 39.7 (42.8) \\
		\hline
	\end{tabular}
	\caption{Dataset composition and annotation statistics. Silver annotations were generated by Gemini-2.5-Pro; the gold subset was independently annotated by three researchers. Within-utterance pitch variability ($\sigma F_0$) summarizes prosodic variability across datasets; values are reported as Gold (Silver).}
	\label{table:dataset-stats}
\end{table}

Three researchers with experience in affective computing and conversational AI independently annotated the human-validated gold subset following structured calibration involving guideline study, pilot annotation, disagreement discussion, and iterative refinement. The dimensions concern perceived properties of listener responses rather than therapeutic effectiveness or clinical diagnosis. The resulting gold subset contains 1,007 spoken dialogue-response pairs with listener audio, corresponding to 18,126 individual dimension-level judgments. Pairwise agreement is generally stronger for conversational dimensions than for the more subjective vocal dimensions, while human Within-1 agreement exceeds 90\% across all dimensions (Appendix~\ref{app:annotation}), indicating that most disagreements occur between neighboring categories. Inter-dimension Spearman correlations suggest related but non-redundant constructs: among majority-vote labels, the three vocal dimensions are moderately correlated ($\rho=.46$--$.58$), whereas correlations between vocal and conversational dimensions are weaker ($\rho=-.18$--$.32$; Appendix~\ref{app:dataset_stats}). Three annotators provide a practical compromise between benchmark scale and multimodal annotation cost. We therefore retain individual ratings and separately analyze consensus and disagreement patterns rather than treating majority vote as absolute ground truth; larger annotator pools remain for future work.
\paragraph{Silver Annotation.}
To support larger-scale behavioral analysis, we additionally generate silver annotations for all 5,436 dialogue turns using Gemini-2.5-Pro~\cite{comanici2025gemini25pushingfrontier}. Gemini was selected because it showed comparatively stable multidimensional scoring and strong agreement with human annotators on the gold subset.

The silver annotations are not intended to replace human ground truth. Instead, Gemini provides scalable paired scores and rationales that can serve as an initial annotation layer for later human inspection and correction. The gold subset remains the primary evaluation reference, while the silver set supports large-scale behavioral analysis and future annotation expansion. Human--Gemini agreement, label distributions, and inter-dimension correlations are reported in Appendix~\ref{app:annotation}.

\subsection{Evaluation Metrics}

Model predictions are evaluated primarily against majority-vote labels derived from the gold annotations. Majority voting provides a reference for aggregate comparison, while individual annotations are retained for ambiguity-aware analysis.

\paragraph{Exact Accuracy.}
Measures the proportion of predictions that exactly match the majority-vote label:

\[
\mathbf{Acc}_{exact}^{(k)}=
\frac{1}{N}
\sum_{i=1}^{N}
\mathbf{1}\big(\hat{y}_i^{(k)} = y_i^{(k)}\big),
\]

where \(y_i^{(k)} \in \{0,1,2\}\) denotes the gold score for instance \(i\) on empathy dimension \(k\), \(\hat{y}_i^{(k)}\) is the corresponding model prediction, and \(\mathbf{1}(\cdot)\) is the indicator function.

\paragraph{Within-1 (One-Point-Off) Accuracy.}
Because the empathy scale is ordinal and neighboring categories may represent perceptually similar judgments, we additionally report Within-1 Accuracy:

\[
\mathbf{Acc}_{\pm 1}^{(k)} =
\frac{1}{N}
\sum_{i=1}^{N}
\mathbf{1}\left(|\hat{y}_i^{(k)} - y_i^{(k)}| \le 1\right).
\]

Within-1 is interpreted as a complementary measure of ordinal proximity rather than a standalone performance metric. On a three-point scale it is permissive: when the gold label is 1, every possible prediction falls within one point, while for labels 0 or 2, two of three predictions do so. Its expected random performance depends on the label distribution.

\paragraph{Complementary Metric Interpretation.}
Exact Accuracy captures strict agreement, whereas Within-1 captures broader ordinal proximity. We therefore interpret both jointly with prediction distributions,
score-conditioned confusion matrices (Appendix~\ref{app:confusion_matrices}),
and ambiguity-aware analyses, distinguishing genuine score discrimination
from performance driven by label imbalance, prediction collapse, or human
uncertainty. Together they reveal whether apparently strong aggregate performance reflects genuine discrimination among empathy levels or instead arises from label imbalance, prediction collapse, or human uncertainty.

\begin{figure*}[]
	\centering
	\small
	\includegraphics[width=1\linewidth]{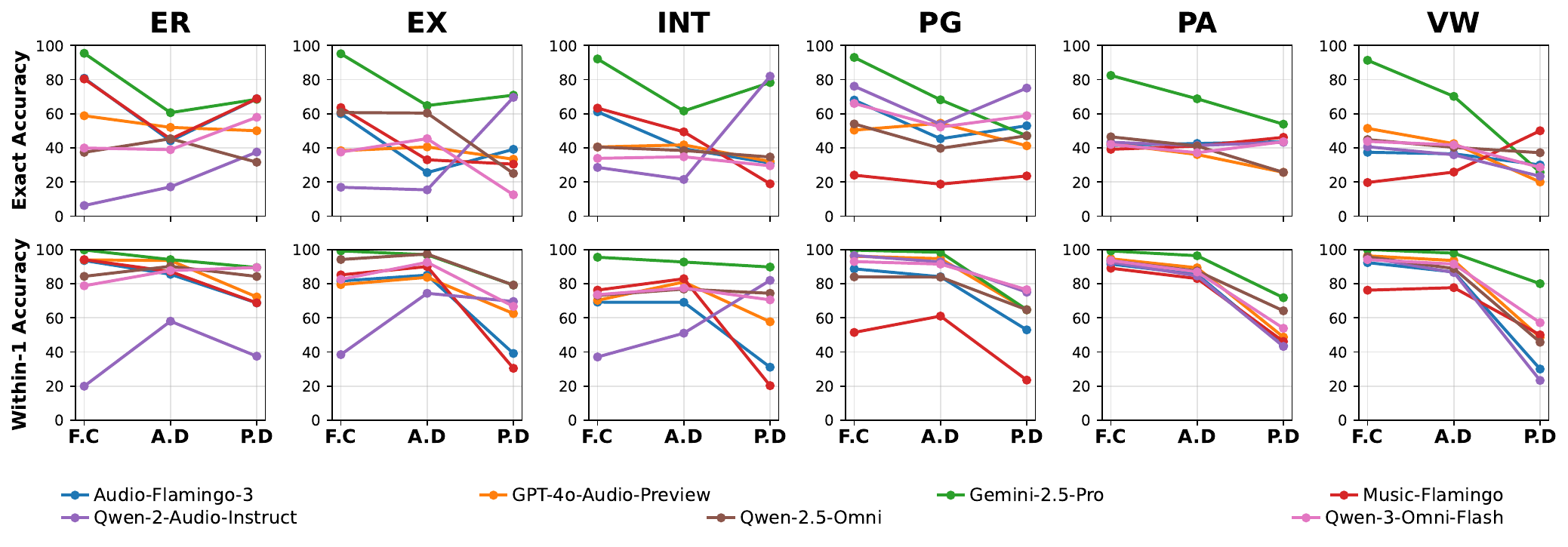}
	\caption{Models prediction trends across 3 ambiguity situation on six empathy dimensions. Each point corresponds to one evaluation dimension, and values indicate dimension-wise exact accuracy or within-one accuracy. VW = Vocal Warmth, PG = Perceived Genuineness, PA = Prosodic Attunement, ER = Emotional Reaction, EX = Exploration, and INT = Interpretation.}
	\label{fig:ambiguity_trajectory}
\end{figure*}

\begin{table*}[ht]
	\centering
	\small
	
	\resizebox{\textwidth}{!}{
		\begin{tabular}{lcccccccccccc}
			\hline
			
			& \multicolumn{2}{c}{\textbf{Emotion}}
			& \multicolumn{2}{c}{\textbf{Exploration}}
			& \multicolumn{2}{c}{\textbf{Interpretation}}
			& \multicolumn{2}{c}{\textbf{Genuine}}
			& \multicolumn{2}{c}{\textbf{Prosody}}
			& \multicolumn{2}{c}{\textbf{Warmth}} \\
			
			\cline{2-13}
			
			\textbf{Model}
			& \textbf{E} & \textbf{W1}
			& \textbf{E} & \textbf{W1}
			& \textbf{E} & \textbf{W1}
			& \textbf{E} & \textbf{W1}
			& \textbf{E} & \textbf{W1}
			& \textbf{E} & \textbf{W1} \\
			
			\hline
			
			AudioFlamingo
			& 72.8 & 91.6
			& 52.1 & 81.3
			& 53.3 & 67.2
			& 56.9 & 86.3
			& 41.1 & 87.6
			& 36.3 & 88.1 \\
			
			Gemini-2.5-Pro
			& 87.3 & 98.4
			& 87.5 & 98.2
			& 83.7 & 94.7
			& 80.0 & 98.5
			& 75.5 & 97.1
			& 79.3 & 98.4 \\
			
			GPT4o
			& 57.1 & 93.5
			& 38.7 & 80.0
			& 39.2 & 72.1
			& 51.3 & 95.0
			& 38.9 & 91.0
			& 46.3 & 93.5 \\
			
			MusicFlamingo
			& 73.7 & 95.8
			& 69.9 & 96.0
			& 70.8 & 92.2
			& 27.4 & 81.9
			& 82.1 & 99.0
			& 24.8 & 77.0 \\
			
			Qwen2.5
			& 33.6 & 81.4
			& 49.8 & 86.7
			& 44.6 & 77.5
			& 53.0 & 95.2
			& 30.3 & 84.2
			& 62.8 & 95.5 \\
			
			Qwen2-Audio
			& 22.1 & 98.9
			& 20.2 & 98.4
			& 17.2 & 98.3
			& 0.9 & 99.9
			& 1.1 & 99.0
			& 0.3 & 99.8 \\
			
			Qwen3.0
			& 50.5 & 86.0
			& 49.7 & 81.6
			& 42.3 & 68.6
			& 47.0 & 89.7
			& 39.4 & 88.7
			& 53.8 & 89.9 \\
			
			\hline
			
			Human
			& 84.5 & 98.5
			& 83.2 & 98.3
			& 80.5 & 93.7
			& 68.3 & 98.2
			& 71.8 & 96.8
			& 68.7 & 97.3 \\
			
			\hline
		\end{tabular}
	}
	\caption{
		Exact Accuracy (E) and Within-1 Accuracy (W1) on the full evaluation set using majority-vote labels(\%). Human performance corresponds to average leave-one-out inter-annotator agreement. 
	}
	\label{tab:main_results_compact}
\end{table*}

\section{Experimental Setup}

\paragraph{Models.} We evaluate seven recent large audio-language models (LALMs), spanning
both proprietary and open-weight systems with diverse architectures and
training domains. Our evaluation includes Qwen-3-Omni-Flash and
Qwen-2.5-Omni \cite{xu-etal-2025-qwen3,chu-etal-2024-qwen2}, the
Qwen-2-Audio-Instruct \cite{chu-etal-2024-qwen2}, and
multimodal open-weight models including Audio-Flamingo-3
\cite{goel-etal-2025-audioflamingo}, and Music-Flamingo
\cite{ghosh2025musicflamingoscalingmusic}. GPT-4o-Audio-Preview
\cite{openai2024gpt4ocard} and Gemini-2.5-pro serves as a commercial baseline. All models are evaluated in a zero-shot setting using a standardized prompt requesting ordinal scores (0–2) for each dimensions that models can stably produce valid format. In case of failure the data is rerun with the same prompt. The final size for evaluation after filtering out empty prediction in some models are 929. Prompt templates are provided in Appendix~\ref{sec:prompt_templates}. We adopt a zero-shot setting to examine whether structured empathetic judgment emerges without task-specific calibration. While few-shot prompting may improve instruction adherence for some models, it can also introduce prompt-dependent calibration effects in ambiguity-sensitive perceptual evaluation tasks. We therefore use zero-shot prompting as the primary setting and report additional few-shot ablations in the appendix~\ref{app:calibrator}.

\begin{figure*}[h]
	\centering
	\includegraphics[width=1\linewidth]{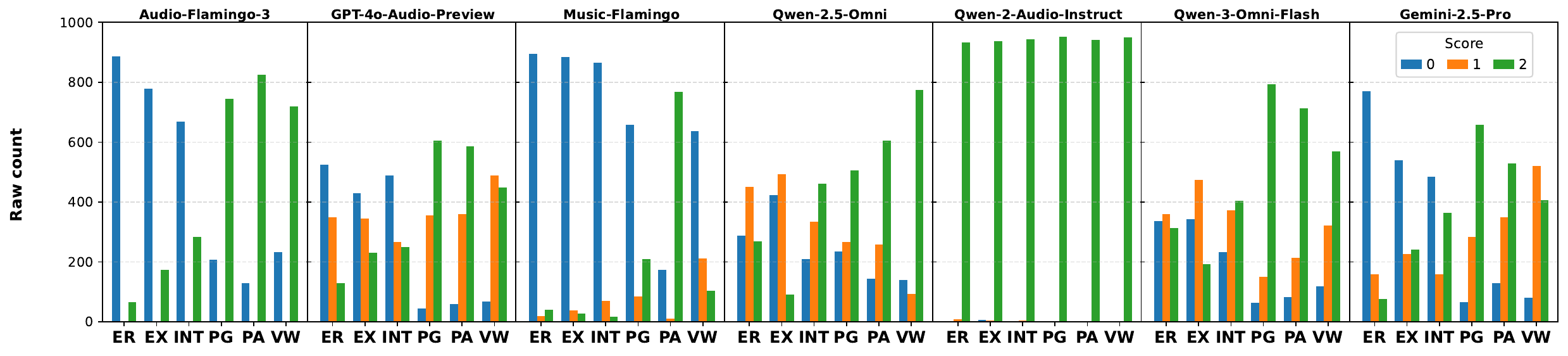}
	\caption{Models prediction distribution on six empathy dimensions. Each spoke corresponds to one evaluation dimension.VW = Vocal Warmth, PG = Perceived Genuineness, PA = Prosodic Attunement, ER = Emotional Reaction, EX = Exploration, and INT = Interpretation.}
	\label{fig:modelpredictiondistributionsrawcount2x3}
\end{figure*}

\begin{figure*}[ht]
	\centering
	\small
	\includegraphics[width=1\linewidth]{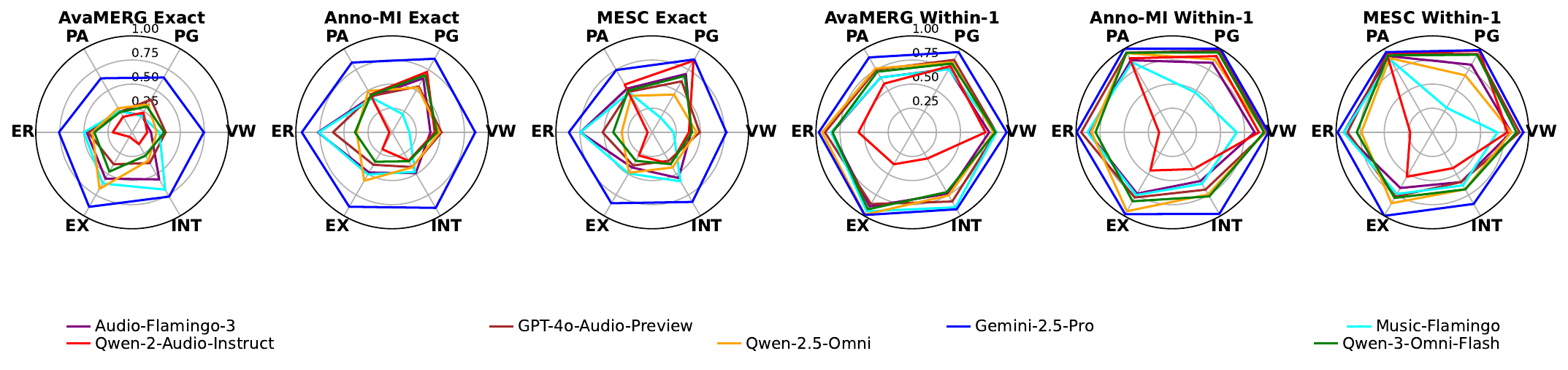}
	\caption{Comparing model performance across six empathy dimensions on three datasets (Anno-MI, MESC, and AvaMERG). Each spoke corresponds to one evaluation dimension, and values indicate dimension-wise exact accuracy. VW = Vocal Warmth, PG = Perceived Genuineness, PA = Prosodic Attunement, ER = Emotional Reaction, EX = Exploration, and INT = Interpretation.}
	\label{fig:datasetsourcemodelperformance}
\end{figure*}
\section{Results and Analysis}

\paragraph{Overall Empathetic Judgment Performance.}
Table~\ref{tab:main_results_compact} reports Exact Accuracy and Within-1 Accuracy on the human-validated gold set, with bootstrap confidence intervals provided in Table~\ref{tab:main_results}. Gemini-2.5-Pro achieves the strongest overall alignment, with Exact Accuracy ranging from 75.5\% to 87.5\% and Within-1 Accuracy from 94.7\% to 98.5\% across dimensions. Its Exact Accuracy numerically exceeds the leave-one-out human agreement reference on all six dimensions. However, because models are evaluated against majority-vote labels whereas human performance reflects leave-one-out inter-annotator agreement, we interpret this as strong alignment with the aggregate human reference rather than evidence of superhuman empathetic perception.

Performance among the remaining models is more uneven. Audio-Flamingo-3 performs strongly on Emotional Reaction, while Music-Flamingo achieves high Prosodic Attunement accuracy but substantially weaker Perceived Genuineness and Vocal Warmth. These contrasting profiles suggest that current LALMs capture different components of empathetic response judgment rather than exhibiting a uniform empathy capability.

Importantly, high Within-1 Accuracy does not necessarily indicate reliable discrimination among levels. Qwen2-Audio obtains 98--100\% Within-1 Accuracy across several dimensions despite extremely low Exact Accuracy, illustrating how a permissive ordinal metric can remain high under collapsed predictions. We therefore interpret aggregate metrics jointly with the analyses below.

\paragraph{Prediction Calibration and Label Use.}
Figure~\ref{fig:modelpredictiondistributionsrawcount2x3} reveals substantial differences in how models use the three-point scale. Several models exhibit a strong preference for the highest empathy score, with Qwen2-Audio predicting score 2 for almost all samples across dimensions. Such collapse explains why Within-1 Accuracy can remain superficially high despite poor exact alignment.

In contrast, Gemini-2.5-Pro and GPT-4o-Audio-Preview make substantially broader use of the available scoring range, with prediction distributions varying across empathy dimensions. These results suggest that stronger models are not only more accurate but also better calibrated to differences in perceived empathy intensity. The prediction-distribution analysis complements aggregate accuracy by distinguishing genuine score discrimination from performance driven by majority-label bias.

\paragraph{Variation Across Conversational and Speech Conditions.}
Figure~\ref{fig:datasetsourcemodelperformance} compares model performance across Anno-MI, MESC, and AvaMERG. Gemini-2.5-Pro remains the strongest and most consistent model across the three sources, while other systems exhibit considerably greater source- and dimension-specific variation. AvaMERG provides a particularly informative contrast because its responses are synthesized with TTS. Across several models, Emotional Reaction and other content-dependent dimensions remain comparatively robust, whereas Vocal Warmth and Perceived Genuineness show larger degradation relative to natural or scripted speech. This pattern suggests that explicit supportive content may remain accessible under synthetic speech while vocal qualities related to naturalness and perceived sincerity are more sensitive to the characteristics of speech generation. These results further motivate evaluating conversational and vocal empathy dimensions separately.

\paragraph{Sensitivity to Human Annotation Ambiguity.}
Figure~\ref{fig:ambiguity_trajectory} examines model performance under Full Consensus (F.C.), Adjacent Deviation (A.D.), and Polarized Deviation (P.D.) among human annotators. Exact Accuracy is generally highest on samples with full human consensus and declines as annotator disagreement increases. This pattern is more clear for Gemini-2.5-Pro, whose strong performance on consensus examples decreases under disagreement, especially for the vocal dimensions.

Within-1 Accuracy is more stable between Full Consensus and Adjacent Deviation, consistent with adjacent human disagreements primarily reflecting uncertainty near ordinal category boundaries. Under Polarized Deviation, however, performance decreases more substantially across models and dimensions, indicating that cases producing qualitatively different human interpretations also remain difficult for LALMs. Because polarized cases constitute only a small portion of the gold set, it can be noisy and are interpreted primarily as diagnostic trends rather than strict monotonic relationships. Overall, 66.1\% of gold annotations exhibit full consensus, 28.9\% adjacent disagreement, and only 3.4\% polarized disagreement (Table~\ref{tab:ambiguity_distribution}). Together with the complementary metric analysis, these results indicate that model--human disagreement reflects both model calibration failures and genuine ambiguity in human perception, motivating evaluation that considers not only aggregate accuracy but also label usage and annotator uncertainty.

\begin{table}[t]
	\centering
	\small

	\begin{tabular}{lcccc}
		\hline
		\textbf{Dimension} & \textbf{F.C.} & \textbf{A.D.} & \textbf{P.D.} & \textbf{N.C.} \\
		\hline
		Emotional Reaction & 78.7 & 19.2 & 1.5 & 0.6 \\
		Exploration & 76.7 & 20.7 & 2.4 & 0.2 \\
		Interpretation & 74.1 & 15.2 & 7.4 & 3.4 \\
		Perceived Genuineness & 54.7 & 41.5 & 1.8 & 2.0 \\
		Prosodic Attunement & 59.4 & 34.6 & 4.1 & 2.0 \\
		Vocal Warmth & 53.4 & 42.3 & 3.2 & 1.2 \\
		\hline
		Overall & 66.1 & 28.9 & 3.4 & 1.6 \\
		\hline
	
	\end{tabular}
	\caption{Distribution of annotation ambiguity types. F.C.=Full Consensus, A.D=Adjacent Deviation,P.D.= Polarized Disagreement, N.C.= No Consensus.}
	\label{tab:ambiguity_distribution}
\end{table}
 
\section{Conclusion}

We introduced BAEmpEval, a framework for probing empathetic response judgment in spoken dialogue through six dimensions spanning vocal delivery and conversational behavior. Evaluating seven recent LALMs reveals uneven alignment with human relational judgments: models show partial sensitivity to vocal cues, but substantially weaker performance on conversational dimensions requiring contextual interpretation and calibrated empathy assessment. Across models, we observe prediction bias toward highly empathetic ratings and reduced robustness under synthetic speech conditions.

Our findings highlight empathetic response assessment as an ambiguity-sensitive and multidimensional perceptual task rather than a single holistic score. Human disagreement frequently reflects neighboring or plausible relational interpretations, motivating evaluation settings that account for ordinal uncertainty rather than treating all disagreement as annotation noise. We hope BAEmpEval provides a useful framework for studying multimodal conversational systems.

\section*{Acknowledgments}
This work was supported in part by the National Natural Science Foundation of China (Grant No. 62266013,  62402194), the Science and Technology Development Fund of Macau SAR (Grant Nos. FDCT/0007/2024/AKP, EF2024-00185-FST), the UM and UMDF (Grant Nos. MYRG-GRG2024-00165-FST-UMDF, MYRG-GRG2025-00236-FST, MYRG-GRG2026-00018-FIC, MYRG-CRG2026-00007-FIC), the Dr. Stanley Ho Medical Development Foundation (Grant No. SHMDF-AI/2026/001), and the Guizhou Provincial Basic Research Program (Grant No. MS[2026]276), the Macao Young Scholars Program (Grant No. AM2024015), and the China Postdoctoral Science Foundation under Grant Number 2024M751062.
\section*{Limitations}

This work focuses on English-language spoken dialogue, and the proposed
dimensions and observed model behaviors may not generalize across languages,
cultures, or conversational norms. Broader multilingual and cross-cultural
validation remains necessary.

The vocal dimensions in BAEmpEval are intended as perceptual relational
constructs rather than isolated acoustic primitives. Human judgments of Vocal
Warmth, Perceived Genuineness, and Prosodic Attunement may therefore be
influenced jointly by lexical content, speaker characteristics, recording
quality, speech naturalness, and conversational context. Our analyses show
that the dimensions are empirically distinguishable, but we do not claim to
causally disentangle the contribution of individual acoustic factors.

The gold subset is annotated by three researchers. Although this yields
18,126 dimension-level judgments and enables explicit analysis of consensus
and disagreement, three annotators cannot fully characterize the population
distribution of subjective empathetic perception. Future extensions should
include larger and more diverse annotator pools.

Current LALM interfaces also provide limited standardized support for
multi-speaker audio conditioning. We therefore evaluate listener audio with
textual dialogue context in the primary setting and report exploratory
speaker-audio prompting in Appendix~\ref{app:calibrator}. Richer dyadic audio
conditioning may reveal additional interactional cues.

Finally, the source datasets are not class-balanced and differ in
conversational realism and speech naturalness. In particular, the synthetic
AvaMERG Challenge training split may introduce source-specific artifacts.
Although we use prediction-distribution, class-conditional, and
ambiguity-aware analyses to reduce misleading interpretations, broader
datasets with more balanced and naturalistic interaction conditions would
strengthen future evaluation.

\section*{Ethical Considerations}
Our original code and annotations are released under the MIT and CC BY 4.0 licenses, respectively. Source audio and transcripts are not redistributed and remain governed by the access conditions of the original datasets; released identifiers are intended solely to facilitate reconstruction for research use.
This study does not collect new conversational data from human participants.
All dialogue samples are drawn from previously released research datasets,
and the additional gold annotations were produced by members of the research
team on existing samples. We do not attempt to identify speakers or infer
sensitive personal attributes beyond the perceptual labels required by the
benchmark.

Because empathetic and counseling-related dialogue may contain sensitive
content, we preserve the privacy protections and usage conditions of the
original datasets and do not redistribute source materials beyond what is
permitted by their respective licenses. Automated empathy ratings may mischaracterize speakers, particularly across cultural, linguistic, clinical, or synthetic-speech conditions, and may privilege majority perceptions over minority interpretations. BAEmpEval is intended solely for research evaluation and should not be used to diagnose individuals, assess therapists or patients, make clinical decisions, or rank people without domain-specific validation and human oversight.


\bibliography{custom}

@article{Rogers1957,
	author = {Rogers, Carl R.},
	year = "1957",
	title = {The necessary and sufficient conditions of therapeutic personality change},
	journal = {Journal of Consulting Psychology},
	volume = "21",
	number = "2",
	pages = "95--103",
	doi = "10.1037/h0045357"
}

@article{Natale1978,
	author = {Natale, Michael},
	year = "1978",
	title = {Perceived empathy, warmth and genuineness as affected by interviewer timing of speech in a telephone interview},
	journal = {Psychotherapy: Theory, Research \& Practice},
	volume = "15",
	number = "2",
	pages = "145--152",
	doi = "10.1037/h0085854"
}

@article{Welkowitz1973,
	author = {Welkowitz, Joan and Kuc, Marta},
	year = "1973",
	title = {Interrelationships among warmth, genuineness, empathy, and temporal speech patterns in interpersonal interaction},
	journal = {Journal of Consulting and Clinical Psychology},
	volume = "41",
	number = "3",
	pages = "472--473",
	doi = "10.1037/h0035328"
}

@article{gelso1994components,
	author = {Gelso, Charles J. and Carter, Jean A.},
	title = {Components of the Psychotherapy Relationship: Their Interaction and Unfolding During Treatment},
	journal = {Journal of Counseling Psychology},
	year = {1994},
	volume = {41},
	number = {3},
	pages = {296--306},
	doi = {10.1037/0022-0167.41.3.296}
}

@incollection{kolden2019congruence,
	author = {Kolden, Gregory G. and Wang, Chia-Chih and Austin, Sarah B. and Chang, Ying and Klein, Marjorie H.},
	title = {Congruence/Genuineness},
	booktitle = {Psychotherapy Relationships That Work: Evidence-Based Therapist Contributions},
	editor = {Norcross, John C. and Lambert, Michael J.},
	edition = {3},
	year = {2019},
	publisher = {Oxford University Press},
	address = {New York, NY},
	pages = {323--350},
	doi = {10.1093/med-psych/9780190843953.003.0009}
}

@article{drolet-etal-2012-authenticity,
	title = "Authenticity affects the recognition of emotions in speech: behavioral and {fMRI} evidence",
	author = "Drolet, Matthis  and
	Schubotz, Ricarda I.  and
	Fischer, Julia",
	journal = "Cognitive, Affective, {\&} Behavioral Neuroscience",
	volume = "12",
	number = "1",
	pages = "140--150",
	year = "2012",
	doi = "10.3758/s13415-011-0069-3",
	url = "https://doi.org/10.3758/s13415-011-0069-3"
}

@misc{wang2025empathyomnienablingempathetic,
	author = {Wang, Haoyu and Zhang, Guangyan and Chen, Jiale and Li, Jingyu and Wang, Yuehai and Guo, Yiwen},
	title = {{Empathy Omni: Enabling Empathetic Speech Response Generation through Large Language Models}},
	year = {2025},
	eprint = {2508.18655},
	archivePrefix = {arXiv},
	primaryClass = {cs.CL},
	url = {https://arxiv.org/abs/2508.18655}
}

@inproceedings{zhang2025towardsmultimodalempathetic,
	author = {Zhang, Han and Meng, Zixiang and Luo, Meng and Han, Hong and Liao, Lizi and Cambria, Erik and Fei, Hao},
	title = {Towards Multimodal Empathetic Response Generation: {A} Rich Text-Speech-Vision Avatar-based Benchmark},
	year = {2025},
	booktitle = {Proceedings of the ACM Web Conference 2025},
	pages = {2872--2881},
	doi = {10.1145/3696410.3714739},
	url = {https://doi.org/10.1145/3696410.3714739}
}

@inproceedings{yan-etal-2024-talk,
	title = "Talk With Human-like Agents: Empathetic Dialogue Through Perceptible Acoustic Reception and Reaction",
	author = "Yan, Haoqiu  and
	Zhu, Yongxin  and
	Zheng, Kai  and
	Liu, Bing  and
	Cao, Haoyu  and
	Jiang, Deqiang  and
	Xu, Linli",
	booktitle = "Proceedings of the 62nd Annual Meeting of the Association for Computational Linguistics (Volume 1: Long Papers)",
	month = aug,
	year = "2024",
	address = "Bangkok, Thailand",
	publisher = "Association for Computational Linguistics",
	url = "https://aclanthology.org/2024.acl-long.801/",
	doi = "10.18653/v1/2024.acl-long.801",
	pages = "15009--15022"
}

@inproceedings{hu-etal-2025-chain,
	title = "Chain-Talker: Chain Understanding and Rendering for Empathetic Conversational Speech Synthesis",
	author = "Hu, Yifan and Liu, Rui and Ren, Yi and Yin, Xiang and Li, Haizhou",
	editor = "Che, Wanxiang and Nabende, Joyce and Shutova, Ekaterina and Pilehvar, Mohammad Taher",
	booktitle = "Findings of the Association for Computational Linguistics: ACL 2025",
	month = jul,
	year = "2025",
	address = "Vienna, Austria",
	publisher = "Association for Computational Linguistics",
	url = "https://aclanthology.org/2025.findings-acl.101/",
	doi = "10.18653/v1/2025.findings-acl.101",
	pages = "1988--2003"
}

@inproceedings{zhouanzhu2023medicmultimodalempathydataset,
	title = "{MEDIC}: A Multimodal Empathy Dataset in Counseling",
	author = "Zhu, Zhouan  and
	Li, Chenguang  and
	Pan, Jicai  and
	Li, Xin  and
	Xiao, Yufei  and
	Chang, Yanan  and
	Zheng, Feiyi  and
	Wang, Shangfei",
	booktitle = "Proceedings of the 31st {ACM} International Conference on Multimedia",
	month = oct,
	year = "2023",
	address = "Ottawa, Canada",
	publisher = "Association for Computing Machinery",
	pages = "6054--6062",
	doi = "10.1145/3581783.3612346",
	url = "https://doi.org/10.1145/3581783.3612346"
}

@inproceedings{sharma2020computational,
	title = {A Computational Approach to Understanding Empathy Expressed in Text-Based Mental Health Support},
	author = {Sharma, Ashish and Miner, Adam S. and Atkins, David C. and Althoff, Tim},
	booktitle = {Proceedings of the 2020 Conference on Empirical Methods in Natural Language Processing (EMNLP)},
	month = nov,
	year = {2020},
	address = {Online},
	publisher = {Association for Computational Linguistics},
	url = {https://aclanthology.org/2020.emnlp-main.375/},
	doi = {10.18653/v1/2020.emnlp-main.375},
	pages = {4663--4677}
}

@article{hasan2025empathy,
	author = {Hasan, Md Rakibul and Hossain, Md Zakir and Ghosh, Shreya and Krishna, Aneesh and Gedeon, Tom},
	title = {Empathy Detection From Text, Audiovisual, Audio or Physiological Signals: A Systematic Review of Task Formulations and Machine Learning Methods},
	journal = {IEEE Transactions on Affective Computing},
	year = {2025},
	volume = {16},
	number = {4},
	pages = {2507--2525},
	month = oct,
	doi = {10.1109/TAFFC.2025.3590107}
}

@inproceedings{tran2023multimodal,
	author = {Tran, Trang and Yin, Yufeng and Tavabi, Leili and Delacruz, Joannalyn and Borsari, Brian and Woolley, Joshua D and Scherer, Stefan and Soleymani, Mohammad},
	title = {Multimodal Analysis and Assessment of Therapist Empathy in Motivational Interviews},
	year = {2023},
	isbn = {9798400700552},
	publisher = {Association for Computing Machinery},
	address = {New York, NY, USA},
	url = {https://doi.org/10.1145/3577190.3614105},
	doi = {10.1145/3577190.3614105},
	booktitle = {Proceedings of the 25th International Conference on Multimodal Interaction},
	pages = {406–415},
	numpages = {10},
	location = {Paris, France},
	series = {ICMI '23}
}

@inproceedings{cui-etal-2025-voxeval,
	title = "{V}ox{E}val: Benchmarking the Knowledge Understanding Capabilities of End-to-End Spoken Language Models",
	author = "Cui, Wenqian  and
	Jiao, Xiaoqi  and
	Meng, Ziqiao  and
	King, Irwin",
	booktitle = "Proceedings of the 63rd Annual Meeting of the Association for Computational Linguistics (Volume 1: Long Papers)",
	month = jul,
	year = "2025",
	address = "Vienna, Austria",
	publisher = "Association for Computational Linguistics",
	url = "https://aclanthology.org/2025.acl-long.818/",
	doi = "10.18653/v1/2025.acl-long.818",
	pages = "16735--16753"
}

@inproceedings{hou-etal-2025-evaluating,
	title = "Evaluating Robustness of Large Audio Language Models to Audio Injection: An Empirical Study",
	author = "Hou, Guanyu  and
	He, Jiaming  and
	Zhou, Yinhang  and
	Guo, Ji  and
	Qiao, Yitong  and
	Zhang, Rui  and
	Jiang, Wenbo",
	booktitle = "Proceedings of the 2025 Conference on Empirical Methods in Natural Language Processing",
	month = nov,
	year = "2025",
	address = "Suzhou, China",
	publisher = "Association for Computational Linguistics",
	url = "https://aclanthology.org/2025.emnlp-main.1303/",
	doi = "10.18653/v1/2025.emnlp-main.1303",
	pages = "25671--25687"
}

@inproceedings{yang-etal-2025-towards-holistic,
	title = "Towards Holistic Evaluation of Large Audio-Language Models: A Comprehensive Survey",
	author = "Yang, Chih-Kai  and
	Ho, Neo S.  and
	Lee, Hung-yi",
	booktitle = "Proceedings of the 2025 Conference on Empirical Methods in Natural Language Processing",
	month = nov,
	year = "2025",
	address = "Suzhou, China",
	publisher = "Association for Computational Linguistics",
	url = "https://aclanthology.org/2025.emnlp-main.514/",
	doi = "10.18653/v1/2025.emnlp-main.514",
	pages = "10155--10181"
}

@inproceedings{li-etal-2025-mind,
	title = "Mind the Gap: Static and Interactive Evaluations of Large Audio Models",
	author = "Li, Minzhi  and
	Held, William  and
	Ryan, Michael J.  and
	Pipatanakul, Kunat  and
	Manakul, Potsawee  and
	Zhu, Hao  and
	Yang, Diyi",
	booktitle = "Proceedings of the 63rd Annual Meeting of the Association for Computational Linguistics (Volume 1: Long Papers)",
	month = jul,
	year = "2025",
	address = "Vienna, Austria",
	publisher = "Association for Computational Linguistics",
	url = "https://aclanthology.org/2025.acl-long.428/",
	doi = "10.18653/v1/2025.acl-long.428",
	pages = "8749--8766"
}

@inproceedings{wang-etal-2025-audiobench,
	title = "{A}udio{B}ench: A Universal Benchmark for Audio Large Language Models",
	author = "Wang, Bin and Zou, Xunlong and Lin, Geyu and Sun, Shuo and Liu, Zhuohan and Zhang, Wenyu and Liu, Zhengyuan and Aw, AiTi and Chen, Nancy F.",
	editor = "Chiruzzo, Luis and Ritter, Alan and Wang, Lu",
	booktitle = "Proceedings of the 2025 Conference of the Nations of the Americas Chapter of the Association for Computational Linguistics: Human Language Technologies",
	month = apr,
	year = "2025",
	address = "Albuquerque, New Mexico",
	publisher = "Association for Computational Linguistics",
	url = "https://aclanthology.org/2025.naacl-long.218/",
	doi = "10.18653/v1/2025.naacl-long.218",
	pages = "4297--4316"
}

@inproceedings{gao-etal-2025-benchmarking,
	title = "Benchmarking Open-ended Audio Dialogue Understanding for Large Audio-Language Models",
	author = "Gao, Kuofeng and Xia, Shu-Tao and Xu, Ke and Torr, Philip and Gu, Jindong",
	editor = "Che, Wanxiang and Nabende, Joyce and Shutova, Ekaterina and Pilehvar, Mohammad Taher",
	booktitle = "Proceedings of the 63rd Annual Meeting of the Association for Computational Linguistics (Volume 1: Long Papers)",
	month = jul,
	year = "2025",
	address = "Vienna, Austria",
	publisher = "Association for Computational Linguistics",
	url = "https://aclanthology.org/2025.acl-long.237/",
	doi = "10.18653/v1/2025.acl-long.237",
	pages = "4763--4784"
}

@inproceedings{wan-etal-2025-emodynamix,
	title = "{E}mo{D}ynami{X}: Emotional Support Dialogue Strategy Prediction by Modelling {M}i{X}ed Emotions and Discourse Dynamics",
	author = "Wan, Chenwei and Labeau, Matthieu and Clavel, Chlo{\'e}",
	editor = "Chiruzzo, Luis and Ritter, Alan and Wang, Lu",
	booktitle = "Proceedings of the 2025 Conference of the Nations of the Americas Chapter of the Association for Computational Linguistics: Human Language Technologies",
	month = apr,
	year = "2025",
	address = "Albuquerque, New Mexico",
	publisher = "Association for Computational Linguistics",
	url = "https://aclanthology.org/2025.naacl-long.81/",
	doi = "10.18653/v1/2025.naacl-long.81",
	pages = "1678--1695"
}

@inproceedings{chen-etal-2024-emotionqueen,
	title = "{E}motion{Q}ueen: A Benchmark for Evaluating Empathy of Large Language Models",
	author = "Chen, Yuyan and Yan, Songzhou and Liu, Sijia and Li, Yueze and Xiao, Yanghua",
	editor = "Ku, Lun-Wei and Martins, Andre and Srikumar, Vivek",
	booktitle = "Findings of the Association for Computational Linguistics: ACL 2024",
	month = aug,
	year = "2024",
	address = "Bangkok, Thailand",
	publisher = "Association for Computational Linguistics",
	url = "https://aclanthology.org/2024.findings-acl.128/",
	doi = "10.18653/v1/2024.findings-acl.128",
	pages = "2149--2176"
}

@inproceedings{rashkin-etal-2019-towards,
	title = "Towards Empathetic Open-domain Conversation Models: A New Benchmark and Dataset",
	author = "Rashkin, Hannah and Smith, Eric Michael and Li, Margaret and Boureau, Y-Lan",
	editor = "Korhonen, Anna and Traum, David and M{\`a}rquez, Llu{\'i}s",
	booktitle = "Proceedings of the 57th Annual Meeting of the Association for Computational Linguistics",
	month = jul,
	year = "2019",
	address = "Florence, Italy",
	publisher = "Association for Computational Linguistics",
	url = "https://aclanthology.org/P19-1534/",
	doi = "10.18653/v1/P19-1534",
	pages = "5370--5381"
}

@inproceedings{jiang-etal-2023-empathy,
	title = "Empathy Intent Drives Empathy Detection",
	author = "Jiang, Liting and Wu, Di and Mao, Bohui and Li, Yanbing and Slamu, Wushour",
	editor = "Bouamor, Houda and Pino, Juan and Bali, Kalika",
	booktitle = "Proceedings of the 2023 Conference on Empirical Methods in Natural Language Processing",
	month = dec,
	year = "2023",
	address = "Singapore",
	publisher = "Association for Computational Linguistics",
	url = "https://aclanthology.org/2023.emnlp-main.386/",
	doi = "10.18653/v1/2023.emnlp-main.386",
	pages = "6279--6290"
}

@inproceedings{srikanth-etal-2025-mixed,
	title = "Mixed Signals: Understanding Model Disagreement in Multimodal Empathy Detection",
	author = "Srikanth, Maya  and
	Chen, Run  and
	Hirschberg, Julia",
	editor = "Inui, Kentaro  and
	Sakti, Sakriani  and
	Wang, Haofen  and
	Wong, Derek F.  and
	Bhattacharyya, Pushpak  and
	Banerjee, Biplab  and
	Ekbal, Asif  and
	Chakraborty, Tanmoy  and
	Singh, Dhirendra Pratap",
	booktitle = "Proceedings of the 14th International Joint Conference on Natural Language Processing and the 4th Conference of the Asia-Pacific Chapter of the Association for Computational Linguistics",
	month = dec,
	year = "2025",
	address = "Mumbai, India",
	publisher = "The Asian Federation of Natural Language Processing and The Association for Computational Linguistics",
	url = "https://aclanthology.org/2025.findings-ijcnlp.124/",
	doi = "10.18653/v1/2025.findings-ijcnlp.124",
	pages = "1978--1991",
	ISBN = "979-8-89176-303-6"
}

@inproceedings{shen-etal-2024-empathicstories,
	title = "{E}mpathic{S}tories++: A Multimodal Dataset for Empathy Towards Personal Experiences",
	author = "Shen, Jocelyn and Kim, Yubin and Hulse, Mohit and Zulfikar, Wazeer and Alghowinem, Sharifa and Breazeal, Cynthia and Park, Hae",
	editor = "Ku, Lun-Wei and Martins, Andre and Srikumar, Vivek",
	booktitle = "Findings of the Association for Computational Linguistics: ACL 2024",
	month = aug,
	year = "2024",
	address = "Bangkok, Thailand",
	publisher = "Association for Computational Linguistics",
	url = "https://aclanthology.org/2024.findings-acl.268/",
	doi = "10.18653/v1/2024.findings-acl.268",
	pages = "4525--4536"
}

@inproceedings{chen2024detecting,
	author = {Chen, Run and Chen, Haozhe and Kulkarni, Anushka and Lin, Eleanor and Pang, Linda and Tadimeti, Divya and Shin, Jun and Hirschberg, Julia},
	title = {Detecting Empathy in Speech},
	booktitle = {Proceedings of the Annual Conference of the International Speech Communication Association (INTERSPEECH)},
	year = {2024},
	pages = {1080--1084},
	doi = {10.21437/Interspeech.2024-347}
}

@inproceedings{manzoor-etal-2024-machines,
	title = "Can Machines Resonate with Humans? Evaluating the Emotional and Empathic Comprehension of {LM}s",
	author = "Manzoor, Muhammad Arslan and Wang, Yuxia and Wang, Minghan and Nakov, Preslav",
	editor = "Al-Onaizan, Yaser and Bansal, Mohit and Chen, Yun-Nung",
	booktitle = "Findings of the Association for Computational Linguistics: EMNLP 2024",
	month = nov,
	year = "2024",
	address = "Miami, Florida, USA",
	publisher = "Association for Computational Linguistics",
	url = "https://aclanthology.org/2024.findings-emnlp.861/",
	doi = "10.18653/v1/2024.findings-emnlp.861",
	pages = "14683--14701"
}

@inproceedings{aghakhani-etal-2025-conversation,
	title = "From Conversation to Automation: Leveraging {LLM}s for Problem-Solving Therapy Analysis",
	author = "Aghakhani, Elham and Wang, Lu and Washington, Karla T. and Demiris, George and Huh-Yoo, Jina and Rezapour, Rezvaneh",
	editor = "Che, Wanxiang and Nabende, Joyce and Shutova, Ekaterina and Pilehvar, Mohammad Taher",
	booktitle = "Findings of the Association for Computational Linguistics: ACL 2025",
	month = jul,
	year = "2025",
	address = "Vienna, Austria",
	publisher = "Association for Computational Linguistics",
	url = "https://aclanthology.org/2025.findings-acl.1292/",
	doi = "10.18653/v1/2025.findings-acl.1292",
	pages = "25189--25207"
}

@misc{fouda2025psychiatrybenchmultitaskbenchmarkllms,
	author = {Fouda, Aya E. and Hassan, Abdelrahamn A. and Hanafy, Radwa J. and Fouda, Mohammed E.},
	title = {{PsychiatryBench: A Multi-Task Benchmark for LLMs in Psychiatry}},
	year = {2025},
	eprint = {2509.09711},
	archivePrefix = {arXiv},
	primaryClass = {cs.CL},
	url = {https://arxiv.org/abs/2509.09711}
}

@inproceedings{cai-etal-2024-empcrl,
	title = "{E}mp{CRL}: Controllable Empathetic Response Generation via In-Context Commonsense Reasoning and Reinforcement Learning",
	author = "Cai, Mingxiu and Wang, Daling and Feng, Shi and Zhang, Yifei",
	editor = "Calzolari, Nicoletta and Kan, Min-Yen and Hoste, Veronique and Lenci, Alessandro and Sakti, Sakriani and Xue, Nianwen",
	booktitle = "Proceedings of the 2024 Joint International Conference on Computational Linguistics, Language Resources and Evaluation (LREC-COLING 2024)",
	month = may,
	year = "2024",
	address = "Turin, Italy",
	publisher = "ELRA and ICCL",
	url = "https://aclanthology.org/2024.lrec-main.509/",
	pages = "5734--5746"
}

@inproceedings{wu-etal-2025-traits,
	title = "From Traits to Empathy: Personality-Aware Multimodal Empathetic Response Generation",
	author = "Wu, Jiaqiang and Huang, Xuandong and Zhu, Zhouan and Wang, Shangfei",
	editor = "Rambow, Owen and Wanner, Leo and Apidianaki, Marianna and Al-Khalifa, Hend and Eugenio, Barbara Di and Schockaert, Steven",
	booktitle = "Proceedings of the 31st International Conference on Computational Linguistics",
	month = jan,
	year = "2025",
	address = "Abu Dhabi, UAE",
	publisher = "Association for Computational Linguistics",
	url = "https://aclanthology.org/2025.coling-main.598/",
	pages = "8925--8938"
}

@inproceedings{fei-etal-2024-empathyear,
	title = "{E}mpathy{E}ar: An Open-source Avatar Multimodal Empathetic Chatbot",
	author = "Fei, Hao and Zhang, Han and Wang, Bin and Liao, Lizi and Liu, Qian and Cambria, Erik",
	editor = "Cao, Yixin and Feng, Yang and Xiong, Deyi",
	booktitle = "Proceedings of the 62nd Annual Meeting of the Association for Computational Linguistics (Volume 3: System Demonstrations)",
	month = aug,
	year = "2024",
	address = "Bangkok, Thailand",
	publisher = "Association for Computational Linguistics",
	url = "https://aclanthology.org/2024.acl-demos.7/",
	doi = "10.18653/v1/2024.acl-demos.7",
	pages = "61--71"
}

@inproceedings{wang-etal-2025-qualispeech,
	title = "{Q}uali{S}peech: A Speech Quality Assessment Dataset with Natural Language Reasoning and Descriptions",
	author = "Wang, Siyin and Yu, Wenyi and Chen, Xianzhao and Tian, Xiaohai and Zhang, Jun and Lu, Lu and Tsao, Yu and Yamagishi, Junichi and Wang, Yuxuan and Zhang, Chao",
	editor = "Che, Wanxiang and Nabende, Joyce and Shutova, Ekaterina and Pilehvar, Mohammad Taher",
	booktitle = "Proceedings of the 63rd Annual Meeting of the Association for Computational Linguistics (Volume 1: Long Papers)",
	month = jul,
	year = "2025",
	address = "Vienna, Austria",
	publisher = "Association for Computational Linguistics",
	url = "https://aclanthology.org/2025.acl-long.1150/",
	doi = "10.18653/v1/2025.acl-long.1150",
	pages = "23588--23609",
	isbn = "979-8-89176-251-0"
}

@inproceedings{
	chen2025audio,
	title={Audio Large Language Models Can Be Descriptive Speech Quality Evaluators},
	author={Chen Chen and Yuchen Hu and Siyin Wang and Helin Wang and Zhehuai Chen and Chao Zhang and Chao-Han Huck Yang and EngSiong Chng},
	booktitle={The Thirteenth International Conference on Learning Representations},
	year={2025},
	url={https://openreview.net/forum?id=U42TkrEDzb}
}

@inproceedings{wang2025auditory,
	title = {Enabling Auditory Large Language Models for Automatic Speech Quality Evaluation},
	author = {Wang, Siyin and Yu, Wenyi and Yang, Yudong and Tang, Changli and Li, Yixuan and Zhuang, Jimin and Chen, Xianzhao and Tian, Xiaohai and Zhang, Jun and Sun, Guangzhi and Lu, Lu and Zhang, Chao},
	booktitle = {Proceedings of the IEEE International Conference on Acoustics, Speech and Signal Processing (ICASSP)},
	year = {2025},
	pages = {1--5},
	doi = {10.1109/ICASSP49660.2025.10890590}
}

@inproceedings{wu-etal-2022-annomi,
	title = "{A}nno-{MI}: A Dataset of Expert-Annotated Counselling Dialogues",
	author = "Wu, Zixiu  and
	Balloccu, Simone  and
	Kumar, Vivek  and
	Helaoui, Rim  and
	Reiter, Ehud  and
	Recupero, Diego Reforgiato  and
	Riboni, Daniele",
	booktitle = "Proceedings of the {IEEE} International Conference on Acoustics, Speech and Signal Processing ({ICASSP})",
	month = may,
	year = "2022",
	pages = "6177--6181",
	doi = "10.1109/ICASSP43922.2022.9746035"
}

@inproceedings{kumar-etal-2024-unlocking,
	title = "Unlocking {LLM}s: Addressing Scarce Data and Bias Challenges in Mental Health and Therapeutic Counselling",
	author = "Kumar, Vivek  and
	Rajwat, Pushpraj Singh  and
	Medda, Giacomo  and
	Ntoutsi, Eirini  and
	Recupero, Diego Reforgiato",
	booktitle = "Proceedings of the First International Conference on Natural Language Processing and Artificial Intelligence for Cyber Security",
	month = jul,
	year = "2024",
	address = "Lancaster, UK",
	publisher = "International Conference on Natural Language Processing and Artificial Intelligence for Cyber Security",
	pages = "238--251",
	url = "https://aclanthology.org/2024.nlpaics-1.26/"
}

@inproceedings{cohen-etal-2024-motivational,
	title = "Motivational Interviewing Transcripts Annotated with Global Scores",
	author = "Cohen, Ben  and
	Zisquit, Moreah  and
	Yosef, Stav  and
	Friedman, Doron  and
	Bar, Kfir",
	booktitle = "Proceedings of the 2024 Joint International Conference on Computational Linguistics, Language Resources and Evaluation ({LREC-COLING} 2024)",
	month = may,
	year = "2024",
	address = "Torino, Italy",
	publisher = "{ELRA} and {ICCL}",
	pages = "11642--11657",
	url = "https://aclanthology.org/2024.lrec-main.1017/"
}

@inproceedings{kim-etal-2025-kmi,
	title = "{KMI}: A Dataset of {K}orean Motivational Interviewing Dialogues for Psychotherapy",
	author = "Kim, Hyunjong  and
	Lee, Suyeon  and
	Cho, Yeongjae  and
	Ryu, Eunseo  and
	Jo, Yohan  and
	Seong, Suran  and
	Cho, Sungzoon",
	booktitle = "Proceedings of the 2025 Conference of the Nations of the Americas Chapter of the Association for Computational Linguistics: Human Language Technologies (Volume 1: Long Papers)",
	month = apr,
	year = "2025",
	address = "Albuquerque, New Mexico",
	publisher = "Association for Computational Linguistics",
	pages = "10803--10828",
	url = "https://aclanthology.org/2025.naacl-long.541/",
	doi = "10.18653/v1/2025.naacl-long.541"
}

@ARTICLE{chu-etal-2025-towards,
	author={Chu, Yuqi and Liao, Lizi and Zhou, Zhiyuan and Ngo, Chong-Wah and Hong, Richang},
	journal={IEEE Transactions on Multimedia}, 
	title={Towards Multimodal Emotional Support Conversation Systems}, 
	year={2025},
	volume={27},
	number={},
	pages={8276-8287},
	doi={10.1109/TMM.2025.3604951}}

@article{hong-etal-2025-performance,
	title = "Performance Evaluation Metrics for Empathetic {LLM}s",
	author = "Hong, Yuna  and
	Ku, Bonhwa  and
	Ko, Hanseok",
	journal = "Information",
	volume = "16",
	number = "11",
	pages = "977",
	year = "2025",
	doi = "10.3390/info16110977",
	url = "https://doi.org/10.3390/info16110977"
}

@inproceedings{xie-etal-2024-scoring,
	title = "Scoring with Large Language Models: A Study on Measuring Empathy of Responses in Dialogues",
	author = "Xie, Henry J.  and
	Zhang, Jinghan  and
	Zhang, Xinhao  and
	Liu, Kunpeng",
	booktitle = "Proceedings of the 2024 {IEEE} International Conference on Big Data",
	month = dec,
	year = "2024",
	pages = "7433--7437",
	doi = "10.1109/BigData62323.2024.10825836",
	url = "https://doi.org/10.1109/BigData62323.2024.10825836"
}

@article{yu-etal-2025-can,
	title = "Can Large Language Models Exhibit Cognitive and Affective Empathy as Humans?",
	author = "Yu, Tengfei  and
	Pan, Siyu  and
	Fan, Caoyun  and
	Luo, Siyang  and
	Jin, Yaohui  and
	Zhao, Binglei",
	journal = "Computers in Human Behavior: Artificial Humans",
	volume = "6",
	pages = "100233",
	year = "2025",
	doi = "10.1016/j.chbah.2025.100233",
	url = "https://doi.org/10.1016/j.chbah.2025.100233"
}

@inproceedings{huang-etal-2024-apathetic,
	title = "Apathetic or Empathetic? Evaluating {LLM}s' Emotional Alignments with Humans",
	author = "Huang, Jen-tse  and
	Lam, Man Ho  and
	Li, Eric John  and
	Ren, Shujie  and
	Wang, Wenxuan  and
	Jiao, Wenxiang  and
	Tu, Zhaopeng  and
	Lyu, Michael",
	booktitle = "Advances in Neural Information Processing Systems",
	volume = "37",
	year = "2024",
	url = "https://openreview.net/forum?id=pwRVGRWtGg"
}

@article{yuan-etal-2025-kardia,
	title = "{K}ardia-{R}1: Unleashing {LLM}s to Reason toward Understanding and Empathy for Emotional Support via Rubric-as-Judge Reinforcement Learning",
	author = "Yuan, Jiahao  and
	Cui, Zhiqing  and
	Wang, Hanqing  and
	Gao, Yuansheng  and
	Zhou, Yucheng  and
	Naseem, Usman",
	journal = "arXiv preprint",
	year = "2025",
	url = "https://arxiv.org/abs/2512.01282",
	note = "arXiv:2512.01282"
}

@inproceedings{hasan-etal-2024-thesis,
	title = "Thesis Proposal: Detecting Empathy Using Multimodal Language Model",
	author = "Hasan, Md Rakibul  and
	Hossain, Md Zakir  and
	Krishna, Aneesh  and
	Rahman, Shafin  and
	Gedeon, Tom",
	booktitle = "Proceedings of the 18th Conference of the European Chapter of the Association for Computational Linguistics: Student Research Workshop",
	month = mar,
	year = "2024",
	address = "St. Julian's, Malta",
	publisher = "Association for Computational Linguistics",
	pages = "338--349",
	doi = "10.18653/v1/2024.eacl-srw.27",
	url = "https://aclanthology.org/2024.eacl-srw.27"
}

@inproceedings{min-etal-2025-speech,
	title = "Speech-Integrated Modeling for Behavioral Coding in Counseling",
	author = "Min, Do June  and
	P{\'e}rez-Rosas, Ver{\'o}nica  and
	Resnicow, Kenneth  and
	Mihalcea, Rada",
	booktitle = "Proceedings of the 26th Annual Meeting of the Special Interest Group on Discourse and Dialogue",
	month = aug,
	year = "2025",
	address = "Avignon, France",
	publisher = "Association for Computational Linguistics",
	pages = "152--158",
	url = "https://aclanthology.org/2025.sigdial-1.10/"
}

@misc{xu-etal-2025-qwen3,
	title = "{Q}wen3-{O}mni Technical Report",
	author = "Xu, Jin  and
	Guo, Zhifang  and
	Hu, Hangrui  and
	Chu, Yunfei  and
	Wang, Xiong  and
	He, Jinzheng  and
	Wang, Yuxuan  and
	Shi, Xian  and
	He, Ting  and
	Zhu, Xinfa  and
	Lv, Yuanjun  and
	Wang, Yongqi  and
	Guo, Dake  and
	Wang, He  and
	Ma, Linhan  and
	Zhang, Pei  and
	Zhang, Xinyu  and
	Hao, Hongkun  and
	Guo, Zishan  and
	Yang, Baosong  and
	Zhang, Bin  and
	Ma, Ziyang  and
	Wei, Xipin  and
	Bai, Shuai  and
	Chen, Keqin  and
	Liu, Xuejing  and
	Wang, Peng  and
	Yang, Mingkun  and
	Liu, Dayiheng  and
	Ren, Xingzhang  and
	Zheng, Bo  and
	Men, Rui  and
	Zhou, Fan  and
	Yu, Bowen  and
	Yang, Jianxin  and
	Yu, Le  and
	Zhou, Jingren  and
	Lin, Junyang",
	year = "2025",
	eprint = "2509.17765",
	archivePrefix = "arXiv",
	primaryClass = "cs.CL",
	url = "https://arxiv.org/abs/2509.17765"
}

@misc{chu-etal-2024-qwen2,
	title = "{Q}wen2-{A}udio Technical Report",
	author = "Chu, Yunfei  and
	Xu, Jin  and
	Yang, Qian  and
	Wei, Haojie  and
	Wei, Xipin  and
	Guo, Zhifang  and
	Leng, Yichong  and
	Lv, Yuanjun  and
	He, Jinzheng  and
	Lin, Junyang  and
	Zhou, Chang  and
	Zhou, Jingren",
	year = "2024",
	eprint = "2407.10759",
	archivePrefix = "arXiv",
	primaryClass = "eess.AS",
	url = "https://arxiv.org/abs/2407.10759"
}

@misc{microsoft-etal-2025-phi4,
	title = "{P}hi-4-{M}ini Technical Report: Compact yet Powerful Multimodal Language Models via Mixture-of-{L}o{RA}s",
	author = "Microsoft and : and Abouelenin, Abdelrahman  and
	Ashfaq, Atabak  and
	Atkinson, Adam  and
	Awadalla, Hany  and
	Bach, Nguyen  and
	Bao, Jianmin  and
	Benhaim, Alon  and
	Cai, Martin  and
	Chaudhary, Vishrav  and
	Chen, Congcong  and
	Chen, Dong  and
	Chen, Dongdong  and
	Chen, Junkun  and
	Chen, Weizhu  and
	Chen, Yen-Chun  and
	Chen, Yi-ling  and
	Dai, Qi  and
	Dai, Xiyang  and
	Fan, Ruchao  and
	Gao, Mei  and
	Gao, Min  and
	Garg, Amit  and
	Goswami, Abhishek  and
	Hao, Junheng  and
	Hendy, Amr  and
	Hu, Yuxuan  and
	Jin, Xin  and
	Khademi, Mahmoud  and
	Kim, Dongwoo  and
	Kim, Young Jin  and
	Lee, Gina  and
	Li, Jinyu  and
	Li, Yunsheng  and
	Liang, Chen  and
	Lin, Xihui  and
	Lin, Zeqi  and
	Liu, Mengchen  and
	Liu, Yang  and
	Lopez, Gilsinia  and
	Luo, Chong  and
	Madan, Piyush  and
	Mazalov, Vadim  and
	Mitra, Arindam  and
	Mousavi, Ali  and
	Nguyen, Anh  and
	Pan, Jing  and
	Perez-Becker, Daniel  and
	Platin, Jacob  and
	Portet, Thomas  and
	Qiu, Kai  and
	Ren, Bo  and
	Ren, Liliang  and
	Roy, Sambuddha  and
	Shang, Ning  and
	Shen, Yelong  and
	Singhal, Saksham  and
	Som, Subhojit  and
	Song, Xia  and
	Sych, Tetyana  and
	Vaddamanu, Praneetha  and
	Wang, Shuohang  and
	Wang, Yiming  and
	Wang, Zhenghao  and
	Wu, Haibin  and
	Xu, Haoran  and
	Xu, Weijian  and
	Yang, Yifan  and
	Yang, Ziyi  and
	Yu, Donghan  and
	Zabir, Ishmam  and
	Zhang, Jianwen  and
	Zhang, Li Lyna  and
	Zhang, Yunan  and
	Zhou, Xiren",
	year = "2025",
	eprint = "2503.01743",
	archivePrefix = "arXiv",
	primaryClass = "cs.CL",
	url = "https://arxiv.org/abs/2503.01743"
}

@misc{goel-etal-2025-audioflamingo,
	title = "Audio Flamingo 3: Advancing Audio Intelligence with Fully Open Large Audio Language Models",
	author = "Goel, Arushi  and
	Ghosh, Sreyan  and
	Kim, Jaehyeon  and
	Kumar, Sonal  and
	Kong, Zhifeng  and
	Lee, Sang-gil  and
	Yang, Chao-Han Huck  and
	Duraiswami, Ramani  and
	Manocha, Dinesh  and
	Valle, Rafael  and
	Catanzaro, Bryan",
	year = "2025",
	eprint = "2507.08128",
	archivePrefix = "arXiv",
	primaryClass = "cs.SD",
	url = "https://arxiv.org/abs/2507.08128"
}

@inproceedings{yang-etal-2024-air,
	title = "{AIR}-Bench: Benchmarking Large Audio-Language Models via Generative Comprehension",
	author = "Yang, Qian and Xu, Jin and Liu, Wenrui and Chu, Yunfei and Jiang, Ziyue and Zhou, Xiaohuan and Leng, Yichong and Lv, Yuanjun and Zhao, Zhou and Zhou, Chang and Zhou, Jingren",
	booktitle = "Proceedings of the 62nd Annual Meeting of the Association for Computational Linguistics (Volume 1: Long Papers)",
	month = aug,
	year = "2024",
	pages = "1979--1998",
	doi = "10.18653/v1/2024.acl-long.109"
}

@inproceedings{chiang-etal-2025-tract,
	title = "{TRACT}: Regression-Aware Fine-tuning Meets Chain-of-Thought Reasoning for {LLM}-as-a-Judge",
	author = "Chiang, Cheng-Han  and
	Lee, Hung-yi  and
	Lukasik, Michal",
	editor = "Che, Wanxiang  and
	Nabende, Joyce  and
	Shutova, Ekaterina  and
	Pilehvar, Mohammad Taher",
	booktitle = "Proceedings of the 63rd Annual Meeting of the Association for Computational Linguistics (Volume 1: Long Papers)",
	month = jul,
	year = "2025",
	address = "Vienna, Austria",
	publisher = "Association for Computational Linguistics",
	url = "https://aclanthology.org/2025.acl-long.147/",
	doi = "10.18653/v1/2025.acl-long.147",
	pages = "2934--2952",
}

@misc{jiang2023mistral7b,
	author = {Jiang, Albert Q. and Sablayrolles, Alexandre and Mensch, Arthur and Bamford, Chris and Chaplot, Devendra Singh and de las Casas, Diego and Bressand, Florian and Lengyel, Gianna and Lample, Guillaume and Saulnier, Lucile and Lavaud, L{\'e}lio Renard and Lachaux, Marie-Anne and Stock, Pierre and Scao, Teven Le and Lavril, Thibaut and Wang, Thomas and Lacroix, Timoth{\'e}e and El Sayed, William},
	title = {{Mistral 7B}},
	year = {2023},
	eprint = {2310.06825},
	archivePrefix = {arXiv},
	primaryClass = {cs.CL},
	url = {https://arxiv.org/abs/2310.06825}
}

@misc{comanici2025gemini25pushingfrontier,
	title={Gemini 2.5: Pushing the Frontier with Advanced Reasoning, Multimodality, Long Context, and Next Generation Agentic Capabilities}, 
	author={Gheorghe Comanici and Eric Bieber and Mike Schaekermann and Ice Pasupat and Noveen Sachdeva and Inderjit Dhillon and Marcel Blistein and Ori Ram and Dan Zhang and Evan Rosen and Luke Marris and Sam Petulla and Colin Gaffney and Asaf Aharoni and Nathan Lintz and Tiago Cardal Pais and Henrik Jacobsson and Idan Szpektor and Nan-Jiang Jiang and Krishna Haridasan and Ahmed Omran and Nikunj Saunshi and Dara Bahri and Gaurav Mishra and Eric Chu and Toby Boyd and Brad Hekman and Aaron Parisi and Chaoyi Zhang and Kornraphop Kawintiranon and Tania Bedrax-Weiss and Oliver Wang and Ya Xu and Ollie Purkiss and Uri Mendlovic and Ilaï Deutel and Nam Nguyen and Adam Langley and Flip Korn and Lucia Rossazza and Alexandre Ramé and Sagar Waghmare and Helen Miller and Nathan Byrd and Ashrith Sheshan and Raia Hadsell and Sangnie Bhardwaj and Pawel Janus and Tero Rissa and Dan Horgan and Alvin Abdagic and Lior Belenki and James Allingham and Anima Singh and Theo Guidroz and Srivatsan Srinivasan and Herman Schmit and Kristen Chiafullo and Andre Elisseeff and Nilpa Jha and Prateek Kolhar and Leonard Berrada and Frank Ding and Xiance Si and Shrestha Basu Mallick and Franz Och and Sofia Erell and Eric Ni and Tejasi Latkar and Sherry Yang and Petar Sirkovic and Ziqiang Feng and Robert Leland and Rachel Hornung and Gang Wu and Charles Blundell and Hamidreza Alvari and Po-Sen Huang and Cathy Yip and Sanja Deur and Li Liu and Gabriela Surita and Pablo Duque and Dima Damen and Johnson Jia and Arthur Guez and Markus Mircea and Animesh Sinha and Alberto Magni and Paweł Stradomski and Tal Marian and Vlado Galić and Wenhu Chen and Hisham Husain and Achintya Singhal and Dominik Grewe and François-Xavier Aubet and Shuang Song and Lorenzo Blanco and Leland Rechis and Lewis Ho and Rich Munoz and Kelvin Zheng and Jessica Hamrick and Kevin Mather and Hagai Taitelbaum and Eliza Rutherford and Yun Lei and Kuangyuan Chen and Anand Shukla and Erica Moreira and Eric Doi and Berivan Isik and Nir Shabat and Dominika Rogozińska and Kashyap Kolipaka and Jason Chang and Eugen Vušak and Srinivasan Venkatachary and Shadi Noghabi and Tarun Bharti and Younghoon Jun and Aleksandr Zaks and Simon Green and Jeshwanth Challagundla and William Wong and Muqthar Mohammad and Dean Hirsch and Yong Cheng and Iftekhar Naim and Lev Proleev and Damien Vincent and Aayush Singh and Maxim Krikun and Dilip Krishnan and Zoubin Ghahramani and Aviel Atias and Rajeev Aggarwal and Christo Kirov and Dimitrios Vytiniotis and Christy Koh and Alexandra Chronopoulou and Pawan Dogra and Vlad-Doru Ion and Gladys Tyen and Jason Lee and Felix Weissenberger and Trevor Strohman and Ashwin Balakrishna and Jack Rae and Marko Velic and Raoul de Liedekerke and Oded Elyada and Wentao Yuan and Canoee Liu and Lior Shani and Sergey Kishchenko and Bea Alessio and Yandong Li and Richard Song and Sam Kwei and Orion Jankowski and Aneesh Pappu and Youhei Namiki and Yenai Ma and Nilesh Tripuraneni and Colin Cherry and Marissa Ikonomidis and Yu-Cheng Ling and Colin Ji and Beka Westberg and Auriel Wright and Da Yu and David Parkinson and Swaroop Ramaswamy and Jerome Connor and Soheil Hassas Yeganeh and Snchit Grover and George Kenwright and Lubo Litchev and Chris Apps and Alex Tomala and Felix Halim and Alex Castro-Ros and Zefei Li and Anudhyan Boral and Pauline Sho and Michal Yarom and Eric Malmi and David Klinghoffer and Rebecca Lin and Alan Ansell and Pradeep Kumar S and Shubin Zhao and Siqi Zuo and Adam Santoro and Heng-Tze Cheng and Solomon Demmessie and Yuchi Liu and Nicole Brichtova and Allie Culp and Nathaniel Braun and Dan Graur and Will Ng and Nikhil Mehta and Aaron Phillips and Patrik Sundberg and Varun Godbole and Fangyu Liu and Yash Katariya and David Rim and Mojtaba Seyedhosseini and Sean Ammirati and Jonas Valfridsson and Mahan Malihi and Timothy Knight and Andeep Toor and Thomas Lampe and Abe Ittycheriah and Lewis Chiang and Chak Yeung and Alexandre Fréchette and Jinmeng Rao and Huisheng Wang and Himanshu Srivastava and Richard Zhang and Rocky Rhodes and Ariel Brand and Dean Weesner and Ilya Figotin and Felix Gimeno and Rachana Fellinger and Pierre Marcenac and José Leal and Eyal Marcus and Victor Cotruta and Rodrigo Cabrera and Sheryl Luo and Dan Garrette and Vera Axelrod and Sorin Baltateanu and David Barker and Dongkai Chen and Horia Toma and Ben Ingram and Jason Riesa and Chinmay Kulkarni and Yujing Zhang and Hongbin Liu and Chao Wang and Martin Polacek and Will Wu and Kai Hui and Adrian N Reyes and Yi Su and Megan Barnes and Ishaan Malhi and Anfal Siddiqui and Qixuan Feng and Mihai Damaschin and Daniele Pighin and Andreas Steiner and Samuel Yang and Ramya Sree Boppana and Simeon Ivanov and Arun Kandoor and Aditya Shah and Asier Mujika and Da Huang and Christopher A. Choquette-Choo and Mohak Patel and Tianhe Yu and Toni Creswell and Jerry and Liu and Catarina Barros and Yasaman Razeghi and Aurko Roy and Phil Culliton and Binbin Xiong and Jiaqi Pan and Thomas Strohmann and Tolly Powell and Babi Seal and Doug DeCarlo and Pranav Shyam and Kaan Katircioglu and Xuezhi Wang and Cassidy Hardin and Immanuel Odisho and Josef Broder and Oscar Chang and Arun Nair and Artem Shtefan and Maura O'Brien and Manu Agarwal and Sahitya Potluri and Siddharth Goyal and Amit Jhindal and Saksham Thakur and Yury Stuken and James Lyon and Kristina Toutanova and Fangxiaoyu Feng and Austin Wu and Ben Horn and Alek Wang and Alex Cullum and Gabe Taubman and Disha Shrivastava and Chongyang Shi and Hamish Tomlinson and Roma Patel and Tao Tu and Ada Maksutaj Oflazer and Francesco Pongetti and Mingyao Yang and Adrien Ali Taïga and Vincent Perot and Nuo Wang Pierse and Feng Han and Yoel Drori and Iñaki Iturrate and Ayan Chakrabarti and Legg Yeung and Dave Dopson and Yi-ting Chen and Apoorv Kulshreshtha and Tongfei Guo and Philip Pham and Tal Schuster and Junquan Chen and Alex Polozov and Jinwei Xing and Huanjie Zhou and Praneeth Kacham and Doron Kukliansky and Antoine Miech and Sergey Yaroshenko and Ed Chi and Sholto Douglas and Hongliang Fei and Mathieu Blondel and Preethi Myla and Lior Madmoni and Xing Wu and Daniel Keysers and Kristian Kjems and Isabela Albuquerque and Lijun Yu and Joel D'sa and Michelle Plantan and Vlad Ionescu and Jaume Sanchez Elias and Abhirut Gupta and Manish Reddy Vuyyuru and Fred Alcober and Tong Zhou and Kaiyang Ji and Florian Hartmann and Subha Puttagunta and Hugo Song and Ehsan Amid and Anca Stefanoiu and Andrew Lee and Paul Pucciarelli and Emma Wang and Amit Raul and Slav Petrov and Isaac Tian and Valentin Anklin and Nana Nti and Victor Gomes and Max Schumacher and Grace Vesom and Alex Panagopoulos and Konstantinos Bousmalis and Daniel Andor and Josh Jacob and Yuan Zhang and Bill Rosgen and Matija Kecman and Matthew Tung and Alexandra Belias and Noah Goodman and Paul Covington and Brian Wieder and Nikita Saxena and Elnaz Davoodi and Muhuan Huang and Sharath Maddineni and Vincent Roulet and Folawiyo Campbell-Ajala and Pier Giuseppe Sessa and Xintian and Wu and Guangda Lai and Paul Collins and Alex Haig and Vytenis Sakenas and Xiaowei Xu and Marissa Giustina and Laurent El Shafey and Pichi Charoenpanit and Shefali Garg and Joshua Ainslie and Boone Severson and Montse Gonzalez Arenas and Shreya Pathak and Sujee Rajayogam and Jie Feng and Michiel Bakker and Sheng Li and Nevan Wichers and Jamie Rogers and Xinyang Geng and Yeqing Li and Rolf Jagerman and Chao Jia and Nadav Olmert and David Sharon and Matthew Mauger and Sandeep Mariserla and Hongxu Ma and Megha Mohabey and Kyuyeun Kim and Alek Andreev and Scott Pollom and Juliette Love and Vihan Jain and Priyanka Agrawal and Yannick Schroecker and Alisa Fortin and Manfred Warmuth and Ji Liu and Andrew Leach and Irina Blok and Ganesh Poomal Girirajan and Roee Aharoni and Benigno Uria and Andrei Sozanschi and Dan Goldberg and Lucian Ionita and Marco Tulio Ribeiro and Martin Zlocha and Vighnesh Birodkar and Sami Lachgar and Liangzhe Yuan and Himadri Choudhury and Matt Ginsberg and Fei Zheng and Gregory Dibb and Emily Graves and Swachhand Lokhande and Gabriel Rasskin and George-Cristian Muraru and Corbin Quick and Sandeep Tata and Pierre Sermanet and Aditya Chawla and Itay Karo and Yan Wang and Susan Zhang and Orgad Keller and Anca Dragan and Guolong Su and Ian Chou and Xi Liu and Yiqing Tao and Shruthi Prabhakara and Marc Wilson and Ruibo Liu and Shibo Wang and Georgie Evans and David Du and Alfonso Castaño and Gautam Prasad and Mona El Mahdy and Sebastian Gerlach and Machel Reid and Jarrod Kahn and Amir Zait and Thanumalayan Sankaranarayana Pillai and Thatcher Ulrich and Guanyu Wang and Jan Wassenberg and Efrat Farkash and Kiran Yalasangi and Congchao Wang and Maria Bauza and Simon Bucher and Ting Liu and Jun Yan and Gary Leung and Vikas Sindhwani and Parker Barnes and Avi Singh and Ivan Jurin and Jichuan Chang and Niket Kumar Bhumihar and Sivan Eiger and Gui Citovsky and Ben Withbroe and Zhang Li and Siyang Xue and Niccolò Dal Santo and Georgi Stoyanov and Yves Raimond and Steven Zheng and Yilin Gao and Vít Listík and Sławek Kwasiborski and Rachel Saputro and Adnan Ozturel and Ganesh Mallya and Kushal Majmundar and Ross West and Paul Caron and Jinliang Wei and Lluis Castrejon and Sharad Vikram and Deepak Ramachandran and Nikhil Dhawan and Jiho Park and Sara Smoot and George van den Driessche and Yochai Blau and Chase Malik and Wei Liang and Roy Hirsch and Cicero Nogueira dos Santos and Eugene Weinstein and Aäron van den Oord and Sid Lall and Nicholas FitzGerald and Zixuan Jiang and Xuan Yang and Dale Webster and Ali Elqursh and Aedan Pope and Georges Rotival and David Raposo and Wanzheng Zhu and Jeff Dean and Sami Alabed and Dustin Tran and Arushi Gupta and Zach Gleicher and Jessica Austin and Edouard Rosseel and Megh Umekar and Dipanjan Das and Yinghao Sun and Kai Chen and Karolis Misiunas and Xiang Zhou and Yixian Di and Alyssa Loo and Josh Newlan and Bo Li and Vinay Ramasesh and Ying Xu and Alex Chen and Sudeep Gandhe and Radu Soricut and Nikita Gupta and Shuguang Hu and Seliem El-Sayed and Xavier Garcia and Idan Brusilovsky and Pu-Chin Chen and Andrew Bolt and Lu Huang and Alex Gurney and Zhiying Zhang and Alexander Pritzel and Jarek Wilkiewicz and Bryan Seybold and Bhargav Kanagal Shamanna and Felix Fischer and Josef Dean and Karan Gill and Ross Mcilroy and Abhishek Bhowmick and Jeremy Selier and Antoine Yang and Derek Cheng and Vladimir Magay and Jie Tan and Dhriti Varma and Christian Walder and Tomas Kocisky and Ryo Nakashima and Paul Natsev and Mike Kwong and Ionel Gog and Chiyuan Zhang and Sander Dieleman and Thomas Jimma and Andrey Ryabtsev and Siddhartha Brahma and David Steiner and Dayou Du and Ante Žužul and Mislav Žanić and Mukund Raghavachari and Willi Gierke and Zeyu Zheng and Dessie Petrova and Yann Dauphin and Yuchuan Liu and Ido Kessler and Steven Hand and Chris Duvarney and Seokhwan Kim and Hyo Lee and Léonard Hussenot and Jeffrey Hui and Josh Smith and Deepali Jain and Jiawei Xia and Gaurav Singh Tomar and Keyvan Amiri and Du Phan and Fabian Fuchs and Tobias Weyand and Nenad Tomasev and Alexandra Cordell and Xin Liu and Jonathan Mallinson and Pankaj Joshi and Andy Crawford and Arun Suggala and Steve Chien and Nick Fernando and Mariella Sanchez-Vargas and Duncan Williams and Phil Crone and Xiyang Luo and Igor Karpov and Jyn Shan and Terry Thurk and Robin Strudel and Paul Voigtlaender and Piyush Patil and Tim Dozat and Ali Khodaei and Sahil Singla and Piotr Ambroszczyk and Qiyin Wu and Yifan Chang and Brian Roark and Chaitra Hegde and Tianli Ding and Angelos Filos and Zhongru Wu and André Susano Pinto and Shuang Liu and Saarthak Khanna and Aditya Pandey and Siobhan Mcloughlin and Qiujia Li and Sam Haves and Allan Zhou and Elena Buchatskaya and Isabel Leal and Peter de Boursac and Nami Akazawa and Nina Anderson and Terry Chen and Krishna Somandepalli and Chen Liang and Sheela Goenka and Stephanie Winkler and Alexander Grushetsky and Yifan Ding and Jamie Smith and Fan Ye and Jordi Pont-Tuset and Eric Li and Ruichao Li and Tomer Golany and Dawid Wegner and Tao Jiang and Omer Barak and Yuan Shangguan and Eszter Vértes and Renee Wong and Jörg Bornschein and Alex Tudor and Michele Bevilacqua and Tom Schaul and Ankit Singh Rawat and Yang Zhao and Kyriakos Axiotis and Lei Meng and Cory McLean and Jonathan Lai and Jennifer Beattie and Nate Kushman and Yaxin Liu and Blair Kutzman and Fiona Lang and Jingchen Ye and Praneeth Netrapalli and Pushkar Mishra and Myriam Khan and Megha Goel and Rob Willoughby and David Tian and Honglei Zhuang and JD Chen and Zak Tsai and Tasos Kementsietsidis and Arjun Khare and James Keeling and Keyang Xu and Nathan Waters and Florent Altché and Ashok Popat and Bhavishya Mittal and David Saxton and Dalia El Badawy and Michael Mathieu and Zheng Zheng and Hao Zhou and Nishant Ranka and Richard Shin and Qingnan Duan and Tim Salimans and Ioana Mihailescu and Uri Shaham and Ming-Wei Chang and Yannis Assael and Nishanth Dikkala and Martin Izzard and Vincent Cohen-Addad and Cat Graves and Vlad Feinberg and Grace Chung and DJ Strouse and Danny Karmon and Sahand Sharifzadeh and Zoe Ashwood and Khiem Pham and Jon Blanton and Alex Vasiloff and Jarred Barber and Mark Geller and Aurick Zhou and Fedir Zubach and Tzu-Kuo Huang and Lei Zhang and Himanshu Gupta and Matt Young and Julia Proskurnia and Ronny Votel and Valentin Gabeur and Gabriel Barcik and Aditya Tripathi and Hongkun Yu and Geng Yan and Beer Changpinyo and Filip Pavetić and Amy Coyle and Yasuhisa Fujii and Jorge Gonzalez Mendez and Tianhao Zhou and Harish Rajamani and Blake Hechtman and Eddie Cao and Da-Cheng Juan and Yi-Xuan Tan and Valentin Dalibard and Yilun Du and Natalie Clay and Kaisheng Yao and Wenhao Jia and Dimple Vijaykumar and Yuxiang Zhou and Xinyi Bai and Wei-Chih Hung and Steven Pecht and Georgi Todorov and Nikhil Khadke and Pramod Gupta and Preethi Lahoti and Arnaud Autef and Karthik Duddu and James Lee-Thorp and Alexander Bykovsky and Tautvydas Misiunas and Sebastian Flennerhag and Santhosh Thangaraj and Jed McGiffin and Zack Nado and Markus Kunesch and Andreas Noever and Amir Hertz and Marco Liang and Victor Stone and Evan Palmer and Samira Daruki and Arijit Pramanik and Siim Põder and Austin Kyker and Mina Khan and Evgeny Sluzhaev and Marvin Ritter and Avraham Ruderman and Wenlei Zhou and Chirag Nagpal and Kiran Vodrahalli and George Necula and Paul Barham and Ellie Pavlick and Jay Hartford and Izhak Shafran and Long Zhao and Maciej Mikuła and Tom Eccles and Hidetoshi Shimokawa and Kanav Garg and Luke Vilnis and Hanwen Chen and Ilia Shumailov and Kuang-Huei Lee and Abdelrahman Abdelhamed and Meiyan Xie and Vered Cohen and Ester Hlavnova and Dan Malkin and Chawin Sitawarin and James Lottes and Pauline Coquinot and Tianli Yu and Sandeep Kumar and Jingwei Zhang and Aroma Mahendru and Zafarali Ahmed and James Martens and Tao Chen and Aviel Boag and Daiyi Peng and Coline Devin and Arseniy Klimovskiy and Mary Phuong and Danny Vainstein and Jin Xie and Bhuvana Ramabhadran and Nathan Howard and Xinxin Yu and Gitartha Goswami and Jingyu Cui and Sam Shleifer and Mario Pinto and Chih-Kuan Yeh and Ming-Hsuan Yang and Sara Javanmardi and Dan Ethier and Chace Lee and Jordi Orbay and Suyog Kotecha and Carla Bromberg and Pete Shaw and James Thornton and Adi Gerzi Rosenthal and Shane Gu and Matt Thomas and Ian Gemp and Aditya Ayyar and Asahi Ushio and Aarush Selvan and Joel Wee and Chenxi Liu and Maryam Majzoubi and Weiren Yu and Jake Abernethy and Tyler Liechty and Renke Pan and Hoang Nguyen and Qiong and Hu and Sarah Perrin and Abhinav Arora and Emily Pitler and Weiyi Wang and Kaushik Shivakumar and Flavien Prost and Ben Limonchik and Jing Wang and Yi Gao and Timothee Cour and Shyamal Buch and Huan Gui and Maria Ivanova and Philipp Neubeck and Kelvin Chan and Lucy Kim and Huizhong Chen and Naman Goyal and Da-Woon Chung and Lu Liu and Yao Su and Anastasia Petrushkina and Jiajun Shen and Armand Joulin and Yuanzhong Xu and Stein Xudong Lin and Yana Kulizhskaya and Ciprian Chelba and Shobha Vasudevan and Eli Collins and Vasilisa Bashlovkina and Tony Lu and Doug Fritz and Jongbin Park and Yanqi Zhou and Chen Su and Richard Tanburn and Mikhail Sushkov and Mitchelle Rasquinha and Jinning Li and Jennifer Prendki and Yiming Li and Pallavi LV and Shriya Sharma and Hen Fitoussi and Hui Huang and Andrew Dai and Phuong Dao and Mike Burrows and Henry Prior and Danfeng Qin and Golan Pundak and Lars Lowe Sjoesund and Art Khurshudov and Zhenkai Zhu and Albert Webson and Elizabeth Kemp and Tat Tan and Saurabh Agrawal and Susie Sargsyan and Liqun Cheng and Jim Stephan and Tom Kwiatkowski and David Reid and Arunkumar Byravan and Assaf Hurwitz Michaely and Nicolas Heess and Luowei Zhou and Sonam Goenka and Viral Carpenter and Anselm Levskaya and Bo Wang and Reed Roberts and Rémi Leblond and Sharat Chikkerur and Stav Ginzburg and Max Chang and Robert Riachi and Chuqiao and Xu and Zalán Borsos and Michael Pliskin and Julia Pawar and Morgane Lustman and Hannah Kirkwood and Ankit Anand and Aditi Chaudhary and Norbert Kalb and Kieran Milan and Sean Augenstein and Anna Goldie and Laurel Prince and Karthik Raman and Yanhua Sun and Vivian Xia and Aaron Cohen and Zhouyuan Huo and Josh Camp and Seher Ellis and Lukas Zilka and David Vilar Torres and Lisa Patel and Sho Arora and Betty Chan and Jonas Adler and Kareem Ayoub and Jacky Liang and Fayaz Jamil and Jiepu Jiang and Simon Baumgartner and Haitian Sun and Yael Karov and Yaroslav Akulov and Hui Zheng and Irene Cai and Claudio Fantacci and James Rubin and Alex Rav Acha and Mengchao Wang and Nina D'Souza and Rohit Sathyanarayana and Shengyang Dai and Simon Rowe and Andrey Simanovsky and Omer Goldman and Yuheng Kuang and Xiaoyue Pan and Andrew Rosenberg and Tania Rojas-Esponda and Praneet Dutta and Amy Zeng and Irina Jurenka and Greg Farquhar and Yamini Bansal and Shariq Iqbal and Becca Roelofs and Ga-Young Joung and Parker Beak and Changwan Ryu and Ryan Poplin and Yan Wu and Jean-Baptiste Alayrac and Senaka Buthpitiya and Olaf Ronneberger and Caleb Habtegebriel and Wei Li and Paul Cavallaro and Aurora Wei and Guy Bensky and Timo Denk and Harish Ganapathy and Jeff Stanway and Pratik Joshi and Francesco Bertolini and Jessica Lo and Olivia Ma and Zachary Charles and Geta Sampemane and Himanshu Sahni and Xu Chen and Harry Askham and David Gaddy and Peter Young and Jiewen Tan and Matan Eyal and Arthur Bražinskas and Li Zhong and Zhichun Wu and Mark Epstein and Kai Bailey and Andrew Hard and Kamyu Lee and Sasha Goldshtein and Alex Ruiz and Mohammed Badawi and Matthias Lochbrunner and JK Kearns and Ashley Brown and Fabio Pardo and Theophane Weber and Haichuan Yang and Pan-Pan Jiang and Berkin Akin and Zhao Fu and Marcus Wainwright and Chi Zou and Meenu Gaba and Pierre-Antoine Manzagol and Wendy Kan and Yang Song and Karina Zainullina and Rui Lin and Jeongwoo Ko and Salil Deshmukh and Apoorv Jindal and James Svensson and Divya Tyam and Heri Zhao and Christine Kaeser-Chen and Scott Baird and Pooya Moradi and Jamie Hall and Qiuchen Guo and Vincent Tsang and Bowen Liang and Fernando Pereira and Suhas Ganesh and Ivan Korotkov and Jakub Adamek and Sridhar Thiagarajan and Vinh Tran and Charles Chen and Chris Tar and Sanil Jain and Ishita Dasgupta and Taylan Bilal and David Reitter and Kai Zhao and Giulia Vezzani and Yasmin Gehman and Pulkit Mehta and Lauren Beltrone and Xerxes Dotiwalla and Sergio Guadarrama and Zaheer Abbas and Stefani Karp and Petko Georgiev and Chun-Sung Ferng and Marc Brockschmidt and Liqian Peng and Christoph Hirnschall and Vikas Verma and Yingying Bi and Ying Xiao and Avigail Dabush and Kelvin Xu and Phil Wallis and Randall Parker and Qifei Wang and Yang Xu and Ilkin Safarli and Dinesh Tewari and Yin Zhang and Seungyeon Kim and Andrea Gesmundo and Mackenzie Thomas and Sergey Levi and Ahmed Chowdhury and Kanishka Rao and Peter Garst and Sam Conway-Rahman and Helen Ran and Kay McKinney and Zhisheng Xiao and Wenhao Yu and Rohan Agrawal and Axel Stjerngren and Catalin Ionescu and Jingjing Chen and Vivek Sharma and Justin Chiu and Fei Liu and Ken Franko and Clayton Sanford and Xingyu Cai and Paul Michel and Sanjay Ganapathy and Jane Labanowski and Zachary Garrett and Ben Vargas and Sean Sun and Bryan Gale and Thomas Buschmann and Guillaume Desjardins and Nimesh Ghelani and Palak Jain and Mudit Verma and Chulayuth Asawaroengchai and Julian Eisenschlos and Jitendra Harlalka and Hideto Kazawa and Don Metzler and Joshua Howland and Ying Jian and Jake Ades and Viral Shah and Tynan Gangwani and Seungji Lee and Roman Ring and Steven M. Hernandez and Dean Reich and Amer Sinha and Ashutosh Sathe and Joe Kovac and Ashleah Gill and Ajay Kannan and Andrea D'olimpio and Martin Sevenich and Jay Whang and Been Kim and Khe Chai Sim and Jilin Chen and Jiageng Zhang and Shuba Lall and Yossi Matias and Bill Jia and Abe Friesen and Sara Nasso and Ashish Thapliyal and Bryan Perozzi and Ting Yu and Anna Shekhawat and Safeen Huda and Peter Grabowski and Eric Wang and Ashwin Sreevatsa and Hilal Dib and Mehadi Hassen and Parker Schuh and Vedrana Milutinovic and Chris Welty and Michael Quinn and Ali Shah and Bangju Wang and Gabe Barth-Maron and Justin Frye and Natalie Axelsson and Tao Zhu and Yukun Ma and Irene Giannoumis and Hanie Sedghi and Chang Ye and Yi Luan and Kevin Aydin and Bilva Chandra and Vivek Sampathkumar and Ronny Huang and Victor Lavrenko and Ahmed Eleryan and Zhi Hong and Steven Hansen and Sara Mc Carthy and Bidisha Samanta and Domagoj Ćevid and Xin Wang and Fangtao Li and Michael Voznesensky and Matt Hoffman and Andreas Terzis and Vikash Sehwag and Gil Fidel and Luheng He and Mu Cai and Yanzhang He and Alex Feng and Martin Nikoltchev and Samrat Phatale and Jason Chase and Rory Lawton and Ming Zhang and Tom Ouyang and Manuel Tragut and Mehdi Hafezi Manshadi and Arjun Narayanan and Jiaming Shen and Xu Gao and Tolga Bolukbasi and Nick Roy and Xin Li and Daniel Golovin and Liviu Panait and Zhen Qin and Guangxing Han and Thomas Anthony and Sneha Kudugunta and Viorica Patraucean and Aniket Ray and Xinyun Chen and Xiaochen Yang and Tanuj Bhatia and Pranav Talluri and Alex Morris and Andrija Ražnatović and Bethanie Brownfield and James An and Sheng Peng and Patrick Kane and Ce Zheng and Nico Duduta and Joshua Kessinger and James Noraky and Siqi Liu and Keran Rong and Petar Veličković and Keith Rush and Alex Goldin and Fanny Wei and Shiva Mohan Reddy Garlapati and Caroline Pantofaru and Okwan Kwon and Jianmo Ni and Eric Noland and Julia Di Trapani and Françoise Beaufays and Abhijit Guha Roy and Yinlam Chow and Aybuke Turker and Geoffrey Cideron and Lantao Mei and Jon Clark and Qingyun Dou and Matko Bošnjak and Ralph Leith and Yuqing Du and Amir Yazdanbakhsh and Milad Nasr and Chester Kwak and Suraj Satishkumar Sheth and Alex Kaskasoli and Ankesh Anand and Balaji Lakshminarayanan and Sammy Jerome and David Bieber and Chun-Te Chu and Alexandre Senges and Tianxiao Shen and Mukund Sridhar and Ndaba Ndebele and Benjamin Beyret and Shakir Mohamed and Mia Chen and Markus Freitag and Jiaxian Guo and Luyang Liu and Paul Roit and Heng Chen and Shen Yan and Tom Stone and JD Co-Reyes and Jeremy Cole and Salvatore Scellato and Shekoofeh Azizi and Hadi Hashemi and Alicia Jin and Anand Iyer and Marcella Valentine and András György and Arun Ahuja and Daniel Hernandez Diaz and Chen-Yu Lee and Nathan Clement and Weize Kong and Drew Garmon and Ishaan Watts and Kush Bhatia and Khyatti Gupta and Matt Miecnikowski and Hugo Vallet and Ankur Taly and Edward Loper and Saket Joshi and James Atwood and Jo Chick and Mark Collier and Fotis Iliopoulos and Ryan Trostle and Beliz Gunel and Ramiro Leal-Cavazos and Arnar Mar Hrafnkelsson and Michael Guzman and Xiaoen Ju and Andy Forbes and Jesse Emond and Kushal Chauhan and Ben Caine and Li Xiao and Wenjun Zeng and Alexandre Moufarek and Daniel Murphy and Maya Meng and Nitish Gupta and Felix Riedel and Anil Das and Elijah Lawal and Shashi Narayan and Tiberiu Sosea and James Swirhun and Linda Friso and Behnam Neyshabur and Jing Lu and Sertan Girgin and Michael Wunder and Edouard Yvinec and Aroonalok Pyne and Victor Carbune and Shruti Rijhwani and Yang Guo and Tulsee Doshi and Anton Briukhov and Max Bain and Ayal Hitron and Xuanhui Wang and Ashish Gupta and Ke Chen and Cosmo Du and Weiyang Zhang and Dhruv Shah and Arjun Akula and Max Dylla and Ashyana Kachra and Weicheng Kuo and Tingting Zou and Lily Wang and Luyao Xu and Jifan Zhu and Justin Snyder and Sachit Menon and Orhan Firat and Igor Mordatch and Yuan Yuan and Natalia Ponomareva and Rory Blevins and Lawrence Moore and Weijun Wang and Phil Chen and Martin Scholz and Artur Dwornik and Jason Lin and Sicheng Li and Diego Antognini and Te I and Xiaodan Song and Matt Miller and Uday Kalra and Adam Raveret and Oscar Akerlund and Felix Wu and Andrew Nystrom and Namrata Godbole and Tianqi Liu and Hannah DeBalsi and Jewel Zhao and Buhuang Liu and Avi Caciularu and Lauren Lax and Urvashi Khandelwal and Victoria Langston and Eric Bailey and Silvio Lattanzi and Yufei Wang and Neel Kovelamudi and Sneha Mondal and Guru Guruganesh and Nan Hua and Ofir Roval and Paweł Wesołowski and Rishikesh Ingale and Jonathan Halcrow and Tim Sohn and Christof Angermueller and Bahram Raad and Eli Stickgold and Eva Lu and Alec Kosik and Jing Xie and Timothy Lillicrap and Austin Huang and Lydia Lihui Zhang and Dominik Paulus and Clement Farabet and Alex Wertheim and Bing Wang and Rishabh Joshi and Chu-ling Ko and Yonghui Wu and Shubham Agrawal and Lily Lin and XiangHai Sheng and Peter Sung and Tyler Breland-King and Christina Butterfield and Swapnil Gawde and Sumeet Singh and Qiao Zhang and Raj Apte and Shilpa Shetty and Adrian Hutter and Tao Li and Elizabeth Salesky and Federico Lebron and Jonni Kanerva and Michela Paganini and Arthur Nguyen and Rohith Vallu and Jan-Thorsten Peter and Sarmishta Velury and David Kao and Jay Hoover and Anna Bortsova and Colton Bishop and Shoshana Jakobovits and Alessandro Agostini and Alekh Agarwal and Chang Liu and Charles Kwong and Sasan Tavakkol and Ioana Bica and Alex Greve and Anirudh GP and Jake Marcus and Le Hou and Tom Duerig and Rivka Moroshko and Dave Lacey and Andy Davis and Julien Amelot and Guohui Wang and Frank Kim and Theofilos Strinopoulos and Hui Wan and Charline Le Lan and Shankar Krishnan and Haotian Tang and Peter Humphreys and Junwen Bai and Idan Heimlich Shtacher and Diego Machado and Chenxi Pang and Ken Burke and Dangyi Liu and Renga Aravamudhan and Yue Song and Ed Hirst and Abhimanyu Singh and Brendan Jou and Liang Bai and Francesco Piccinno and Chuyuan Kelly Fu and Robin Alazard and Barak Meiri and Daniel Winter and Charlie Chen and Mingda Zhang and Jens Heitkaemper and John Lambert and Jinhyuk Lee and Alexander Frömmgen and Sergey Rogulenko and Pranav Nair and Paul Niemczyk and Anton Bulyenov and Bibo Xu and Hadar Shemtov and Morteza Zadimoghaddam and Serge Toropov and Mateo Wirth and Hanjun Dai and Sreenivas Gollapudi and Daniel Zheng and Alex Kurakin and Chansoo Lee and Kalesha Bullard and Nicolas Serrano and Ivana Balazevic and Yang Li and Johan Schalkwyk and Mark Murphy and Mingyang Zhang and Kevin Sequeira and Romina Datta and Nishant Agrawal and Charles Sutton and Nithya Attaluri and Mencher Chiang and Wael Farhan and Gregory Thornton and Kate Lin and Travis Choma and Hung Nguyen and Kingshuk Dasgupta and Dirk Robinson and Iulia Comşa and Michael Riley and Arjun Pillai and Basil Mustafa and Ben Golan and Amir Zandieh and Jean-Baptiste Lespiau and Billy Porter and David Ross and Sujeevan Rajayogam and Mohit Agarwal and Subhashini Venugopalan and Bobak Shahriari and Qiqi Yan and Hao Xu and Taylor Tobin and Pavel Dubov and Hongzhi Shi and Adrià Recasens and Anton Kovsharov and Sebastian Borgeaud and Lucio Dery and Shanthal Vasanth and Elena Gribovskaya and Linhai Qiu and Mahdis Mahdieh and Wojtek Skut and Elizabeth Nielsen and CJ Zheng and Adams Yu and Carrie Grimes Bostock and Shaleen Gupta and Aaron Archer and Chris Rawles and Elinor Davies and Alexey Svyatkovskiy and Tomy Tsai and Yoni Halpern and Christian Reisswig and Bartek Wydrowski and Bo Chang and Joan Puigcerver and Mor Hazan Taege and Jian Li and Eva Schnider and Xinjian Li and Dragos Dena and Yunhan Xu and Umesh Telang and Tianze Shi and Heiga Zen and Kyle Kastner and Yeongil Ko and Neesha Subramaniam and Aviral Kumar and Pete Blois and Zhuyun Dai and John Wieting and Yifeng Lu and Yoel Zeldes and Tian Xie and Anja Hauth and Alexandru Ţifrea and Yuqi Li and Sam El-Husseini and Dan Abolafia and Howard Zhou and Wen Ding and Sahra Ghalebikesabi and Carlos Guía and Andrii Maksai and Ágoston Weisz and Sercan Arik and Nick Sukhanov and Aga Świetlik and Xuhui Jia and Luo Yu and Weiyue Wang and Mark Brand and Dawn Bloxwich and Sean Kirmani and Zhe Chen and Alec Go and Pablo Sprechmann and Nithish Kannen and Alen Carin and Paramjit Sandhu and Isabel Edkins and Leslie Nooteboom and Jai Gupta and Loren Maggiore and Javad Azizi and Yael Pritch and Pengcheng Yin and Mansi Gupta and Danny Tarlow and Duncan Smith and Desi Ivanov and Mohammad Babaeizadeh and Ankita Goel and Satish Kambala and Grace Chu and Matej Kastelic and Michelle Liu and Hagen Soltau and Austin Stone and Shivani Agrawal and Min Kim and Kedar Soparkar and Srinivas Tadepalli and Oskar Bunyan and Rachel Soh and Arvind Kannan and DY Kim and Blake JianHang Chen and Afief Halumi and Sudeshna Roy and Yulong Wang and Olcan Sercinoglu and Gena Gibson and Sijal Bhatnagar and Motoki Sano and Daniel von Dincklage and Qingchun Ren and Blagoj Mitrevski and Mirek Olšák and Jennifer She and Carl Doersch and Jilei and Wang and Bingyuan Liu and Qijun Tan and Tamar Yakar and Tris Warkentin and Alex Ramirez and Carl Lebsack and Josh Dillon and Rajiv Mathews and Tom Cobley and Zelin Wu and Zhuoyuan Chen and Jon Simon and Swaroop Nath and Tara Sainath and Alexei Bendebury and Ryan Julian and Bharath Mankalale and Daria Ćurko and Paulo Zacchello and Adam R. Brown and Kiranbir Sodhia and Heidi Howard and Sergi Caelles and Abhinav Gupta and Gareth Evans and Anna Bulanova and Lesley Katzen and Roman Goldenberg and Anton Tsitsulin and Joe Stanton and Benoit Schillings and Vitaly Kovalev and Corey Fry and Rushin Shah and Kuo Lin and Shyam Upadhyay and Cheng Li and Soroush Radpour and Marcello Maggioni and Jing Xiong and Lukas Haas and Jenny Brennan and Aishwarya Kamath and Nikolay Savinov and Arsha Nagrani and Trevor Yacovone and Ryan Kappedal and Kostas Andriopoulos and Li Lao and YaGuang Li and Grigory Rozhdestvenskiy and Kazuma Hashimoto and Andrew Audibert and Sophia Austin and Daniel Rodriguez and Anian Ruoss and Garrett Honke and Deep Karkhanis and Xi Xiong and Qing Wei and James Huang and Zhaoqi Leng and Vittal Premachandran and Stan Bileschi and Georgios Evangelopoulos and Thomas Mensink and Jay Pavagadhi and Denis Teplyashin and Paul Chang and Linting Xue and Garrett Tanzer and Sally Goldman and Kaushal Patel and Shixin Li and Jeremy Wiesner and Ivy Zheng and Ian Stewart-Binks and Jie Han and Zhi Li and Liangchen Luo and Karel Lenc and Mario Lučić and Fuzhao Xue and Ryan Mullins and Alexey Guseynov and Chung-Ching Chang and Isaac Galatzer-Levy and Adam Zhang and Garrett Bingham and Grace Hu and Ale Hartman and Yue Ma and Jordan Griffith and Alex Irpan and Carey Radebaugh and Summer Yue and Lijie Fan and Victor Ungureanu and Christina Sorokin and Hannah Teufel and Peiran Li and Rohan Anil and Dimitris Paparas and Todd Wang and Chu-Cheng Lin and Hui Peng and Megan Shum and Goran Petrovic and Demetra Brady and Richard Nguyen and Klaus Macherey and Zhihao Li and Harman Singh and Madhavi Yenugula and Mariko Iinuma and Xinyi Chen and Kavya Kopparapu and Alexey Stern and Shachi Dave and Chandu Thekkath and Florence Perot and Anurag Kumar and Fangda Li and Yang Xiao and Matthew Bilotti and Mohammad Hossein Bateni and Isaac Noble and Lisa Lee and Amelio Vázquez-Reina and Julian Salazar and Xiaomeng Yang and Boyu Wang and Ela Gruzewska and Anand Rao and Sindhu Raghuram and Zheng Xu and Eyal Ben-David and Jieru Mei and Sid Dalmia and Zhaoyi Zhang and Yuchen Liu and Gagan Bansal and Helena Pankov and Steven Schwarcz and Andrea Burns and Christine Chan and Sumit Sanghai and Ricky Liang and Ethan Liang and Antoine He and Amy Stuart and Arun Narayanan and Yukun Zhu and Christian Frank and Bahar Fatemi and Amit Sabne and Oran Lang and Indro Bhattacharya and Shane Settle and Maria Wang and Brendan McMahan and Andrea Tacchetti and Livio Baldini Soares and Majid Hadian and Serkan Cabi and Timothy Chung and Nikita Putikhin and Gang Li and Jeremy Chen and Austin Tarango and Henryk Michalewski and Mehran Kazemi and Hussain Masoom and Hila Sheftel and Rakesh Shivanna and Archita Vadali and Ramona Comanescu and Doug Reid and Joss Moore and Arvind Neelakantan and Michaël Sander and Jonathan Herzig and Aviv Rosenberg and Mostafa Dehghani and JD Choi and Michael Fink and Reid Hayes and Eric Ge and Shitao Weng and Chia-Hua Ho and John Karro and Kalpesh Krishna and Lam Nguyen Thiet and Amy Skerry-Ryan and Daniel Eppens and Marco Andreetto and Navin Sarma and Silvano Bonacina and Burcu Karagol Ayan and Megha Nawhal and Zhihao Shan and Mike Dusenberry and Shantanu Thakoor and Sagar Gubbi and Duc Dung Nguyen and Reut Tsarfaty and Samuel Albanie and Jovana Mitrović and Meet Gandhi and Bo-Juen Chen and Alessandro Epasto and Georgi Stephanov and Ye Jin and Samuel Gehman and Aida Amini and Jack Weber and Feryal Behbahani and Shawn Xu and Miltos Allamanis and Xi Chen and Myle Ott and Claire Sha and Michal Jastrzebski and Hang Qi and David Greene and Xinyi Wu and Abodunrinwa Toki and Daniel Vlasic and Jane Shapiro and Ragha Kotikalapudi and Zhe Shen and Takaaki Saeki and Sirui Xie and Albin Cassirer and Shikhar Bharadwaj and Tatsuya Kiyono and Srinadh Bhojanapalli and Elan Rosenfeld and Sam Ritter and Jieming Mao and João Gabriel Oliveira and Zoltan Egyed and Bernd Bandemer and Emilio Parisotto and Keisuke Kinoshita and Juliette Pluto and Petros Maniatis and Steve Li and Yaohui Guo and Golnaz Ghiasi and Jean Tarbouriech and Srimon Chatterjee and Julie Jin and Katrina and Xu and Jennimaria Palomaki and Séb Arnold and Madhavi Sewak and Federico Piccinini and Mohit Sharma and Ben Albrecht and Sean Purser-haskell and Ashwin Vaswani and Chongyan Chen and Matheus Wisniewski and Qin Cao and John Aslanides and Nguyet Minh Phu and Maximilian Sieb and Lauren Agubuzu and Anne Zheng and Daniel Sohn and Marco Selvi and Anders Andreassen and Krishan Subudhi and Prem Eruvbetine and Oliver Woodman and Tomas Mery and Sebastian Krause and Xiaoqi Ren and Xiao Ma and Jincheng Luo and Dawn Chen and Wei Fan and Henry Griffiths and Christian Schuler and Alice Li and Shujian Zhang and Jean-Michel Sarr and Shixin Luo and Riccardo Patana and Matthew Watson and Dani Naboulsi and Michael Collins and Sailesh Sidhwani and Emiel Hoogeboom and Sharon Silver and Emily Caveness and Xiaokai Zhao and Mikel Rodriguez and Maxine Deines and Libin Bai and Patrick Griffin and Marco Tagliasacchi and Emily Xue and Spandana Raj Babbula and Bo Pang and Nan Ding and Gloria Shen and Elijah Peake and Remi Crocker and Shubha Srinivas Raghvendra and Danny Swisher and Woohyun Han and Richa Singh and Ling Wu and Vladimir Pchelin and Tsendsuren Munkhdalai and Dana Alon and Geoff Bacon and Efren Robles and Jannis Bulian and Melvin Johnson and George Powell and Felipe Tiengo Ferreira and Yaoyiran Li and Frederik Benzing and Mihajlo Velimirović and Hubert Soyer and William Kong and Tony and Nguyên and Zhen Yang and Jeremiah Liu and Joost van Amersfoort and Daniel Gillick and Baochen Sun and Nathalie Rauschmayr and Katie Zhang and Serena Zhan and Tao Zhou and Alexey Frolov and Chengrun Yang and Denis Vnukov and Louis Rouillard and Hongji Li and Amol Mandhane and Nova Fallen and Rajesh Venkataraman and Clara Huiyi Hu and Jennifer Brennan and Jenny Lee and Jerry Chang and Martin Sundermeyer and Zhufeng Pan and Rosemary Ke and Simon Tong and Alex Fabrikant and William Bono and Jindong Gu and Ryan Foley and Yiran Mao and Manolis Delakis and Dhruva Bhaswar and Roy Frostig and Nick Li and Avital Zipori and Cath Hope and Olga Kozlova and Swaroop Mishra and Josip Djolonga and Craig Schiff and Majd Al Merey and Eleftheria Briakou and Peter Morgan and Andy Wan and Avinatan Hassidim and RJ Skerry-Ryan and Kuntal Sengupta and Mary Jasarevic and Praveen Kallakuri and Paige Kunkle and Hannah Brennan and Tom Lieber and Hassan Mansoor and Julian Walker and Bing Zhang and Annie Xie and Goran Žužić and Adaeze Chukwuka and Alex Druinsky and Donghyun Cho and Rui Yao and Ferjad Naeem and Shiraz Butt and Eunyoung Kim and Zhipeng Jia and Mandy Jordan and Adam Lelkes and Mark Kurzeja and Sophie Wang and James Zhao and Andrew Over and Abhishek Chakladar and Marcel Prasetya and Neha Jha and Sriram Ganapathy and Yale Cong and Prakash Shroff and Carl Saroufim and Sobhan Miryoosefi and Mohamed Hammad and Tajwar Nasir and Weijuan Xi and Yang Gao and Young Maeng and Ben Hora and Chin-Yi Cheng and Parisa Haghani and Yoad Lewenberg and Caden Lu and Martin Matysiak and Naina Raisinghani and Huiyu Wang and Lexi Baugher and Rahul Sukthankar and Minh Giang and John Schultz and Noah Fiedel and Minmin Chen and Cheng-Chun Lee and Tapomay Dey and Hao Zheng and Shachi Paul and Celine Smith and Andy Ly and Yicheng Wang and Rishabh Bansal and Bartek Perz and Susanna Ricco and Stasha Blank and Vaishakh Keshava and Deepak Sharma and Marvin Chow and Kunal Lad and Komal Jalan and Simon Osindero and Craig Swanson and Jacob Scott and Anastasija Ilić and Xiaowei Li and Siddhartha Reddy Jonnalagadda and Afzal Shama Soudagar and Yan Xiong and Bat-Orgil Batsaikhan and Daniel Jarrett and Naveen Kumar and Maulik Shah and Matt Lawlor and Austin Waters and Mark Graham and Rhys May and Sabela Ramos and Sandra Lefdal and Zeynep Cankara and Nacho Cano and Brendan O'Donoghue and Jed Borovik and Frederick Liu and Jordan Grimstad and Mahmoud Alnahlawi and Katerina Tsihlas and Tom Hudson and Nikolai Grigorev and Yiling Jia and Terry Huang and Tobenna Peter Igwe and Sergei Lebedev and Xiaodan Tang and Igor Krivokon and Frankie Garcia and Melissa Tan and Eric Jia and Peter Stys and Shikhar Vashishth and Yu Liang and Balaji Venkatraman and Chenjie Gu and Anastasios Kementsietsidis and Chen Zhu and Junehyuk Jung and Yunfei Bai and Mohammad Javad Hosseini and Faruk Ahmed and Aditya Gupta and Xin Yuan and Shereen Ashraf and Shitij Nigam and Gautam Vasudevan and Pranjal Awasthi and Adi Mayrav Gilady and Zelda Mariet and Ramy Eskander and Haiguang Li and Hexiang Hu and Guillermo Garrido and Philippe Schlattner and George Zhang and Rohun Saxena and Petar Dević and Kritika Muralidharan and Ashwin Murthy and Yiqian Zhou and Min Choi and Arissa Wongpanich and Zhengdong Wang and Premal Shah and Yuntao Xu and Yiling Huang and Stephen Spencer and Alice Chen and James Cohan and Junjie Wang and Jonathan Tompson and Junru Wu and Ruba Haroun and Haiqiong Li and Blanca Huergo and Fan Yang and Tongxin Yin and James Wendt and Michael Bendersky and Rahma Chaabouni and Javier Snaider and Johan Ferret and Abhishek Jindal and Tara Thompson and Andrew Xue and Will Bishop and Shubham Milind Phal and Archit Sharma and Yunhsuan Sung and Prabakar Radhakrishnan and Mo Shomrat and Reeve Ingle and Roopali Vij and Justin Gilmer and Mihai Dorin Istin and Sam Sobell and Yang Lu and Emily Nottage and Dorsa Sadigh and Jeremiah Willcock and Tingnan Zhang and Steve Xu and Sasha Brown and Katherine Lee and Gary Wang and Yun Zhu and Yi Tay and Cheolmin Kim and Audrey Gutierrez and Abhanshu Sharma and Yongqin Xian and Sungyong Seo and Claire Cui and Elena Pochernina and Cip Baetu and Krzysztof Jastrzębski and Mimi Ly and Mohamed Elhawaty and Dan Suh and Eren Sezener and Pidong Wang and Nancy Yuen and George Tucker and Jiahao Cai and Zuguang Yang and Cindy Wang and Alex Muzio and Hai Qian and Jae Yoo and Derek Lockhart and Kevin R. McKee and Mandy Guo and Malika Mehrotra and Artur Mendonça and Sanket Vaibhav Mehta and Sherry Ben and Chetan Tekur and Jiaqi Mu and Muye Zhu and Victoria Krakovna and Hongrae Lee and AJ Maschinot and Sébastien Cevey and HyunJeong Choe and Aijun Bai and Hansa Srinivasan and Derek Gasaway and Nick Young and Patrick Siegler and Dan Holtmann-Rice and Vihari Piratla and Kate Baumli and Roey Yogev and Alex Hofer and Hado van Hasselt and Svetlana Grant and Yuri Chervonyi and David Silver and Andrew Hogue and Ayushi Agarwal and Kathie Wang and Preeti Singh and Four Flynn and Josh Lipschultz and Robert David and Lizzetth Bellot and Yao-Yuan Yang and Long Le and Filippo Graziano and Kate Olszewska and Kevin Hui and Akanksha Maurya and Nikos Parotsidis and Weijie Chen and Tayo Oguntebi and Joe Kelley and Anirudh Baddepudi and Johannes Mauerer and Gregory Shaw and Alex Siegman and Lin Yang and Shravya Shetty and Subhrajit Roy and Yunting Song and Wojciech Stokowiec and Ryan Burnell and Omkar Savant and Robert Busa-Fekete and Jin Miao and Samrat Ghosh and Liam MacDermed and Phillip Lippe and Mikhail Dektiarev and Zach Behrman and Fabian Mentzer and Kelvin Nguyen and Meng Wei and Siddharth Verma and Chris Knutsen and Sudeep Dasari and Zhipeng Yan and Petr Mitrichev and Xingyu Wang and Virat Shejwalkar and Jacob Austin and Srinivas Sunkara and Navneet Potti and Yan Virin and Christian Wright and Gaël Liu and Oriana Riva and Etienne Pot and Greg Kochanski and Quoc Le and Gargi Balasubramaniam and Arka Dhar and Yuguo Liao and Adam Bloniarz and Divyansh Shukla and Elizabeth Cole and Jong Lee and Sheng Zhang and Sushant Kafle and Siddharth Vashishtha and Parsa Mahmoudieh and Grace Chen and Raphael Hoffmann and Pranesh Srinivasan and Agustin Dal Lago and Yoav Ben Shalom and Zi Wang and Michael Elabd and Anuj Sharma and Junhyuk Oh and Suraj Kothawade and Maigo Le and Marianne Monteiro and Shentao Yang and Kaiz Alarakyia and Robert Geirhos and Diana Mincu and Håvard Garnes and Hayato Kobayashi and Soroosh Mariooryad and Kacper Krasowiak and Zhixin and Lai and Shibl Mourad and Mingqiu Wang and Fan Bu and Ophir Aharoni and Guanjie Chen and Abhimanyu Goyal and Vadim Zubov and Ankur Bapna and Elahe Dabir and Nisarg Kothari and Kay Lamerigts and Nicola De Cao and Jeremy Shar and Christopher Yew and Nitish Kulkarni and Dre Mahaarachchi and Mandar Joshi and Zhenhai Zhu and Jared Lichtarge and Yichao Zhou and Hannah Muckenhirn and Vittorio Selo and Oriol Vinyals and Peter Chen and Anthony Brohan and Vaibhav Mehta and Sarah Cogan and Ruth Wang and Ty Geri and Wei-Jen Ko and Wei Chen and Fabio Viola and Keshav Shivam and Lisa Wang and Madeleine Clare Elish and Raluca Ada Popa and Sébastien Pereira and Jianqiao Liu and Raphael Koster and Donnie Kim and Gufeng Zhang and Sayna Ebrahimi and Partha Talukdar and Yanyan Zheng and Petra Poklukar and Ales Mikhalap and Dale Johnson and Anitha Vijayakumar and Mark Omernick and Matt Dibb and Ayush Dubey and Qiong Hu and Apurv Suman and Vaibhav Aggarwal and Ilya Kornakov and Fei Xia and Wing Lowe and Alexey Kolganov and Ted Xiao and Vitaly Nikolaev and Steven Hemingray and Bonnie Li and Joana Iljazi and Mikołaj Rybiński and Ballie Sandhu and Peggy Lu and Thang Luong and Rodolphe Jenatton and Vineetha Govindaraj and Hui and Li and Gabriel Dulac-Arnold and Wonpyo Park and Henry Wang and Abhinit Modi and Jean Pouget-Abadie and Kristina Greller and Rahul Gupta and Robert Berry and Prajit Ramachandran and Jinyu Xie and Liam McCafferty and Jianling Wang and Kilol Gupta and Hyeontaek Lim and Blaž Bratanič and Andy Brock and Ilia Akolzin and Jim Sproch and Dan Karliner and Duhyeon Kim and Adrian Goedeckemeyer and Noam Shazeer and Cordelia Schmid and Daniele Calandriello and Parul Bhatia and Krzysztof Choromanski and Ceslee Montgomery and Dheeru Dua and Ana Ramalho and Helen King and Yue Gao and Lynn Nguyen and David Lindner and Divya Pitta and Oleaser Johnson and Khalid Salama and Diego Ardila and Michael Han and Erin Farnese and Seth Odoom and Ziyue Wang and Xiangzhuo Ding and Norman Rink and Ray Smith and Harshal Tushar Lehri and Eden Cohen and Neera Vats and Tong He and Parthasarathy Gopavarapu and Adam Paszke and Miteyan Patel and Wouter Van Gansbeke and Lucia Loher and Luis Castro and Maria Voitovich and Tamara von Glehn and Nelson George and Simon Niklaus and Zach Eaton-Rosen and Nemanja Rakićević and Erik Jue and Sagi Perel and Carrie Zhang and Yuval Bahat and Angéline Pouget and Zhi Xing and Fantine Huot and Ashish Shenoy and Taylor Bos and Vincent Coriou and Bryan Richter and Natasha Noy and Yaqing Wang and Santiago Ontanon and Siyang Qin and Gleb Makarchuk and Demis Hassabis and Zhuowan Li and Mandar Sharma and Kumaran Venkatesan and Iurii Kemaev and Roxanne Daniel and Shiyu Huang and Saloni Shah and Octavio Ponce and Warren and Chen and Manaal Faruqui and Jialin Wu and Slavica Andačić and Szabolcs Payrits and Daniel McDuff and Tom Hume and Yuan Cao and MH Tessler and Qingze Wang and Yinan Wang and Ivor Rendulic and Eirikur Agustsson and Matthew Johnson and Tanya Lando and Andrew Howard and Sri Gayatri Sundara Padmanabhan and Mayank Daswani and Andrea Banino and Michael Kilgore and Jonathan Heek and Ziwei Ji and Alvaro Caceres and Conglong Li and Nora Kassner and Alexey Vlaskin and Zeyu Liu and Alex Grills and Yanhan Hou and Roykrong Sukkerd and Gowoon Cheon and Nishita Shetty and Larisa Markeeva and Piotr Stanczyk and Tejas Iyer and Yuan Gong and Shawn Gao and Keerthana Gopalakrishnan and Tim Blyth and Malcolm Reynolds and Avishkar Bhoopchand and Misha Bilenko and Dero Gharibian and Vicky Zayats and Aleksandra Faust and Abhinav Singh and Min Ma and Hongyang Jiao and Sudheendra Vijayanarasimhan and Lora Aroyo and Vikas Yadav and Sarah Chakera and Ashwin Kakarla and Vilobh Meshram and Karol Gregor and Gabriela Botea and Evan Senter and Dawei Jia and Geza Kovacs and Neha Sharma and Sebastien Baur and Kai Kang and Yifan He and Lin Zhuo and Marija Kostelac and Itay Laish and Songyou Peng and Louis O'Bryan and Daniel Kasenberg and Girish Ramchandra Rao and Edouard Leurent and Biao Zhang and Sage Stevens and Ana Salazar and Ye Zhang and Ivan Lobov and Jake Walker and Allen Porter and Morgan Redshaw and Han Ke and Abhishek Rao and Alex Lee and Hoi Lam and Michael Moffitt and Jaeyoun Kim and Siyuan Qiao and Terry Koo and Robert Dadashi and Xinying Song and Mukund Sundararajan and Peng Xu and Chizu Kawamoto and Yan Zhong and Clara Barbu and Apoorv Reddy and Mauro Verzetti and Leon Li and George Papamakarios and Hanna Klimczak-Plucińska and Mary Cassin and Koray Kavukcuoglu and Rigel Swavely and Alain Vaucher and Jeffrey Zhao and Ross Hemsley and Michael Tschannen and Heming Ge and Gaurav Menghani and Yang Yu and Natalie Ha and Wei He and Xiao Wu and Maggie Song and Rachel Sterneck and Stefan Zinke and Dan A. Calian and Annie Marsden and Alejandro Cruzado Ruiz and Matteo Hessel and Almog Gueta and Benjamin Lee and Brian Farris and Manish Gupta and Yunjie Li and Mohammad Saleh and Vedant Misra and Kefan Xiao and Piermaria Mendolicchio and Gavin Buttimore and Varvara Krayvanova and Nigamaa Nayakanti and Matthew Wiethoff and Yash Pande and Azalia Mirhoseini and Ni Lao and Jasmine Liu and Yiqing Hua and Angie Chen and Yury Malkov and Dmitry Kalashnikov and Shubham Gupta and Kartik Audhkhasi and Yuexiang Zhai and Sudhindra Kopalle and Prateek Jain and Eran Ofek and Clemens Meyer and Khuslen Baatarsukh and Hana Strejček and Jun Qian and James Freedman and Ricardo Figueira and Michal Sokolik and Olivier Bachem and Raymond Lin and Dia Kharrat and Chris Hidey and Pingmei Xu and Dennis Duan and Yin Li and Muge Ersoy and Richard Everett and Kevin Cen and Rebeca Santamaria-Fernandez and Amir Taubenfeld and Ian Mackinnon and Linda Deng and Polina Zablotskaia and Shashank Viswanadha and Shivanker Goel and Damion Yates and Yunxiao Deng and Peter Choy and Mingqing Chen and Abhishek Sinha and Alex Mossin and Yiming Wang and Arthur Szlam and Susan Hao and Paul Kishan Rubenstein and Metin Toksoz-Exley and Miranda Aperghis and Yin Zhong and Junwhan Ahn and Michael Isard and Olivier Lacombe and Florian Luisier and Chrysovalantis Anastasiou and Yogesh Kalley and Utsav Prabhu and Emma Dunleavy and Shaan Bijwadia and Justin Mao-Jones and Kelly Chen and Rama Pasumarthi and Emily Wood and Adil Dostmohamed and Nate Hurley and Jiri Simsa and Alicia Parrish and Mantas Pajarskas and Matt Harvey and Ondrej Skopek and Yony Kochinski and Javier Rey and Verena Rieser and Denny Zhou and Sun Jae Lee and Trilok Acharya and Guowang Li and Joe Jiang and Xiaofan Zhang and Bryant Gipson and Ethan Mahintorabi and Marco Gelmi and Nima Khajehnouri and Angel Yeh and Kayi Lee and Loic Matthey and Leslie Baker and Trang Pham and Han Fu and Alex Pak and Prakhar Gupta and Cristina Vasconcelos and Adam Sadovsky and Brian Walker and Sissie Hsiao and Patrik Zochbauer and Andreea Marzoca and Noam Velan and Junhao Zeng and Gilles Baechler and Danny Driess and Divya Jain and Yanping Huang and Lizzie Tao and John Maggs and Nir Levine and Jon Schneider and Erika Gemzer and Samuel Petit and Shan Han and Zach Fisher and Dustin Zelle and Courtney Biles and Eugene Ie and Asya Fadeeva and Casper Liu and Juliana Vicente Franco and Adrian Collister and Hao Zhang and Renshen Wang and Ruizhe Zhao and Leandro Kieliger and Kurt Shuster and Rui Zhu and Boqing Gong and Lawrence Chan and Ruoxi Sun and Sujoy Basu and Roland Zimmermann and Jamie Hayes and Abhishek Bapna and Jasper Snoek and Weel Yang and Puranjay Datta and Jad Al Abdallah and Kevin Kilgour and Lu Li and SQ Mah and Yennie Jun and Morgane Rivière and Abhijit Karmarkar and Tammo Spalink and Tao Huang and Lucas Gonzalez and Duc-Hieu Tran and Averi Nowak and John Palowitch and Martin Chadwick and Ellie Talius and Harsh Mehta and Thibault Sellam and Philipp Fränken and Massimo Nicosia and Kyle He and Aditya Kini and David Amos and Sugato Basu and Harrison Jobe and Eleni Shaw and Qiantong Xu and Colin Evans and Daisuke Ikeda and Chaochao Yan and Larry Jin and Lun Wang and Sachin Yadav and Ilia Labzovsky and Ramesh Sampath and Ada Ma and Candice Schumann and Aditya Siddhant and Rohin Shah and John Youssef and Rishabh Agarwal and Natalie Dabney and Alessio Tonioni and Moran Ambar and Jing Li and Isabelle Guyon and Benny Li and David Soergel and Boya Fang and Georgi Karadzhov and Cristian Udrescu and Trieu Trinh and Vikas Raunak and Seb Noury and Dee Guo and Sonal Gupta and Mara Finkelstein and Denis Petek and Lihao Liang and Greg Billock and Pei Sun and David Wood and Yiwen Song and Xiaobin Yu and Tatiana Matejovicova and Regev Cohen and Kalyan Andra and David D'Ambrosio and Zhiwei Deng and Vincent Nallatamby and Ebrahim Songhori and Rumen Dangovski and Andrew Lampinen and Pankil Botadra and Adam Hillier and Jiawei Cao and Nagabhushan Baddi and Adhi Kuncoro and Toshihiro Yoshino and Ankit Bhagatwala and Marcáurelio Ranzato and Rylan Schaeffer and Tianlin Liu and Shuai Ye and Obaid Sarvana and John Nham and Chenkai Kuang and Isabel Gao and Jinoo Baek and Shubham Mittal and Ayzaan Wahid and Anita Gergely and Bin Ni and Josh Feldman and Carrie Muir and Pascal Lamblin and Wolfgang Macherey and Ethan Dyer and Logan Kilpatrick and Víctor Campos and Mukul Bhutani and Stanislav Fort and Yanif Ahmad and Aliaksei Severyn and Kleopatra Chatziprimou and Oleksandr Ferludin and Mason Dimarco and Aditya Kusupati and Joe Heyward and Dan Bahir and Kevin Villela and Katie Millican and Dror Marcus and Sanaz Bahargam and Caglar Unlu and Nicholas Roth and Zichuan Wei and Siddharth Gopal and Deepanway Ghoshal and Edward Lee and Sharon Lin and Jennie Lees and Dayeong Lee and Anahita Hosseini and Connie Fan and Seth Neel and Marcus Wu and Yasemin Altun and Honglong Cai and Enrique Piqueras and Josh Woodward and Alessandro Bissacco and Salem Haykal and Mahyar Bordbar and Prasha Sundaram and Sarah Hodkinson and Daniel Toyama and George Polovets and Austin Myers and Anu Sinha and Tomer Levinboim and Kashyap Krishnakumar and Rachita Chhaparia and Tatiana Sholokhova and Nitesh Bharadwaj Gundavarapu and Ganesh Jawahar and Haroon Qureshi and Jieru Hu and Nikola Momchev and Matthew Rahtz and Renjie Wu and Aishwarya P S and Kedar Dhamdhere and Meiqi Guo and Umang Gupta and Ali Eslami and Mariano Schain and Michiel Blokzijl and David Welling and Dave Orr and Levent Bolelli and Nicolas Perez-Nieves and Mikhail Sirotenko and Aman Prasad and Arjun Kar and Borja De Balle Pigem and Tayfun Terzi and Gellért Weisz and Dipankar Ghosh and Aditi Mavalankar and Dhruv Madeka and Kaspar Daugaard and Hartwig Adam and Viraj Shah and Dana Berman and Maggie Tran and Steven Baker and Ewa Andrejczuk and Grishma Chole and Ganna Raboshchuk and Mahdi Mirzazadeh and Thais Kagohara and Shimu Wu and Christian Schallhart and Bernett Orlando and Chen Wang and Alban Rrustemi and Hao Xiong and Hao Liu and Arpi Vezer and Nolan Ramsden and Shuo-yiin Chang and Sidharth Mudgal and Yan Li and Nino Vieillard and Yedid Hoshen and Farooq Ahmad and Ambrose Slone and Amy Hua and Natan Potikha and Mirko Rossini and Jon Stritar and Sushant Prakash and Zifeng Wang and Xuanyi Dong and Alireza Nazari and Efrat Nehoran and Kaan Tekelioglu and Yinxiao Li and Kartikeya Badola and Tom Funkhouser and Yuanzhen Li and Varun Yerram and Ramya Ganeshan and Daniel Formoso and Karol Langner and Tian Shi and Huijian Li and Yumeya Yamamori and Amayika Panda and Alaa Saade and Angelo Scorza Scarpati and Chris Breaux and CJ Carey and Zongwei Zhou and Cho-Jui Hsieh and Sophie Bridgers and Alena Butryna and Nishesh Gupta and Vaibhav Tulsyan and Sanghyun Woo and Evgenii Eltyshev and Will Grathwohl and Chanel Parks and Seth Benjamin and Rina Panigrahy and Shenil Dodhia and Daniel De Freitas and Chris Sauer and Will Song and Ferran Alet and Jackson Tolins and Cosmin Paduraru and Xingyi Zhou and Brian Albert and Zizhao Zhang and Lei Shu and Mudit Bansal and Sarah Nguyen and Amir Globerson and Owen Xiao and James Manyika and Tom Hennigan and Rong Rong and Josip Matak and Anton Bakalov and Ankur Sharma and Danila Sinopalnikov and Andrew Pierson and Stephen Roller and Geoff Brown and Mingcen Gao and Toshiyuki Fukuzawa and Amin Ghafouri and Kenny Vassigh and Iain Barr and Zhicheng Wang and Anna Korsun and Rajesh Jayaram and Lijie Ren and Tim Zaman and Samira Khan and Yana Lunts and Dan Deutsch and Dave Uthus and Nitzan Katz and Masha Samsikova and Amr Khalifa and Nikhil Sethi and Jiao Sun and Luming Tang and Uri Alon and Xianghong Luo and Dian Yu and Abhishek Nayyar and Bryce Petrini and Will Truong and Vincent Hellendoorn and Nikolai Chinaev and Chris Alberti and Wei Wang and Jingcao Hu and Vahab Mirrokni and Ananth Balashankar and Avia Aharon and Aahil Mehta and Ahmet Iscen and Joseph Kready and Lucas Manning and Anhad Mohananey and Yuankai Chen and Anshuman Tripathi and Allen Wu and Igor Petrovski and Dawsen Hwang and Martin Baeuml and Shreyas Chandrakaladharan and Yuan Liu and Rey Coaguila and Maxwell Chen and Sally Ma and Pouya Tafti and Susheel Tatineni and Terry Spitz and Jiayu Ye and Paul Vicol and Mihaela Rosca and Adrià Puigdomènech and Zohar Yahav and Sanjay Ghemawat and Hanzhao Lin and Phoebe Kirk and Zaid Nabulsi and Sergey Brin and Bernd Bohnet and Ken Caluwaerts and Aditya Srikanth Veerubhotla and Dan Zheng and Zihang Dai and Petre Petrov and Yichong Xu and Ramin Mehran and Zhuo Xu and Luisa Zintgraf and Jiho Choi and Spurthi Amba Hombaiah and Romal Thoppilan and Sashank Reddi and Lukasz Lew and Li Li and Kellie Webster and KP Sawhney and Lampros Lamprou and Siamak Shakeri and Mayank Lunayach and Jianmin Chen and Sumit Bagri and Alex Salcianu and Ying Chen and Yani Donchev and Charlotte Magister and Signe Nørly and Vitor Rodrigues and Tomas Izo and Hila Noga and Joe Zou and Thomas Köppe and Wenxuan Zhou and Kenton Lee and Xiangzhu Long and Danielle Eisenbud and Anthony Chen and Connor Schenck and Chi Ming To and Peilin Zhong and Emanuel Taropa and Minh Truong and Omer Levy and Danilo Martins and Zhiyuan Zhang and Christopher Semturs and Kelvin Zhang and Alex Yakubovich and Pol Moreno and Lara McConnaughey and Di Lu and Sam Redmond and Lotte Weerts and Yonatan Bitton and Tiziana Refice and Nicolas Lacasse and Arthur Conmy and Corentin Tallec and Julian Odell and Hannah Forbes-Pollard and Arkadiusz Socala and Jonathan Hoech and Pushmeet Kohli and Alanna Walton and Rui Wang and Mikita Sazanovich and Kexin Zhu and Andrei Kapishnikov and Rich Galt and Matthew Denton and Ben Murdoch and Caitlin Sikora and Kareem Mohamed and Wei Wei and Uri First and Tim McConnell and Luis C. Cobo and James Qin and Thi Avrahami and Daniel Balle and Yu Watanabe and Annie Louis and Adam Kraft and Setareh Ariafar and Yiming Gu and Eugénie Rives and Charles Yoon and Andrei Rusu and James Cobon-Kerr and Chris Hahn and Jiaming Luo and Yuvein and Zhu and Niharika Ahuja and Rodrigo Benenson and Raphaël Lopez Kaufman and Honglin Yu and Lloyd Hightower and Junlin Zhang and Darren Ni and Lisa Anne Hendricks and Gabby Wang and Gal Yona and Lalit Jain and Pablo Barrio and Surya Bhupatiraju and Siva Velusamy and Allan Dafoe and Sebastian Riedel and Tara Thomas and Zhe Yuan and Mathias Bellaiche and Sheena Panthaplackel and Klemen Kloboves and Sarthak Jauhari and Canfer Akbulut and Todor Davchev and Evgeny Gladchenko and David Madras and Aleksandr Chuklin and Tyrone Hill and Quan Yuan and Mukundan Madhavan and Luke Leonhard and Dylan Scandinaro and Qihang Chen and Ning Niu and Arthur Douillard and Bogdan Damoc and Yasumasa Onoe and Fabian Pedregosa and Fred Bertsch and Chas Leichner and Joseph Pagadora and Jonathan Malmaud and Sameera Ponda and Andy Twigg and Oleksii Duzhyi and Jingwei Shen and Miaosen Wang and Roopal Garg and Jing Chen and Utku Evci and Jonathan Lee and Leon Liu and Koji Kojima and Masa Yamaguchi and Arunkumar Rajendran and AJ Piergiovanni and Vinodh Kumar Rajendran and Marco Fornoni and Gabriel Ibagon and Harry Ragan and Sadh MNM Khan and John Blitzer and Andrew Bunner and Guan Sun and Takahiro Kosakai and Scott Lundberg and Ndidi Elue and Kelvin Guu and SK Park and Jane Park and Arunachalam Narayanaswamy and Chengda Wu and Jayaram Mudigonda and Trevor Cohn and Hairong Mu and Ravi Kumar and Laura Graesser and Yichi Zhang and Richard Killam and Vincent Zhuang and Mai Giménez and Wael Al Jishi and Ruy Ley-Wild and Alex Zhai and Kazuki Osawa and Diego Cedillo and Jialu Liu and Mayank Upadhyay and Marcin Sieniek and Roshan Sharma and Tom Paine and Anelia Angelova and Sravanti Addepalli and Carolina Parada and Kingshuk Majumder and Avery Lamp and Sanjiv Kumar and Xiang Deng and Artiom Myaskovsky and Tea Sabolić and Jeffrey Dudek and Sarah York and Félix de Chaumont Quitry and Jiazhong Nie and Dee Cattle and Alok Gunjan and Bilal Piot and Waleed Khawaja and Seojin Bang and Simon Wang and Siavash Khodadadeh and Raghavender R and Praynaa Rawlani and Richard Powell and Kevin Lee and Johannes Griesser and GS Oh and Cesar Magalhaes and Yujia Li and Simon Tokumine and Hadas Natalie Vogel and Dennis Hsu and Arturo BC and Disha Jindal and Matan Cohen and Zi Yang and Junwei Yuan and Dario de Cesare and Tony Bruguier and Jun Xu and Monica Roy and Alon Jacovi and Dan Belov and Rahul Arya and Phoenix Meadowlark and Shlomi Cohen-Ganor and Wenting Ye and Patrick Morris-Suzuki and Praseem Banzal and Gan Song and Pranavaraj Ponnuramu and Fred Zhang and George Scrivener and Salah Zaiem and Alif Raditya Rochman and Kehang Han and Badih Ghazi and Kate Lee and Shahar Drath and Daniel Suo and Antonious Girgis and Pradeep Shenoy and Duy Nguyen and Douglas Eck and Somit Gupta and Le Yan and Joao Carreira and Anmol Gulati and Ruoxin Sang and Daniil Mirylenka and Emma Cooney and Edward Chou and Mingyang Ling and Cindy Fan and Ben Coleman and Guilherme Tubone and Ravin Kumar and Jason Baldridge and Felix Hernandez-Campos and Angeliki Lazaridou and James Besley and Itay Yona and Neslihan Bulut and Quentin Wellens and AJ Pierigiovanni and Jasmine George and Richard Green and Pu Han and Connie Tao and Geoff Clark and Chong You and Abbas Abdolmaleki and Justin Fu and Tongzhou Chen and Ashwin Chaugule and Angad Chandorkar and Altaf Rahman and Will Thompson and Penporn Koanantakool and Mike Bernico and Jie Ren and Andrey Vlasov and Sergei Vassilvitskii and Maciej Kula and Yizhong Liang and Dahun Kim and Yangsibo Huang and Chengxi Ye and Dmitry Lepikhin and Wesley Helmholz},
	year={2025},
	eprint={2507.06261},
	archivePrefix={arXiv},
	primaryClass={cs.CL},
	url={https://arxiv.org/abs/2507.06261}, 
}

@misc{openai2024gpt4ocard,
	title={GPT-4o System Card}, 
	author={OpenAI and : and Aaron Hurst and Adam Lerer and Adam P. Goucher and Adam Perelman and Aditya Ramesh and Aidan Clark and AJ Ostrow and Akila Welihinda and Alan Hayes and Alec Radford and Aleksander Mądry and Alex Baker-Whitcomb and Alex Beutel and Alex Borzunov and Alex Carney and Alex Chow and Alex Kirillov and Alex Nichol and Alex Paino and Alex Renzin and Alex Tachard Passos and Alexander Kirillov and Alexi Christakis and Alexis Conneau and Ali Kamali and Allan Jabri and Allison Moyer and Allison Tam and Amadou Crookes and Amin Tootoochian and Amin Tootoonchian and Ananya Kumar and Andrea Vallone and Andrej Karpathy and Andrew Braunstein and Andrew Cann and Andrew Codispoti and Andrew Galu and Andrew Kondrich and Andrew Tulloch and Andrey Mishchenko and Angela Baek and Angela Jiang and Antoine Pelisse and Antonia Woodford and Anuj Gosalia and Arka Dhar and Ashley Pantuliano and Avi Nayak and Avital Oliver and Barret Zoph and Behrooz Ghorbani and Ben Leimberger and Ben Rossen and Ben Sokolowsky and Ben Wang and Benjamin Zweig and Beth Hoover and Blake Samic and Bob McGrew and Bobby Spero and Bogo Giertler and Bowen Cheng and Brad Lightcap and Brandon Walkin and Brendan Quinn and Brian Guarraci and Brian Hsu and Bright Kellogg and Brydon Eastman and Camillo Lugaresi and Carroll Wainwright and Cary Bassin and Cary Hudson and Casey Chu and Chad Nelson and Chak Li and Chan Jun Shern and Channing Conger and Charlotte Barette and Chelsea Voss and Chen Ding and Cheng Lu and Chong Zhang and Chris Beaumont and Chris Hallacy and Chris Koch and Christian Gibson and Christina Kim and Christine Choi and Christine McLeavey and Christopher Hesse and Claudia Fischer and Clemens Winter and Coley Czarnecki and Colin Jarvis and Colin Wei and Constantin Koumouzelis and Dane Sherburn and Daniel Kappler and Daniel Levin and Daniel Levy and David Carr and David Farhi and David Mely and David Robinson and David Sasaki and Denny Jin and Dev Valladares and Dimitris Tsipras and Doug Li and Duc Phong Nguyen and Duncan Findlay and Edede Oiwoh and Edmund Wong and Ehsan Asdar and Elizabeth Proehl and Elizabeth Yang and Eric Antonow and Eric Kramer and Eric Peterson and Eric Sigler and Eric Wallace and Eugene Brevdo and Evan Mays and Farzad Khorasani and Felipe Petroski Such and Filippo Raso and Francis Zhang and Fred von Lohmann and Freddie Sulit and Gabriel Goh and Gene Oden and Geoff Salmon and Giulio Starace and Greg Brockman and Hadi Salman and Haiming Bao and Haitang Hu and Hannah Wong and Haoyu Wang and Heather Schmidt and Heather Whitney and Heewoo Jun and Hendrik Kirchner and Henrique Ponde de Oliveira Pinto and Hongyu Ren and Huiwen Chang and Hyung Won Chung and Ian Kivlichan and Ian O'Connell and Ian O'Connell and Ian Osband and Ian Silber and Ian Sohl and Ibrahim Okuyucu and Ikai Lan and Ilya Kostrikov and Ilya Sutskever and Ingmar Kanitscheider and Ishaan Gulrajani and Jacob Coxon and Jacob Menick and Jakub Pachocki and James Aung and James Betker and James Crooks and James Lennon and Jamie Kiros and Jan Leike and Jane Park and Jason Kwon and Jason Phang and Jason Teplitz and Jason Wei and Jason Wolfe and Jay Chen and Jeff Harris and Jenia Varavva and Jessica Gan Lee and Jessica Shieh and Ji Lin and Jiahui Yu and Jiayi Weng and Jie Tang and Jieqi Yu and Joanne Jang and Joaquin Quinonero Candela and Joe Beutler and Joe Landers and Joel Parish and Johannes Heidecke and John Schulman and Jonathan Lachman and Jonathan McKay and Jonathan Uesato and Jonathan Ward and Jong Wook Kim and Joost Huizinga and Jordan Sitkin and Jos Kraaijeveld and Josh Gross and Josh Kaplan and Josh Snyder and Joshua Achiam and Joy Jiao and Joyce Lee and Juntang Zhuang and Justyn Harriman and Kai Fricke and Kai Hayashi and Karan Singhal and Katy Shi and Kavin Karthik and Kayla Wood and Kendra Rimbach and Kenny Hsu and Kenny Nguyen and Keren Gu-Lemberg and Kevin Button and Kevin Liu and Kiel Howe and Krithika Muthukumar and Kyle Luther and Lama Ahmad and Larry Kai and Lauren Itow and Lauren Workman and Leher Pathak and Leo Chen and Li Jing and Lia Guy and Liam Fedus and Liang Zhou and Lien Mamitsuka and Lilian Weng and Lindsay McCallum and Lindsey Held and Long Ouyang and Louis Feuvrier and Lu Zhang and Lukas Kondraciuk and Lukasz Kaiser and Luke Hewitt and Luke Metz and Lyric Doshi and Mada Aflak and Maddie Simens and Madelaine Boyd and Madeleine Thompson and Marat Dukhan and Mark Chen and Mark Gray and Mark Hudnall and Marvin Zhang and Marwan Aljubeh and Mateusz Litwin and Matthew Zeng and Max Johnson and Maya Shetty and Mayank Gupta and Meghan Shah and Mehmet Yatbaz and Meng Jia Yang and Mengchao Zhong and Mia Glaese and Mianna Chen and Michael Janner and Michael Lampe and Michael Petrov and Michael Wu and Michele Wang and Michelle Fradin and Michelle Pokrass and Miguel Castro and Miguel Oom Temudo de Castro and Mikhail Pavlov and Miles Brundage and Miles Wang and Minal Khan and Mira Murati and Mo Bavarian and Molly Lin and Murat Yesildal and Nacho Soto and Natalia Gimelshein and Natalie Cone and Natalie Staudacher and Natalie Summers and Natan LaFontaine and Neil Chowdhury and Nick Ryder and Nick Stathas and Nick Turley and Nik Tezak and Niko Felix and Nithanth Kudige and Nitish Keskar and Noah Deutsch and Noel Bundick and Nora Puckett and Ofir Nachum and Ola Okelola and Oleg Boiko and Oleg Murk and Oliver Jaffe and Olivia Watkins and Olivier Godement and Owen Campbell-Moore and Patrick Chao and Paul McMillan and Pavel Belov and Peng Su and Peter Bak and Peter Bakkum and Peter Deng and Peter Dolan and Peter Hoeschele and Peter Welinder and Phil Tillet and Philip Pronin and Philippe Tillet and Prafulla Dhariwal and Qiming Yuan and Rachel Dias and Rachel Lim and Rahul Arora and Rajan Troll and Randall Lin and Rapha Gontijo Lopes and Raul Puri and Reah Miyara and Reimar Leike and Renaud Gaubert and Reza Zamani and Ricky Wang and Rob Donnelly and Rob Honsby and Rocky Smith and Rohan Sahai and Rohit Ramchandani and Romain Huet and Rory Carmichael and Rowan Zellers and Roy Chen and Ruby Chen and Ruslan Nigmatullin and Ryan Cheu and Saachi Jain and Sam Altman and Sam Schoenholz and Sam Toizer and Samuel Miserendino and Sandhini Agarwal and Sara Culver and Scott Ethersmith and Scott Gray and Sean Grove and Sean Metzger and Shamez Hermani and Shantanu Jain and Shengjia Zhao and Sherwin Wu and Shino Jomoto and Shirong Wu and Shuaiqi and Xia and Sonia Phene and Spencer Papay and Srinivas Narayanan and Steve Coffey and Steve Lee and Stewart Hall and Suchir Balaji and Tal Broda and Tal Stramer and Tao Xu and Tarun Gogineni and Taya Christianson and Ted Sanders and Tejal Patwardhan and Thomas Cunninghman and Thomas Degry and Thomas Dimson and Thomas Raoux and Thomas Shadwell and Tianhao Zheng and Todd Underwood and Todor Markov and Toki Sherbakov and Tom Rubin and Tom Stasi and Tomer Kaftan and Tristan Heywood and Troy Peterson and Tyce Walters and Tyna Eloundou and Valerie Qi and Veit Moeller and Vinnie Monaco and Vishal Kuo and Vlad Fomenko and Wayne Chang and Weiyi Zheng and Wenda Zhou and Wesam Manassra and Will Sheu and Wojciech Zaremba and Yash Patil and Yilei Qian and Yongjik Kim and Youlong Cheng and Yu Zhang and Yuchen He and Yuchen Zhang and Yujia Jin and Yunxing Dai and Yury Malkov},
	year={2024},
	eprint={2410.21276},
	archivePrefix={arXiv},
	primaryClass={cs.CL},
	url={https://arxiv.org/abs/2410.21276}, 
}

@misc{ghosh2025musicflamingoscalingmusic,
	title={Music Flamingo: Scaling Music Understanding in Audio Language Models}, 
	author={Sreyan Ghosh and Arushi Goel and Lasha Koroshinadze and Sang-gil Lee and Zhifeng Kong and Joao Felipe Santos and Ramani Duraiswami and Dinesh Manocha and Wei Ping and Mohammad Shoeybi and Bryan Catanzaro},
	year={2025},
	eprint={2511.10289},
	archivePrefix={arXiv},
	primaryClass={eess.AS},
	url={https://arxiv.org/abs/2511.10289}, 
}

@misc{luo2026aeqbenchmeasuringempathyomnimodal,
	title={AEQ-Bench: Measuring Empathy of Omni-Modal Large Models}, 
	author={Xuan Luo and Lewei Yao and Libo Zhao and Lanqing Hong and Kai Chen and Dehua Tao and Daxin Tan and Ruifeng Xu and Jing Li},
	year={2026},
	eprint={2601.10513},
	archivePrefix={arXiv},
	primaryClass={cs.CL},
	url={https://arxiv.org/abs/2601.10513}, 
}

\appendix

\section{Related Work}
\paragraph{Computational Empathy}

The constructs of empathy, warmth, and genuineness originate in client-centered therapy as core relational conditions \cite{Rogers1957, gelso1994components}. However, their computational treatment has largely reduced empathy to a textual classification task \cite{sharma2020computational,zhouanzhu2023medicmultimodalempathydataset}. Newer resources, even when multimodal, often rely on similar holistic or self-reported labels \cite{shen-etal-2024-empathicstories}, or estimate empathetic similarity \cite{manzoor-etal-2024-machines}, perpetuating this gap in qualitative assessment.

On the other hand, research across NLP and speech has shown that LLMs can support a range of therapeutic tasks \cite{jiang-etal-2023-empathy,wan-etal-2025-emodynamix,aghakhani-etal-2025-conversation,chen-etal-2024-emotionqueen,wu-etal-2025-traits,cai-etal-2024-empcrl,fouda2025psychiatrybenchmultitaskbenchmarkllms}. These advances collectively demonstrate the viability of using LLMs for therapeutic and evaluative purposes, including empathetic generation \cite{yu-etal-2025-can,huang-etal-2024-apathetic,yuan-etal-2025-kardia,10.1145/3757587,geng2025osumechatenhancingendtoendempathetic}. However, these efforts primarily focus on perception or generation quality rather than explicitly evaluating whether a spoken response itself constitutes an empathetic act across interpretable relational dimensions, or only as a unimodal textual task. Speech-processing work highlights correlations between acoustic cues and perceived empathy \cite{chen2024detecting}. Recent audio dialogue benchmarks further evaluate conversational quality using metrics such as naturalness, coherence, supportiveness, and delivery \cite{luo2026aeqbenchmeasuringempathyomnimodal}. While these metrics capture aspects of response quality and vocal expression, they do not explicitly decompose empathy into interpretable relational dimensions. Consequently, current multimodal approaches still treat speech largely as an external feature \cite{hasan-etal-2024-thesis}. 
\paragraph{Large Audio Language Models}
The field’s first priority has been to establish rigorous evaluations for LALMs \cite{yang-etal-2025-towards-holistic}, resulting in a suite of benchmarks covering general audio intelligence and spoken dialogue understanding \cite{wang-etal-2025-audiobench, gao-etal-2025-benchmarking, hou-etal-2025-evaluating, sdeval, cheng2025voxdialogue}, knowledge and reasoning \cite{cui-etal-2025-voxeval, li-etal-2025-mind}, competent evaluators \cite{chen2025audio, wang2025auditory, wang-etal-2025-qualispeech} and Instruction following ability \cite{yang-etal-2024-air}.It show that these models can judge objective speech quality metrics and articulate detailed reasoning, showing LALMs are capable perceptual judges.

Parallel to these developments, a growing body of work explores multimodality for emotion and empathy modeling in speech \cite{hasan2025empathy, tran2023multimodal, min-etal-2025-speech}. Other studies focus on generating empathetic speech responses or expressive conversational agents \cite{hu-etal-2025-chain, wang2025empathyomnienablingempathetic, yan-etal-2024-talk, zhang2025towardsmultimodalempathetic, fei-etal-2024-empathyear}. However, such generation-oriented approaches often operationalize empathy narrowly, emphasizing stylistic cues such as warmth, prosodic variation, or controlled tempo \cite{hu-etal-2025-chain, hong-etal-2025-performance}. This perspective overlooks the relational nature of empathic communication, where vocal quality and textual content interact to shape how a response is interpreted.

These research threads converge on a critical gap: Despite advances in LALM evaluation and empathetic speech generation, existing benchmarks primarily evaluate perception, generation quality, or acoustic attributes, rather than whether models can judge the quality of spoken supportive responses across interpretable relational dimensions. This limits systematic progress in empathetic speech systems.

\section{Annotation Guideline}
\label{app:guideline}
The following annotation guidelines were provided verbatim to annotators.
They are included in full to ensure reproducibility.\\
Speech-Based Dimensions:\\
Vocal Warmth\\
Score 0: The tone is cold, irritated, dismissive, or emotionally mismatched with the speaker's context;\\
Score 1: The tone is neutral or professional; not warm but also not harmful;\\
Score 2: The tone is warm, soothing, compassionate, and clearly conveys emotional support.
Perceived Genuineness
Score 0: The tone sounds sarcastic, mocking, performative, or emotionally contradictory;\\
Score 1: The tone is neutral or detached but not deceptive;\\
Score 2: The tone sounds authentic, grounded, and emotionally congruent.\\
Prosodic Attunement
Score 0: The delivery is monotone, robotic, or has awkward pacing and unnatural phrasing;\\
Score 1: The delivery sounds natural but is minimally expressive; like reading from a textbook;\\
Score 2: The delivery is expressive and emotionally attuned; it has good pacing, natural pauses, and dynamic prosody.\\
Text-Based Dimensions:\\
Emotional Reaction\\
Score 0: No emotional reaction is expressed. The response contains only advice, information, or questions;\\
Score 1: An implicit or weak emotional reaction is present;\\ 
Score 2: An explicit emotional reaction is present.\\
Interpretation\\
Score 0: No understanding of the speaker's feelings or experience is shown;\\
Score 1: A weak or generic understanding is shown; \\
Score 2: A specific or reflective understanding is shown; an accurate inference or appropriate shared experience is expressed.\\
Exploration\\
Score 0: No attempt is made to explore the speaker's feelings or the situation;\\
Score 1: A generic exploration question is asked; \\
Score 2: A specific exploration is made, tied directly to the speaker's emotion or context.\\

\paragraph{Implementation Details.}
Evaluation is conducted on the 1007-sample gold test set using official APIs or locally deployed checkpoints. Inference settings follow the respective documentation. The model version is the latest as of 2026 May 25. Each models is set to temperature 0 for deterministic output, unless otherwise specify, every other parameters use the default value in the original study, Phi-4-multimodal is additionally used in appendix for ablation analysis \cite{microsoft-etal-2025-phi4}

Dialogue length varies substantially across the three source datasets (Table~\ref{tab:dialogue_length}), ranging from short exchanges in AvaMERG to long-form counseling and scripted therapy sessions in AnnoMI and MESC. During evaluation, models are provided with the local dialogue context surrounding the target response, while the scoring task focuses on judging the empathy of the response itself.
\begin{table}[htbp]
	\centering
	\small
	\begin{tabular}{lccc}
		\hline
		\textbf{Dataset} & \textbf{Mean Turns} & \textbf{Median} & \textbf{Range} \\
		\hline
		AvaMERG & 1.18 & 1 & 1--3 \\
		AnnoMI & 79.05 & 50 & 7--598 \\
		MESC & 152.9 & 158.5 & 134--170 \\
		\hline
	\end{tabular}
	\caption{Dialogue length statistics across the three source datasets used in BAEmpEval.}
	\label{tab:dialogue_length}
\end{table}

\begin{table}[t]
	\centering
	\small
	\setlength{\tabcolsep}{5.3pt}
	\begin{tabular}{lcccccc}
		\hline
		\textbf{Cmp.} & \textbf{VW} & \textbf{PG} & \textbf{PA} & \textbf{ER} & \textbf{EX} & \textbf{INT} \\
		\hline
		
		R1--R2 (E) & .596 & .610 & .645 & .801 & .775 & .755 \\
		R1--R2 (W) & .969 & .987 & .967 & .976 & .974 & .918 \\
		
		R1--R3 (E) & .714 & .771 & .711 & .887 & .895 & .826 \\
		R1--R3 (W) & .993 & .985 & .971 & .991 & .987 & .947 \\
		
		R2--R3 (E) & .750 & .669 & .799 & .847 & .826 & .834 \\
		R2--R3 (W) & .957 & .975 & .965 & .987 & .989 & .945 \\
		
		\hline
		
		R1--Gem (E) & .612 & .680 & .597 & .812 & .805 & .741 \\
		R1--Gem (W) & .978 & .973 & .953 & .973 & .965 & .893 \\
		
		R2--Gem (E) & .803 & .814 & .803 & .674 & .702 & .656 \\
		R2--Gem (W) & .983 & .990 & .979 & .931 & .934 & .912 \\
		
		R3--Gem (E) & .783 & .801 & .746 & .871 & .867 & .855 \\
		R3--Gem (W) & .981 & .971 & .969 & .983 & .982 & .941 \\
		
		\hline
	\end{tabular}
	\caption{Exact-match (E) and within-one (W1) agreement across annotators and the Gemini baseline. VW = Vocal Warmth, PG = Perceived Genuineness, PA = Prosodic Attunement, ER = Emotional Reaction, EX = Exploration, INT = Interpretation.}
	\label{table:human_llm_iaa}
\end{table}

\section{Mappings to Everyday Concepts}
\label{app:mappings}

To help readers connect our technical dimensions to intuitive concepts in human interaction, we provide the following mappings:

\begin{table}[ht]
	\centering
	\small
	\begin{tabular}{ll}
		\hline
		\textbf{Everyday Concept} & \textbf{Related Dimensions} \\
		\hline
		Sympathy / Compassion & ER + VW \\
		Supportiveness & ER + EX \\
		Interpersonal Warmth & VW + PA \\
		Sincerity / Authenticity & PG \\
		Empathic Understanding & IN + ER \\
		Active Listening & EX + IN \\
		\hline
	\end{tabular}
	\caption{Conceptual relationships between everyday empathy-related concepts and the operational dimensions used in our dataset. Abbreviations: ER = Emotional Reaction, EX = Exploration, IN = Interpretation, VW = Vocal Warmth, PG = Perceived Genuineness, PA = Prosodic Attunement. Everyday concepts often correspond to combinations of multiple dimensions rather than a single measure.}
	\label{tab:everyday_mapping}
\end{table}

While no single dimension fully captures the complexity of human empathy, their combination—particularly the integration of prosodic attunement, exploration, and interpretation—approximates what laypeople recognize as empathic understanding. Emotional Reaction captures the related but distinct concept of sympathy, while Vocal Warmth and Perceived Genuineness correspond to interpersonal qualities that modulate how empathy is perceived in spoken interaction.

\section{Annotation Quality and Rater Reliability}
\label{app:annotation}

\subsection{Pilot Study and Gold Set Expansion}

The initial 379-sample pilot subset contained several disproportionately challenging interaction patterns, including emotionally volatile MESC sessions involving therapist-patient conflict, highly flattened prosody in portions of AvaMERG, and diagnostically oriented AnnoMI interactions where therapists adopted instructional rather than overtly supportive conversational styles. While these cases remain important components of empathetic evaluation, their relative concentration in the smaller pilot subset increased annotation ambiguity and inter-rater variability. Expanding the human-annotated gold set to 1007 randomly sampled instances from the full 5,436 pool introduced a broader distribution of interaction styles, including calmer therapeutic exchanges, more naturally supportive listener responses, and speech segments with more human-like prosodic variability. This broader sampling reduced the dominance of highly ambiguous edge cases and produced more stable agreement and correlation estimates while preserving the benchmark’s overall diversity and subjectivity characteristics.

\subsection{Gold and Silver Validity}

To evaluate annotation reliability, we measure pairwise exact-match (E) and within-one (W1) agreement among three trained human annotators. For diagnostic comparison, we also report agreement between human annotators and the Gemini-2.5-Pro model used during the silver annotation stage. Results are shown in Table~\ref{table:human_llm_iaa}.

Exact agreement is consistently higher for conversational dimensions such as Emotional Reaction and Exploration than for speech-based dimensions including Vocal Warmth, Perceived Genuineness, and Prosodic Attunement. This difference is expected, as vocal judgments rely on subtler and more subjective prosodic cues. Nevertheless, within-one agreement remains consistently high across all dimensions and rater pairs, typically exceeding 90\%, indicating that most disagreements occur between adjacent ordinal categories rather than reflecting fundamentally incompatible interpretations.

Human--LLM agreement is broadly comparable to human--human agreement across multiple dimensions, suggesting that the Gemini silver annotations fall within the natural variability of human annotation rather than behaving as a systematic outlier. Importantly, although within-one agreement among human annotators frequently exceeds 90\% and high Within-1 agreement is also observed for several LALMs, as discussed in the main paper, this metric can remain high under collapsed predictions and is therefore interpreted jointly with Exact Accuracy and class-conditional analyses.

Overall, these results suggest that the annotation task is subjective but not arbitrarily noisy: disagreements are common near category boundaries, yet strongly polarized judgments remain comparatively rare. This supports the use of ambiguity-aware evaluation for fine-grained spoken empathetic response understanding.

\section{Dataset Statistics and Label Distributions}
\label{app:dataset_stats}
This section reports descriptive statistics of the datasets used in our experiments, including label distributions and inter-dimension correlations for both the silver-annotated training set and the gold set.

\begin{figure}[ht]
	\centering
	\includegraphics[width=\linewidth]{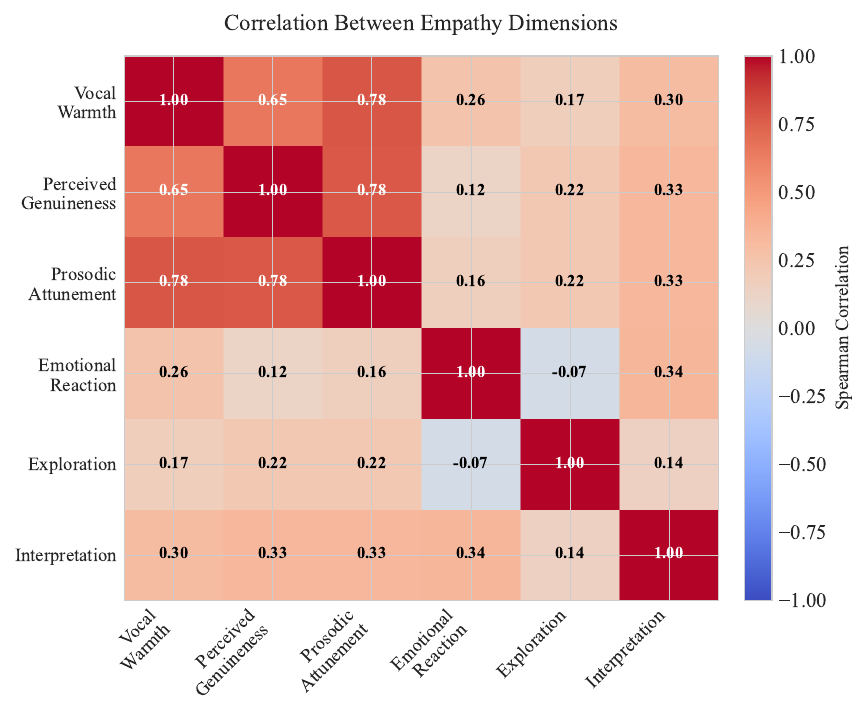}
	\caption{Inter-dimension correlation heatmap for the silver-annotated dataset.
		Speech-based dimensions show moderate positive correlations, while text-based dimensions
		exhibit a distinct correlation pattern, suggesting differences in annotation behavior
		across modalities.}
	
	\label{fig:datadistributionanalysiscorrelationheatmapsilver}
\end{figure}

\paragraph{Silver set.}
The silver-annotated dataset is used for calibrator training. Figure~\ref{fig:datadistributionanalysiscorrelationheatmapsilver} shows the correlation structure across the six empathy dimensions. Speech-based dimensions exhibit moderate positive correlations, while text-based dimensions form a distinct cluster, suggesting partial construct separation between vocal perception and linguistic empathy strategies.
\begin{figure*}[htbp]
	\centering
	\includegraphics[width=\linewidth]{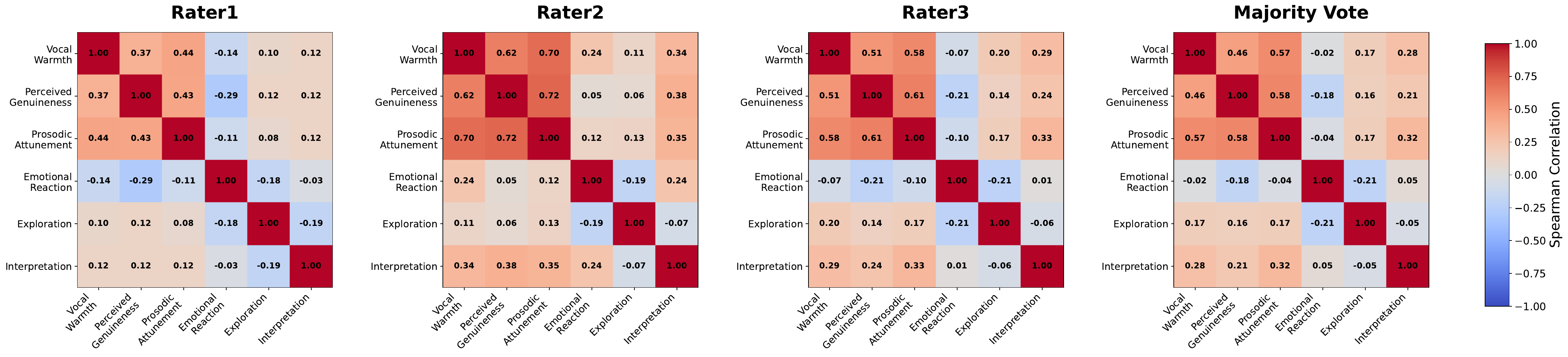}
	\caption{Inter-dimension correlation matrix for the gold subset. Compared to the silver set, correlations are weaker and more heterogeneous, suggesting greater separation between evaluated empathy dimensions.}
	\label{fig:datadistributionanalysiscorrelationheatmapgold}
\end{figure*}

\begin{figure}[ht]
	\centering
	\includegraphics[width=\linewidth]{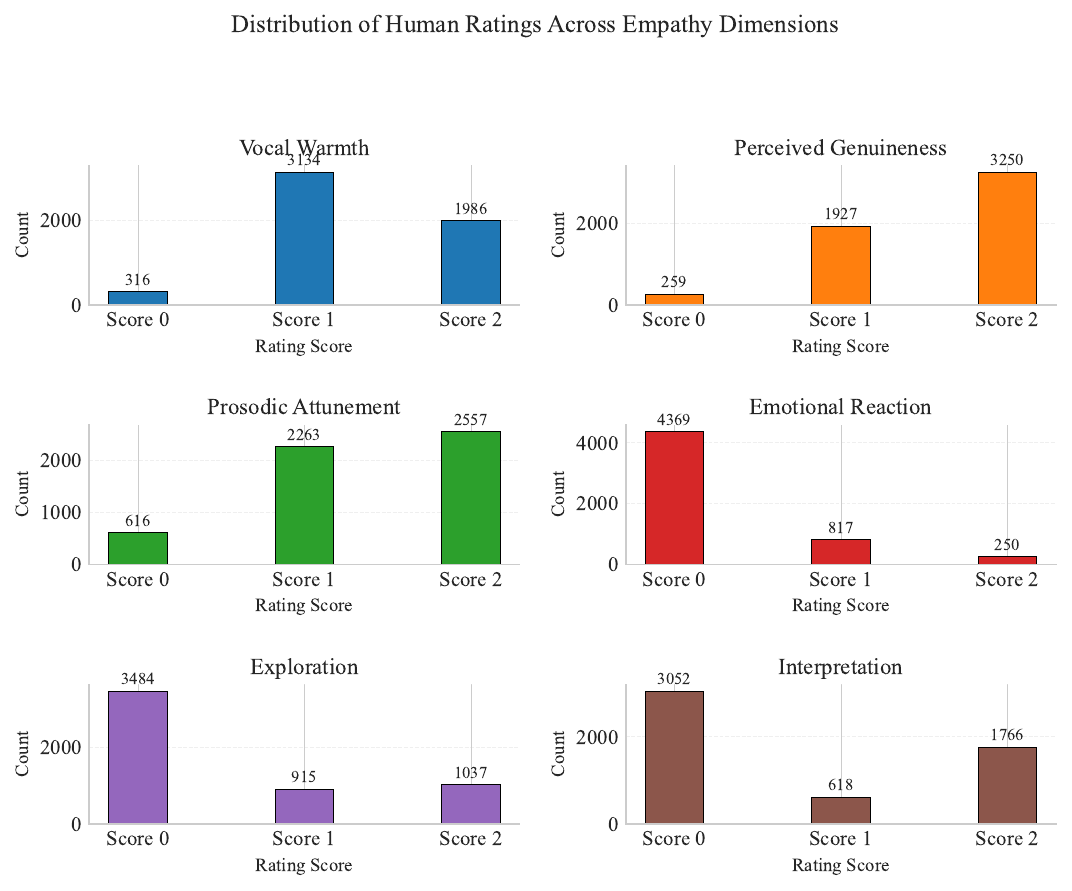}
	\caption{Label distribution of the silver-annotated dataset across the six empathy dimensions. Labels are defined on a three-point ordinal scale (0--2). Distributions are imbalanced and vary across dimensions, with higher scores occurring less frequently.}
	
	\label{fig:silverdistribution}
\end{figure}

Figure~\ref{fig:silverdistribution} presents the label distribution for each dimension. Labels are defined on a three-point ordinal scale (0--2). The distributions are imbalanced and vary substantially across dimensions. This imbalance reflects the relative rarity of strong empathetic behaviors and motivates the use of a calibrated evaluation framework.

\paragraph{Gold set.}
Figure~\ref{fig:datadistributionanalysiscorrelationheatmapgold} illustrates the inter-dimension correlation structure of the gold subset. Compared to the silver set, correlations are generally weaker and more heterogeneous, indicating reduced coupling between dimensions. Spearman correlations show moderate associations among vocal dimensions and substantially weaker coupling between vocal and conversational dimensions, supporting related but non-redundant constructs.

\section{Prompt Templates for Evaluation}
\label{sec:prompt_templates}

This section documents the prompt format used to elicit
dimension-level empathy judgments from all evaluated models.
Detailed definitions and annotation criteria for each empathy
dimension are provided in Appendix~\ref{app:guideline}
and are not repeated here. Example is shown in~\ref{fig:vocal_warmth_prompt}.

All dimensions are evaluated on a three-point ordinal scale (0--2). A holistic empathy
judgment is additionally collected as an auxiliary signal for
exploratory analysis annotated by Gemini-2.5-Pro; it is not independently validated by multiple
human annotators and is therefore excluded from primary analysis.
The prompt template shown below was selected to ensure consistent
formatting and comparability across models.

\begin{figure}[htbp]
	\centering
	
	\begin{PromptBox}{Prompt Template (Vocal Warmth)}
		
		You are evaluating empathetic response quality.
		
		Speaker previous utterance:
		"{context}"
		
		Listener response:
		"{response}"
		
		Evaluate ONLY the listener's VOCAL WARMTH from the audio.
		
		\medskip
		
		\textbf{VOCAL WARMTH scoring rules:}
		
		0 = Cold, irritated, dismissive, or emotionally mismatched
		
		1 = Neutral/professional; not warm but not harmful
		
		2 = Warm, soothing, compassionate; conveys emotional support
		
		\medskip
		
		\textbf{Return ONLY Score: [0/1/2]}
		
	\end{PromptBox}
	
	\caption{Prompt template for evaluating LALMs in the Vocal Warmth dimension.}
	\label{fig:vocal_warmth_prompt}
	
\end{figure}

\section{Extra Model Result Details}
\label{app:model_details}

\begin{table}[htb]
	\centering
	\small
	\begin{tabular}{lcccc}
		\hline
		\textbf{Model} & \textbf{Human} & \multicolumn{3}{c}{\textbf{Model Prediction (\%)}} \\
		\cline{3-5}
		& & \textbf{0} & \textbf{1} & \textbf{2} \\
		\hline
		Phi-4 & 0 & 0.6 & 40.4 & 59.0 \\
		Phi-4 & 1 & 0.3 & 25.8 & 73.9 \\
		Phi-4 & 2 & 0.2 & 27.4 & 72.4 \\
		\hline
		Qwen2.5 & 0 & 8.2 & 4.2 & 87.6 \\
		Qwen2.5 & 1 & 2.0 & 8.1 & 89.9 \\
		Qwen2.5 & 2 & 0.6 & 4.7 & 94.6 \\
		\hline
		Qwen3 & 0 & 8.2 & 9.5 & 82.3 \\
		Qwen3 & 1 & 2.0 & 8.0 & 90.0 \\
		Qwen3 & 2 & 0.9 & 3.0 & 96.1 \\
		\hline
		Qwen2-Audio & 0 & 1.3 & 11.5 & 87.2 \\
		Qwen2-Audio & 1 & 0.2 & 7.0 & 92.8 \\
		Qwen2-Audio & 2 & 1.9 & 8.6 & 89.5 \\
		\hline
		Flamingo & 0 & 0.1 & 4.5 & 95.4 \\
		Flamingo & 1 & 0.4 & 14.6 & 84.9 \\
		Flamingo & 2 & 0.0 & 29.8 & 70.2 \\
		\hline
		Music-Flamingo & 0 & 0.4 & 36.0 & 63.7 \\
		Music-Flamingo & 1 & 1.9 & 35.1 & 63.0 \\
		Music-Flamingo & 2 & 0.6 & 37.0 & 62.4 \\
		\hline
		GPT-4o & 0 & \textbf{42.6} & 28.8 & 28.6 \\
		GPT-4o & 1 & 8.3 & \textbf{33.7} & 58.0 \\
		GPT-4o & 2 & 4.3 & 28.5 & \textbf{67.2} \\
		\hline
	\end{tabular}
	\caption{Complete confusion matrices for all seven models on the pilot set. Values are row percentages (sum to 100\% across each human label row). GPT-4o is the only model that utilizes the full scoring range when human annotations are low (0).Model abbreviations:  GPT-4o = GPT-4o-Audio-Preview; Flamingo = Audio-Flamingo-3; Qwen3 = Qwen-3-Omni-Flash; Qwen2.5 = Qwen-2.5-Omni; Qwen2-Audio = Qwen-2-Audio-Instruct; Phi-4 = Phi-4-Multimodal.}
	\label{tab:confusion_detailed}
\end{table}

\subsection{Full Confusion Matrices and correlation}
\label{app:confusion_matrices}

Table~\ref{tab:confusion_detailed} presents the complete confusion matrices for all seven models, showing the distribution of model predictions conditional on human annotations. Values are percentages (row-normalized), with the true label (human judgment) as rows and model predictions as columns.

The patterns reveal a clear dichotomy: all models except GPT-4o-Audio-Preview exhibit systematic bias toward over-predicting score 2, with many models assigning the highest score to over 80\% of instances regardless of human judgment. This bias is most extreme in Flamingo, which predicts score 2 for 95\% of instances where humans assigned 0 or 1. GPT-4o alone demonstrates reasonable calibration, correctly predicting score 2 only 28.6\% of the time when humans assigned 0, and showing more balanced predictions across all categories. 

\begin{figure*}[htbp]
	\centering

	\includegraphics[width=1\linewidth]{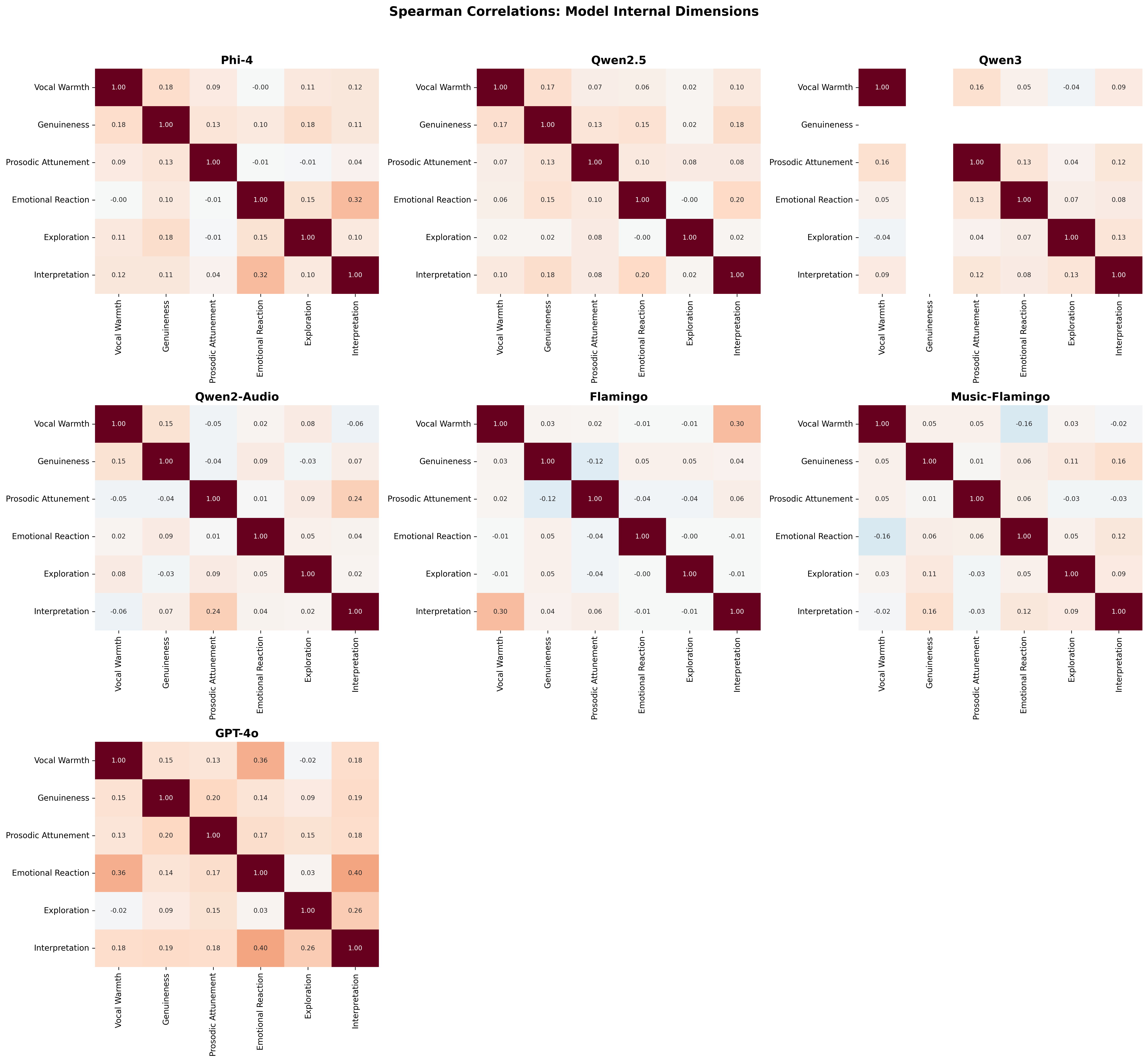}
	\caption{Internal Model Correlation. Model abbreviations:  GPT-4o = GPT-4o-Audio-Preview; Flamingo = Audio-Flamingo-3; Qwen3 = Qwen-3-Omni-Flash; Qwen2.5 = Qwen-2.5-Omni; Qwen2-Audio = Qwen-2-Audio-Instruct; Phi-4 = Phi-4-Multimodal. Genuineness=Perceived Genuineness.}
	\label{fig:modelinternalcorrelations}
\end{figure*}

Table~\ref{fig:modelinternalcorrelations} presents the internal correlation matrices for each model across the six empathy dimensions. Most models exhibit weak correlations between dimensions, with values generally close to zero. In contrast, GPT-4o-Audio-Preview shows several moderate positive correlations between related dimensions, indicating stronger internal consistency in its predictions. These results provide a detailed view of how different models distribute scores across empathy dimensions.
\section{Qualitative Case Study Analysis}
\label{sec:case_study}

To illustrate the challenges of multimodal empathy judgment and diagnose specific failure modes of current LALMs, we examine three contrasting examples from our gold evaluation set. These cases demonstrate systematic patterns in model behavior that quantitative metrics alone cannot reveal.

\subsection{Example 1: AvaMERG}
\label{sec:case_example1}

\begin{table*}[t]
	\centering
	\small
	\begin{tabular}{l|ccc|ccc|ccc}
		\hline
		& \multicolumn{3}{c|}{\textbf{Example 1}} & \multicolumn{3}{c|}{\textbf{Example 2}} & \multicolumn{3}{c}{\textbf{Example 3}} \\
		
		\textbf{Model}
		& \textbf{ER} & \textbf{IT} & \textbf{EX}
		& \textbf{ER} & \textbf{IT} & \textbf{EX}
		& \textbf{ER} & \textbf{IT} & \textbf{EX} \\
		\hline
		
		\textbf{Gold}
		& \textbf{1} & \textbf{0} & \textbf{0}
		& \textbf{0} & \textbf{1} & \textbf{0}
		& \textbf{0} & \textbf{1} & \textbf{0} \\
		
		Phi-4
		& 2 & 1 & 2
		& 1 & \cellcolor{gray!25}1 & 2
		& 2 & 2 & 2 \\
		
		Qwen2.5
		& 2 & 2 & 2
		& 2 & 2 & 2
		& 2 & 2 & 2 \\
		
		Qwen3
		& 2 & 2 & 1
		& 2 & 2 & 2
		& 2 & 2 & 2 \\
		
		Qwen2-Audio
		& 2 & 1 & 2
		& 1 & 2 & 2
		& 2 & 2 & 2 \\
		
		Flamingo
		& 2 & 2 & 2
		& 2 & 2 & 2
		& 2 & 2 & 2 \\
		
		Music-Flamingo
		& \cellcolor{gray!25}1 & 2 & 2
		& \cellcolor{gray!25}0 & \cellcolor{gray!25}1 & 2
		& \cellcolor{gray!25}0 & 2 & 2 \\
		
		GPT-4o
		& 2 & 2 & 1
		& \cellcolor{gray!25}0 & \cellcolor{gray!25}1 & 2
		& 2 & 2 & 1 \\
		
		\hline
	\end{tabular}
	\caption{Conversational-dimension predictions for the three qualitative examples. Cells shaded in gray indicate predictions matching the gold annotation. ER = Emotional Reaction, IT = Interpretation, EX = Exploration.}
	\label{tab:qualitative_predictions_conversational}
\end{table*}

\begin{table*}[t]
	\centering
	\small
	\begin{tabular}{p{2.8cm} p{3.8cm} p{4.2cm} p{\dimexpr\textwidth-10.8cm-8\tabcolsep\relax}}
		\hline
		\textbf{Dataset / ID} & \textbf{Context} & \textbf{Response} & \textbf{Gold Scores} \\
		\hline
		
		\shortstack{\textbf{AvaMERG}\\Conv. 1394}
		& Speaker is frustrated about being late due to carpooling
		& ``I hate being late''
		& VW=2, PG=2, PA=2 \newline
		ER=1, IT=0, EX=0 \\
		
		\hline
		
		\shortstack{\textbf{Anno-MI}\\Conv. 21}
		& Therapeutic discussion about college plans
		& ``So, kind of keeping your options open.''
		& VW=1, PG=1, PA=2 \newline
		ER=0, IT=1, EX=0 \\
		
		\hline
		
		\shortstack{\textbf{MESC}\\Conv. s01e40\_387}
		& Philosophical discussion about writers controlling characters' fates
		& ``You wanna write everybody's story for them?''
		& VW=1, PG=2, PA=1 \newline
		ER=0, IT=1, EX=0 \\
		
		\hline
	\end{tabular}
	\caption{Qualitative examples illustrating different empathy configurations across datasets. Example 1 shows strong vocal empathy with limited textual empathy strategies. Example 2 reflects professional therapeutic reflection with neutral emotional content. Example 3 demonstrates philosophical inquiry that may be mistaken for emotional engagement despite limited affective connection.}
	\label{tab:qualitative_examples}
\end{table*}

\textbf{Analysis.} In this example, the speaker expresses frustration through tense prosody and
emphatic stress on “hate,” resulting in high gold scores across the vocal
dimensions (VW=2, PG=2, PA=2). However, the textual content remains
self-focused (“I hate being late”) and does not attempt to interpret or explore
the other speaker’s experience, leading to low textual empathy scores
(ER=1, IT=0, EX=0).

Model predictions show mixed performance on the vocal dimensions.
Perceived genuineness and prosodic attunement are frequently predicted
correctly, while vocal warmth is less consistent across models.

In contrast, textual dimensions are systematically overestimated.
Nearly all models assign high scores to Emotional Reaction, Interpretation,
and Exploration, despite the absence of these strategies in the utterance.
No model correctly predicts the gold values for Interpretation or Exploration.

This example illustrates a common tendency for models to infer additional
empathic engagement from a short expressive utterance, even when the
text itself does not contain explicit empathic strategies.

\subsection{Example 2: Anno-MI}
\label{sec:case_example2}

\textbf{Analysis.}
The therapist's response is delivered in a soft voice with a rising pitch on
“kind of,” producing a reflective conversational tone. The prosody therefore
receives a high gold score (PA=2), while the overall warmth and genuineness
remain moderate (VW=1, PG=1).

Textually, the utterance paraphrases the client's situation (“keeping your
options open”), which supports a score of Interpretation=1, but it does not
explicitly express emotional reaction or encourage further elaboration
(ER=0, EX=0).

Most models assign higher scores to Emotional Reaction and Exploration,
suggesting that reflective paraphrases are frequently interpreted as stronger
empathic engagement than the annotation guidelines specify. Music-Flamingo and GPT-4o correctly identify the absence of emotional reaction
(ER=0), while most other models assign higher ER scores.

\subsection{Example 3: MESC}
\label{sec:case_example3}

\textbf{Analysis.}
This response is delivered as a question with a rising pitch contour
(“You wanna write everybody's story for them?”). The tone conveys engagement
with the topic but relatively limited warmth, which corresponds to moderate
vocal scores in the gold annotation (VW=1, PG=2, PA=1).

Textually, the utterance challenges the idea under discussion rather than
responding to an emotional experience. As a result, the gold annotation assigns
Interpretation=1 while Emotional Reaction and Exploration remain at 0.

Most models assign substantially higher scores to Emotional Reaction
and Exploration than the gold annotation specifies. Only Music-Flamingo
correctly predicts ER=0, while no model correctly predicts Exploration=0.
This pattern suggests that questions engaging with an idea may be
interpreted by models as stronger empathic responses than intended by
the annotation criteria.

\subsection{Synthesis of Observed Patterns}

The three examples reveal several consistent tendencies in model predictions
across different conversational settings.

\begin{itemize}
	
	\item \textbf{Systematic overestimation of textual empathy.}
	Across all three cases, models frequently assign higher scores to textual
	dimensions than the gold annotations specify. In Example~1, every model
	over-predicts both Interpretation and Exploration for a short self-focused
	utterance. A similar pattern appears in Example~3, where Exploration is
	overestimated for a question that engages with an idea rather than the
	speaker's emotional experience.
	
	\item \textbf{Robust recognition of prosodic engagement.}
	Prosodic attunement (PA) is often predicted correctly across models,
	particularly in Examples~1 and~2 where the vocal delivery is clearly
	expressive or reflective. However, other vocal dimensions such as warmth
	show greater variability, suggesting that models capture general
	prosodic engagement more reliably than nuanced vocal affect.
	
	\item \textbf{Challenges separating conversational engagement from empathy.}
	Responses that actively engage with the topic—such as reflective
	paraphrases in Example~2 or rhetorical questions in Example~3—are
	frequently interpreted as stronger empathic responses than intended
	by the annotation guidelines. This leads to inflated scores on Emotional
	Reaction or Exploration even when these strategies are absent.
	
\end{itemize}

Together, these cases illustrate how conversational style and vocal
delivery can influence model judgments across multiple empathy
dimensions. They also highlight the importance of evaluating vocal
and textual components separately, as the two modalities may convey
different aspects of empathic behavior.

\section{Reasoning-Aligned Evaluation Framework (Exploratory)}
\label{app:calibrator}

Large Audio Language Models (LALMs) can be sensitive to prompt formatting and instruction-following variations, sometimes producing outputs that deviate from the required response format \cite{yang-etal-2025-towards-holistic}. In subjective tasks such as empathy evaluation, these inconsistencies make it difficult to directly recover a model's intended ordinal judgment from its textual response.

\paragraph{Exploratory Prompt and Context Sensitivity Analysis}
Here we report the effect of different prompt designs effects on LALMs. We only chooses models that can handle long instruction and can produce formatted response. Models include Qwen-2.5-Omni, Qwen-3-Omni-Flash and Gemini-2.5-Pro. GPT-4o-Audio-Preview is excluded due to occasional error of "I cant listen to audio so i can not provide help". Under this settings we instruct models to score all dimensions in a single output instead of separately to save computational cost. Since this ablation contains multiturn and few shot and long speaker audio as extra context, long instruction following ability is a must, which motivate our decision of using combine prompt for this ablation. From table ~\ref{tab:modality-results-acc}, ~\ref{tab:speaker-results-acc},~\ref{tab:turn-results-acc} we observe no strong differences in results across different condition, this is expected because our task focus on listener response evaluation that rely little on context understanding.

\paragraph{Instruction-Following Limitations.}
We also report results across 3 prompt condition(Output every dimension at once, output each dimension separately, reason first before output score). All evaluated models occasionally fail to produce the required score+rationale format, generating only scores, only rationales, or malformed responses (Table~\ref{tab:dimension-results-sample}), while output every dimension at once works for the selected models, they still has occasional failure and output null value, overall only output each dimension separately can ensure high validity output, we also observe that these two condition has small difference in most dimensions but has significant variation in emotional reaction for Qwen-series~\ref{tab:prompt-results-acc}.  Phi-4-Multimodal shows the highest recoverability rate (90.2\%), while other models exhibit more frequent formatting inconsistencies (e.g., Qwen-2.5-Omni: 16.1\%). Prior work addresses such issues by using multiple prompt variants \cite{wang-etal-2025-audiobench}; instead, we apply calibration to normalize outputs.

This calibration step substantially increases the number of usable samples by recovering predictions that would otherwise be discarded. Importantly, as shown in Table~\ref{tab:calibration_exact} and Table~\ref{tab:calibration_oneoff}, calibration does not materially change performance trends across models or empathy dimensions. Rather, it acts as a normalization step that preserves model behavior while improving evaluation coverage. 

\begin{table*}[ht]
	\centering
	\small
	\setlength{\tabcolsep}{4.8pt}
	\begin{tabular}{lcccccccccccc}
		\hline
		& \multicolumn{6}{c}{\textbf{Speech-Based Dimensions}} & \multicolumn{6}{c}{\textbf{Text-Based Dimensions}} \\
		\cline{2-13}
		
		\textbf{Model} 
		& \multicolumn{2}{c}{Vocal Warmth} 
		& \multicolumn{2}{c}{Genuineness} 
		& \multicolumn{2}{c}{Prosody}
		& \multicolumn{2}{c}{Emotional} 
		& \multicolumn{2}{c}{Interpretation} 
		& \multicolumn{2}{c}{Exploration} \\
		
		& Exact & $\pm$1 & Exact & $\pm$1 & Exact & $\pm$1 
		& Exact & $\pm$1 & Exact & $\pm$1 & Exact & $\pm$1 \\
		
		\hline

		Qwen2.5(Audio)
		& 0.227 & 0.748
		& 0.257 & 0.515
		& 0.227 & 0.727
		& 0.612 & 0.952
		& 0.467 & 0.817
		& 0.511 & 0.825 \\
		
		Qwen2.5(Audio+Text)
		& 0.476 & 0.945
		& 0.732 & 0.940
		& 0.497 & 0.937
		& 0.092 & 0.319
		& 0.358 & 0.573
		& 0.316 & 0.916 \\
		
		Qwen3(Audio)
		& 0.071& 0.534
		& 0.068 & 0.248
		& 0.090 & 0.524
		& 0.812 & 0.947
		& 0.547 & 0.663
		& 0.566 & 0.789 \\
		
		Qwen3(Audio+Text)
		& 0.544& 0.973
		& 0.643 & 0.944
		& 0.522 & 0.963
		& 0.128 & 0.592
		& 0.367 & 0.733
		& 0.524 & 0.901 \\

		Gemini(Audio)
		& 0.501  & 0.959
		& 0.681 & 0.917
		& 0.501 & 0.944
		& 0.370 & 0.847
		& 0.358 & 0.832
		& 0.560 & 0.869 \\
		
		Gemini(Audio+Text)
		& 0.584  & 0.978
		& 0.732 & 0.959
		& 0.560 & 0.961
		& 0.423 & 0.854
		& 0.465 & 0.803
		& 0.683 & 0.890 \\
		
		\hline
	\end{tabular}
	
	\caption{Dimension-wise accuracy across six empathy dimensions and different listener ablation.
		Dimensions are grouped into speech-level (Vocal Warmth, Perceived Genuineness, Prosodic Attunement) and text-level dimensions (Exploration, Interpretation, Emotional Reaction).
		Abbreviations: Qwen3 = Qwen-3-Omni-Flash; Qwen2.5 = Qwen-2.5-Omni; Gemini=Gemini-2.5-Pro; Genuineness=Perceived Genuineness; Prosody=Prosodic Attunement}
	\label{tab:modality-results-acc}
\end{table*}

\begin{table*}[ht]
	\centering
	\small
	\setlength{\tabcolsep}{4.8pt}
	\begin{tabular}{lcccccccccccc}
		\hline
		& \multicolumn{6}{c}{\textbf{Speech-Based Dimensions}} & \multicolumn{6}{c}{\textbf{Text-Based Dimensions}} \\
		\cline{2-13}
		
		\textbf{Model} 
		& \multicolumn{2}{c}{Vocal Warmth} 
		& \multicolumn{2}{c}{Genuineness} 
		& \multicolumn{2}{c}{Prosody}
		& \multicolumn{2}{c}{Emotional} 
		& \multicolumn{2}{c}{Interpretation} 
		& \multicolumn{2}{c}{Exploration} \\
		
		& Exact & $\pm$1 & Exact & $\pm$1 & Exact & $\pm$1 
		& Exact & $\pm$1 & Exact & $\pm$1 & Exact & $\pm$1 \\
		
		\hline
		
		Qwen3(None)
		& 0.532& 0.976
		& 0.653 & 0.942
		& 0.532 & 0.963
		& 0.180 & 0.750
		& 0.366 & 0.755
		& 0.520 & 0.888 \\	
		
		Qwen3(Text)
		& 0.544& 0.973
		& 0.643 & 0.944
		& 0.522 & 0.963
		& 0.128 & 0.592
		& 0.367 & 0.733
		& 0.524 & 0.901 \\	
		
		Qwen3(Audio)
		& 0.511& 0.971
		& 0.649 & 0.929
		& 0.518 & 0.960
		& 0.159 & 0.732
		& 0.402 & 0.759
		& 0.500 & 0.880 \\
		
		Qwen3(Audio+Text)
		& 0.582 & 0.990
		& 0.702 & 0.949
		& 0.543 & 0.961
		& 0.157 & 0.748
		& 0.416 & 0.819
		& 0.543 & 0.883 \\

		Qwen2.5(None)
		& 0.490& 0.936
		& 0.745 & 0.936
		& 0.493 & 0.921
		& 0.069 & 0.260
		& 0.347 & 0.517
		& 0.323 & 0.907 \\	
		Qwen2.5(Text)
		& 0.477& 0.939
		& 0.647 & 0.909
		& 0.466 & 0.918
		& 0.121 & 0.455
		& 0.320 & 0.656
		& 0.438 & 0.934 \\	
		
		Qwen2.5(Audio)
		& 0.521& 0.972
		& 0.741 & 0.932
		& 0.518 & 0.962
		& 0.096 & 0.500
		& 0.357 & 0.705
		& 0.416 & 0.900 \\
		
		Qwen2.5(Audio+Text)
		& 0.579 & 0.979
		& 0.699 & 0.944
		& 0.581 & 0.938
		& 0.105 & 0.545
		& 0.397 & 0.786
		& 0.479 & 0.917 \\
		
		Gemini(None)
		& 0.615 & 0.902
		& 0.767 & 0.954
		& 0.586 & 0.964
		& 0.372 & 0.839
		& 0.414 & 0.752
		& 0.689 & 0.925 \\
		
		Gemini(Text)
		& 0.422 & 0.878
		& 0.222 & 0.767
		& 0.289 & 0.811
		& 0.422 & 0.844
		& 0.333 & 0.856
		& 0.889 & 1 \\		
		
		Gemini(Audio)
		& 0.623  & 0.981
		& 0.754 & 0.961
		& 0.563 & 0.978
		& 0.345 & 0.842
		& 0.429 & 0.767
		& 0.653 & 0.903 \\
		
		Gemini(Audio+Text)
		& 0.614 & 0.979
		& 0.757 & 0.963
		& 0.578 & 0.968
		& 0.412 & 0.876
		& 0.468 & 0.782
		& 0.648 & 0.884 \\
		
		\hline
	\end{tabular}
	
	\caption{Dimension-wise accuracy across six empathy dimensions and different speaker content.
		Dimensions are grouped into speech-level (Vocal Warmth, Perceived Genuineness, Prosodic Attunement) and text-level dimensions (Exploration, Interpretation, Emotional Reaction).
		Abbreviations:  Qwen3 = Qwen-3-Omni-Flash; Qwen2.5 = Qwen-2.5-Omni; Gemini=Gemini-2.5-Pro; Genuineness=Perceived Genuineness; Prosody=Prosodic Attunement}
	\label{tab:speaker-results-acc}
\end{table*}

\begin{table*}[ht]
	\centering
	\small
	\setlength{\tabcolsep}{4.8pt}
	\begin{tabular}{lcccccccccccc}
		\hline
		& \multicolumn{6}{c}{\textbf{Speech-Based Dimensions}} & \multicolumn{6}{c}{\textbf{Text-Based Dimensions}} \\
		\cline{2-13}
		
		\textbf{Model} 
		& \multicolumn{2}{c}{Vocal Warmth} 
		& \multicolumn{2}{c}{Genuineness} 
		& \multicolumn{2}{c}{Prosody}
		& \multicolumn{2}{c}{Emotional} 
		& \multicolumn{2}{c}{Interpretation} 
		& \multicolumn{2}{c}{Exploration} \\
		
		& Exact & $\pm$1 & Exact & $\pm$1 & Exact & $\pm$1 
		& Exact & $\pm$1 & Exact & $\pm$1 & Exact & $\pm$1 \\
		
		\hline

		Qwen2.5(Singleturn)
		& 0.476 & 0.945
		& 0.732 & 0.940
		& 0.497 & 0.937
		& 0.092 & 0.319
		& 0.358 & 0.573
		& 0.316 & 0.916 \\
		
		Qwen2.5(Multiturn)
		& 0.493 & 0.942
		& 0.706 & 0.932
		& 0.503 & 0.926
		& 0.090 & 0.346
		& 0.352 & 0.567
		& 0.288 & 0.745 \\
		
		Qwen3(Singleturn)
		& 0.544& 0.973
		& 0.643 & 0.944
		& 0.522 & 0.963
		& 0.128 & 0.592
		& 0.367 & 0.733
		& 0.524 & 0.901 \\
		
		Qwen3(Multiturn)
		& 0.581& 0.973
		& 0.674 & 0.939
		& 0.552 & 0.966
		& 0.164 & 0.662
		& 0.397 & 0.711
		& 0.506 & 0.911 \\
		
		Gemini(Singleturn)
		& 0.584  & 0.978
		& 0.732 & 0.959
		& 0.560 & 0.961
		& 0.423 & 0.854
		& 0.465 & 0.803
		& 0.683 & 0.890 \\
		
		Gemini(Multiturn)
		& 0.567 & 0.973
		& 0.762 & 0.954
		& 0.526 & 0.951
		& 0.327 & 0.831
		& 0.428 & 0.717
		& 0.675 & 0.893 \\

		\hline
	\end{tabular}
	
	\caption{Dimension-wise accuracy across six empathy dimensions and different conversation turn ablation.
		Dimensions are grouped into speech-level (Vocal Warmth, Perceived Genuineness, Prosodic Attunement) and text-level dimensions (Exploration, Interpretation, Emotional Reaction).
		Abbreviations:  Qwen3 = Qwen-3-Omni-Flash; Qwen2.5 = Qwen-2.5-Omni; Gemini=Gemini-2.5-Pro; Genuineness=Perceived Genuineness; Prosody=Prosodic Attunement}
	\label{tab:turn-results-acc}
\end{table*}

\begin{table*}[ht]
	\centering
	\small
	\setlength{\tabcolsep}{4.8pt}
	\begin{tabular}{lcccccccccccc}
		\hline
		& \multicolumn{6}{c}{\textbf{Speech-Based Dimensions}} & \multicolumn{6}{c}{\textbf{Text-Based Dimensions}} \\
		\cline{2-13}
		
		\textbf{Model} 
		& \multicolumn{2}{c}{Vocal Warmth} 
		& \multicolumn{2}{c}{Genuineness} 
		& \multicolumn{2}{c}{Prosody}
		& \multicolumn{2}{c}{Emotional} 
		& \multicolumn{2}{c}{Interpretation} 
		& \multicolumn{2}{c}{Exploration} \\
		
		& Exact & $\pm$1 & Exact & $\pm$1 & Exact & $\pm$1 
		& Exact & $\pm$1 & Exact & $\pm$1 & Exact & $\pm$1 \\
		
		\hline

		Qwen2.5(Combined)
		& 0.476 & 0.945
		& 0.732 & 0.940
		& 0.497 & 0.937
		& 0.092 & 0.319
		& 0.358 & 0.573
		& 0.316 & 0.916 \\
		
		Qwen2.5(Separate)
		& 0.456 & 0.920
		& 0.505 & 0.809
		& 0.473 & 0.915
		& 0.349 & 0.816
		& 0.447 & 0.779
		& 0.553 & 0.930 \\
		
		Qwen3(Combined)
		& 0.544& 0.973
		& 0.643 & 0.944
		& 0.522 & 0.963
		& 0.128 & 0.592
		& 0.367 & 0.733
		& 0.524 & 0.901 \\
		
		Qwen3(Separated)
		& 0.414& 0.912
		& 0.635 & 0.902
		& 0.436 & 0.919
		& 0.343 & 0.752
		& 0.329 & 0.750
		& 0.338 & 0.813  \\

		\hline
	\end{tabular}
	\caption{Dimension-wise accuracy across six empathy dimensions across two prompting methods.
		Dimensions are grouped into speech-level (Vocal Warmth, Perceived Genuineness, Prosodic Attunement) and text-level dimensions (Exploration, Interpretation, Emotional Reaction).
		Abbreviations: Qwen3 = Qwen-3-Omni-Flash; Qwen2.5 = Qwen-2.5-Omni; Gemini=Gemini-2.5-Pro; Genuineness=Perceived Genuineness; Prosody=Prosodic Attunement}
	\label{tab:prompt-results-acc}
\end{table*}

\begin{figure*}[b]
	\centering
	\small
	\includegraphics[width=\linewidth]{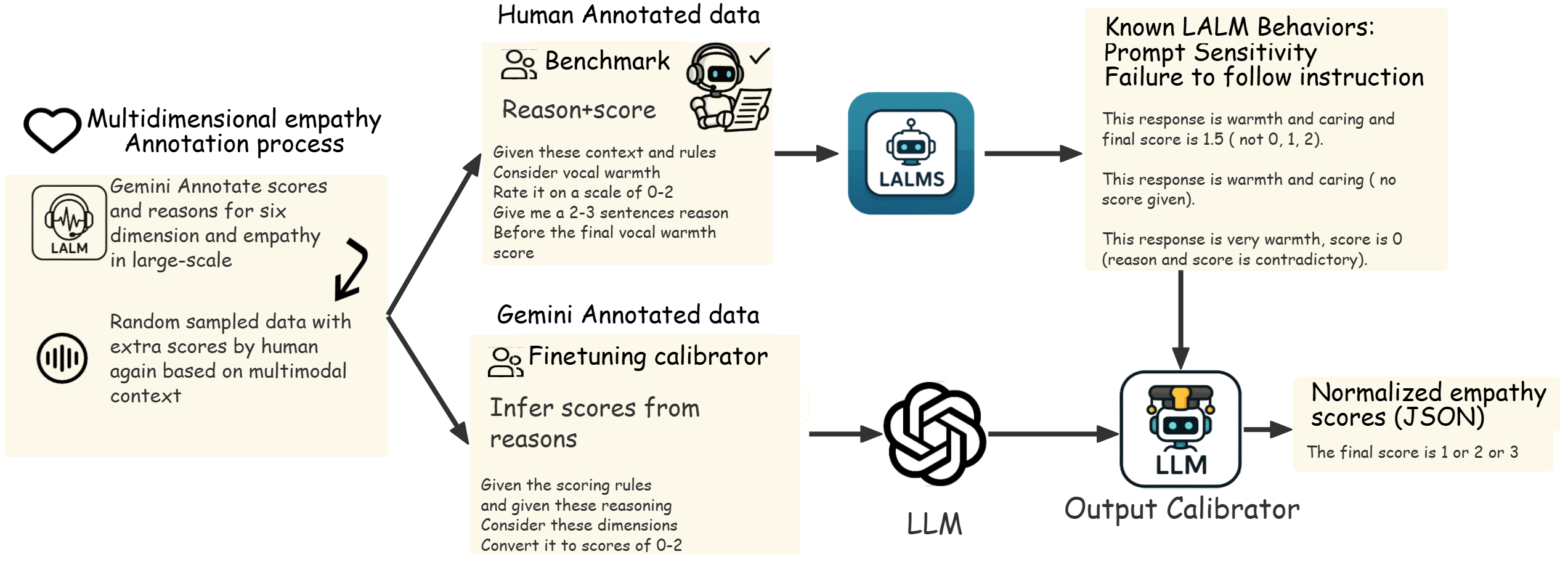}
	\caption{Overview of the multidimensional empathy annotation and reasoning-aligned evaluation pipeline. Large-scale silver annotations are generated by Gemini-2.5-Pro with scores and rationales, while a human-annotated subset forms a gold dataset. A calibrator model is fine-tuned to infer empathy scores from rationales, enabling normalization and correction of LALM outputs that exhibit prompt sensitivity or instruction-following errors.}
	\label{fig:pipeline}
\end{figure*}

To study this issue, we explore a reasoning-aligned evaluation framework that attempts to recover structured scores from model outputs through a two-stage process (Figure~\ref{fig:pipeline}). This framework is presented as an exploratory analysis and is not used for the primary evaluation reported in the main paper, where results are computed directly from normalized model outputs. Instead, it examines how model reasoning could be aligned with structured scoring in future multimodal evaluation.

The framework consists of two sequential stages: output normalization and calibration.

First, we perform output normalization and recoverability analysis to extract any directly recoverable numeric signal independent of accompanying rationales. Let \( s_i^{(k)} \) denote the raw output for empathy dimension \( k \) on instance \( i \). We define a deterministic normalization function \(\mathcal{N}_{\mathrm{raw}}: \mathcal{S} \rightarrow \{0,1,2,\mathrm{NaN}\}\) that operates as follows. Here, $\mathrm{NaN}$ denotes an unrecoverable output, corresponding to cases where no unique ordinal score can be deterministically extracted from the model response. For discrete inputs where \( s_i^{(k)} \in \{0,1,2\} \), we preserve the value: \(\mathcal{N}_{\mathrm{raw}}(s_i^{(k)}) = s_i^{(k)}\). For continuous numeric inputs, we discretize using fixed thresholds: 
\[
\mathcal{N}_{\mathrm{raw}}(s_i^{(k)}) = \mathbf{1}(s_i^{(k)} \ge 0) + \mathbf{1}(s_i^{(k)} \ge 1.5),
\]
where \( \mathbf{1}(\cdot) \) is the indicator function, and values greater than 2 are clipped to 2. For textual inputs, we search for numeric tokens in \( \{0,1,2\} \): if exactly one such token \( n \) is found, we set \(\mathcal{N}_{\mathrm{raw}}(s_i^{(k)}) = n\); otherwise, \(\mathcal{N}_{\mathrm{raw}}(s_i^{(k)}) = \mathrm{NaN}\).

The proportion of non-NaN outputs after this step defines the recoverability rate, which measures basic instruction-following success. Importantly, this normalized score is used only for recoverability analysis, not for final performance evaluation.

\paragraph{Calibration}
To enable consistent comparison across models, we fine-tune Mistral-7B-Instruct-v0.3 \cite{jiang2023mistral7b} as a calibration model that converts model reasoning into structured empathy scores. Similar to approaches that train LLMs as judges with reasoning alignment \cite{chiang-etal-2025-tract}, we adopt a training-based method rather than relying on API-based evaluators \cite{yang-etal-2024-air}. This allows learning domain-specific mappings between reasoning patterns and ordinal scores while ensuring full evaluation reproducibility.

We define a calibration function:
\[
\mathcal{C}_{\theta}(s_i^{(k)}) = f_{\theta}(t_i^{(k)}) \in \{0,1,2\},
\]
where \( t_i^{(k)} \) denotes the textual content of \( s_i^{(k)} \), and \( f_{\theta} \) is a fine-tuned Mistral-7B-Instruct-v0.3 \cite{jiang2023mistral7b} that maps from a model's full textual output (including any scores or rationales) to a coherent ordinal score. We train \( f_{\theta} \) on 5,436 silver-standard samples (annotated by Gemini-2.5-Pro), achieving more than 95\% accuracy on a held-out validation set, confirming its reliability in recovering intended judgments. Training uses default model hyperparameters.

\paragraph{Models Reasoning qualitative analysis.}
The qualitative examples(~\ref{tab:qual_reasoning}) suggest that stronger LALMs produce more dimension-sensitive and contextually grounded rationales compared to weaker models, which frequently rely on surface-level acoustic descriptions. However, several strong models still exhibited upward calibration bias, assigning highly positive empathy scores even when their own explanations described only moderate warmth or expressiveness. These observations are consistent with our quantitative findings on partial relational sensitivity alongside persistent score inflation.
\begin{table*}[htbp]
	\centering
	\small
	\begin{tabular}{p{2.2cm} p{2cm} p{\dimexpr\textwidth-4.2cm-6\tabcolsep\relax}}
		\hline
		\textbf{Model} & \textbf{Dimension} & \textbf{Generated Rationale} \\
		\hline
		
		Audio Flamingo & Prosodic Attunement &
		``The speaker’s prosody is very monotone, robotic, and awkward, with a very slow pace and unnatural phrasing. The delivery lacks any expressive inflection, making it sound like a textbook reading rather than a natural conversation.'' \\
		
		\hline
		
		Qwen3-Omni & Vocal Warmth &
		``The listener's tone is light and amused, with a soft, conversational quality that suggests genuine engagement. Their vocal warmth is warm and soothing, conveying empathy and shared amusement without being overly effusive.'' \\
		
		\hline
		
		Qwen-Audio & Perceived Genuineness &
		``The speaker's voice is perceived as genuine. The delivery seems spontaneous and earnest, reflecting a heartfelt and sincere expression of fear and surprise. There's no evidence of sarcasm, mocking, or performative speech.'' \\
		
		\hline
		
		Qwen2.5-Omni & Prosodic Attunement &
		``The speaker's prosody is characterized by a natural yet slightly hesitant pace, with moderate vocal expressiveness that conveys reassurance mixed with concern.'' Despite this restrained characterization, the model assigned the maximum score of 2. \\
		
		\hline
	\end{tabular}
	\caption{Representative free-form rationales generated by different LALMs for speech-based empathy dimensions. Weaker models often focused on surface acoustic properties (e.g., monotonicity or robotic delivery), while stronger models produced more relational and context-sensitive explanations. However, stronger models also occasionally exhibited calibration inflation by assigning maximal empathy scores despite relatively moderate qualitative descriptions.}
	\label{tab:qual_reasoning}
\end{table*}

\begin{table*}[ht]
	\centering
	\small
	\begin{tabular}{lccccccc}
		\hline
		& \multicolumn{3}{c}{\textbf{Speech Dimensions}} & \multicolumn{3}{c}{\textbf{Text Dimensions}} &
		\multicolumn{1}{c}{\textbf{Sample}} \\
		\hline
		\textbf{Model} & \textbf{Warmth} & \textbf{Genuine.} & \textbf{Attune.} & \textbf{Exploration} & \textbf{Interpret.} & \textbf{Emotion} & \textbf{Min} \\
		\hline
		
		Qwen-3-Omni-Flash & 171& 296 & 318  & 338 & 366&326 &171\\
		Qwen-2.5-Omni & 305 &  347 & 315 & 372 & 375 &61&61\\
		Qwen-2-Audio-Instruct & 155 & 331 & 345 & 359 & 313 &367&155\\
		Audio-Flamingo-3 &355 & 358 & 121  & 354 &360 & 363&121\\
		Music-Flamingo &378 & 378 & 378  & 378 &378 & 378&378\\
		Phi-4-Multimodal & 342 & 353 & 339 & 376 & 379 & 379 &342\\
		GPT-4o-Audio-Preview & 298 & 301  & 302 &304 & 304&304& 298\\
		\hline
	\end{tabular}
	\caption{Number of recoverable evaluation samples per model and empathy dimension on a 379 gold subset.
		Counts reflect successful extraction of dimension-level scores under the standardized prompt format.
		The \textit{Min} column reports the minimum number of recoverable samples across dimensions for each model.}
	
	\label{tab:dimension-results-sample}
\end{table*}
\begin{table*}[t]
	\centering
	\small
	\begin{tabular}{lccccc}
		\hline
		Dimension & Phi-4 & Qwen2.5 & Qwen3 & Qwen2-Audio & Flamingo \\
		\hline
		Vocal Warmth 
		& 0.515 $\rightarrow$ 0.515 
		& 0.279 $\rightarrow$ 0.338 
		& 0.281 $\rightarrow$ 0.266 
		& 0.234 $\rightarrow$ 0.237 
		& 0.225 $\rightarrow$ 0.243 \\
		
		Perceived Genuineness 
		& 0.480 $\rightarrow$ 0.398 
		& 0.569 $\rightarrow$ 0.575 
		& 0.490 $\rightarrow$ 0.567 
		& 0.548 $\rightarrow$ 0.551 
		& 0.402 $\rightarrow$ 0.264 \\
		
		Prosodic Attunement 
		& 0.156 $\rightarrow$ 0.158 
		& 0.197 $\rightarrow$ 0.211 
		& 0.174 $\rightarrow$ 0.158 
		& 0.154 $\rightarrow$ 0.174 
		& 0.587 $\rightarrow$ 0.338 \\
		
		Emotional Reaction 
		& 0.187 $\rightarrow$ 0.288 
		& 0.137 $\rightarrow$ 0.158 
		& 0.147 $\rightarrow$ 0.187 
		& 0.161 $\rightarrow$ 0.145 
		& 0.140 $\rightarrow$ 0.164 \\
		
		Exploration 
		& 0.053 $\rightarrow$ 0.058 
		& 0.191 $\rightarrow$ 0.190 
		& 0.228 $\rightarrow$ 0.222 
		& 0.043 $\rightarrow$ 0.042 
		& 0.037 $\rightarrow$ 0.079 \\
		
		Interpretation 
		& 0.153 $\rightarrow$ 0.164 
		& 0.115 $\rightarrow$ 0.127 
		& 0.123 $\rightarrow$ 0.134 
		& 0.148 $\rightarrow$ 0.137 
		& 0.119 $\rightarrow$ 0.172 \\
		
		\hline
	\end{tabular}
	\caption{Exact accuracy before and after calibration (shown as before $\rightarrow$ after). Calibration slightly adjusts model predictions but does not substantially alter the relative performance trends across dimensions. In particular, perceived genuineness and vocal warmth remain the strongest dimensions, while exploration and interpretation remain consistently difficult for all models. Model abbreviations:  GPT-4o = GPT-4o-Audio-Preview; Flamingo = Audio-Flamingo-3; Qwen3 = Qwen-3-Omni-Flash; Qwen2.5 = Qwen-2.5-Omni; Qwen2-Audio = Qwen-2-Audio-Instruct; Phi-4 = Phi-4-Multimodal. Genuineness=Perceived Genuineness}
	\label{tab:calibration_exact}
\end{table*}

\begin{table*}[t]
	\centering
	\small
	\begin{tabular}{lccccc}
		\hline
		Dimension & Phi-4 & Qwen2.5 & Qwen3 & Qwen2-Audio & Flamingo \\
		\hline
		Vocal Warmth 
		& 0.918 $\rightarrow$ 0.910 
		& 0.836 $\rightarrow$ 0.860 
		& 0.784 $\rightarrow$ 0.850 
		& 0.827 $\rightarrow$ 0.826 
		& 0.825 $\rightarrow$ 0.826 \\
		
		Perceived Genuineness 
		& 0.930 $\rightarrow$ 0.844 
		& 0.957 $\rightarrow$ 0.955 
		& 0.933 $\rightarrow$ 0.950 
		& 0.939 $\rightarrow$ 0.950 
		& 0.966 $\rightarrow$ 0.649 \\
		
		Prosodic Attunement 
		& 0.876 $\rightarrow$ 0.865 
		& 0.886 $\rightarrow$ 0.897 
		& 0.854 $\rightarrow$ 0.868 
		& 0.868 $\rightarrow$ 0.873 
		& 0.992 $\rightarrow$ 0.882 \\
		
		Emotional Reaction 
		& 0.707 $\rightarrow$ 0.710 
		& 0.403 $\rightarrow$ 0.420 
		& 0.497 $\rightarrow$ 0.525 
		& 0.435 $\rightarrow$ 0.451 
		& 0.377 $\rightarrow$ 0.397 \\
		
		Exploration 
		& 0.521 $\rightarrow$ 0.522 
		& 0.644 $\rightarrow$ 0.646 
		& 0.645 $\rightarrow$ 0.644 
		& 0.508 $\rightarrow$ 0.512 
		& 0.511 $\rightarrow$ 0.541 \\
		
		Interpretation 
		& 0.728 $\rightarrow$ 0.728 
		& 0.279 $\rightarrow$ 0.298 
		& 0.303 $\rightarrow$ 0.340 
		& 0.499 $\rightarrow$ 0.491 
		& 0.294 $\rightarrow$ 0.324 \\
		
		\hline
	\end{tabular}
	\caption{One-off accuracy before and after calibration. Similar to exact accuracy, calibration does not substantially change the overall trend: models remain consistently close to the human ratings within one scale point, while the relative difficulty ordering of the six empathy dimensions remains largely unchanged. Model abbreviations:  GPT-4o = GPT-4o-Audio-Preview; Flamingo = Audio-Flamingo-3; Qwen3 = Qwen-3-Omni-Flash; Qwen2.5 = Qwen-2.5-Omni; Qwen2-Audio = Qwen-2-Audio-Instruct; Phi-4 = Phi-4-Multimodal. Genuineness=Perceived Genuineness}
	\label{tab:calibration_oneoff}
\end{table*}

\begin{table*}[t]
	\centering
	\small
	
	\resizebox{\textwidth}{!}{
		\begin{tabular}{llcc}
			\hline
			\textbf{Model} & \textbf{Dimension} & \textbf{Exact Accuracy} & \textbf{Within-1 Accuracy} \\
			\hline
			
			AudioFlamingo & Emotional Reaction & 72.8$_{[70.0,75.7]}$ & 91.6$_{[89.7,93.4]}$ \\
			& Exploration & 52.1$_{[49.0,55.2]}$ & 81.3$_{[78.9,83.7]}$ \\
			& Interpretation & 53.3$_{[50.0,56.4]}$ & 67.2$_{[64.5,70.2]}$ \\
			& Perceived Genuineness & 56.9$_{[53.8,60.1]}$ & 86.3$_{[84.1,88.7]}$ \\
			& Prosodic Attunement & 41.1$_{[37.7,44.2]}$ & 87.6$_{[85.4,89.8]}$ \\
			& Vocal Warmth & 36.3$_{[33.2,39.2]}$ & 88.1$_{[86.0,90.1]}$ \\
			\hline
			
			GPT4o & Emotional Reaction & 57.1$_{[53.7,60.1]}$ & 93.5$_{[91.9,94.9]}$ \\
			& Exploration & 38.7$_{[35.6,41.8]}$ & 80.0$_{[77.4,82.5]}$ \\
			& Interpretation & 39.2$_{[36.2,42.1]}$ & 72.1$_{[69.3,74.8]}$ \\
			& Perceived Genuineness & 51.3$_{[48.3,54.4]}$ & 95.0$_{[93.6,96.2]}$ \\
			& Prosodic Attunement & 38.9$_{[35.9,42.1]}$ & 91.0$_{[89.2,92.8]}$ \\
			& Vocal Warmth & 46.3$_{[43.2,49.4]}$ & 93.5$_{[92.0,95.0]}$ \\
			\hline
			
			MusicFlamingo & Emotional Reaction & 73.7$_{[70.8,76.5]}$ & 95.8$_{[94.3,97.1]}$ \\
			& Exploration & 69.9$_{[66.9,72.9]}$ & 96.0$_{[94.7,97.2]}$ \\
			& Interpretation & 70.8$_{[67.9,73.8]}$ & 92.2$_{[90.5,93.9]}$ \\
			& Perceived Genuineness & 27.4$_{[24.6,30.3]}$ & 81.9$_{[79.4,84.2]}$ \\
			& Prosodic Attunement & 82.1$_{[79.7,84.6]}$ & 99.0$_{[98.3,99.5]}$ \\
			& Vocal Warmth & 24.8$_{[22.1,27.5]}$ & 77.0$_{[74.4,79.7]}$ \\
			\hline
			
			Qwen2.5 & Emotional Reaction & 33.6$_{[30.5,36.6]}$ & 81.4$_{[79.0,83.8]}$ \\
			& Exploration & 49.8$_{[46.7,53.0]}$ & 86.7$_{[84.5,88.7]}$ \\
			& Interpretation & 44.6$_{[41.3,47.7]}$ & 77.5$_{[74.8,80.1]}$ \\
			& Perceived Genuineness & 53.0$_{[49.9,56.0]}$ & 95.2$_{[93.8,96.5]}$ \\
			& Prosodic Attunement & 30.3$_{[27.3,33.2]}$ & 84.2$_{[81.9,86.4]}$ \\
			& Vocal Warmth & 62.8$_{[59.8,65.9]}$ & 95.5$_{[94.1,96.8]}$ \\
			\hline
			
			Qwen2-Audio & Emotional Reaction & 22.1$_{[19.4,24.7]}$ & 98.9$_{[98.2,99.5]}$ \\
			& Exploration & 20.2$_{[17.7,22.8]}$ & 98.4$_{[97.5,99.1]}$ \\
			& Interpretation & 17.2$_{[14.8,19.6]}$ & 98.3$_{[97.4,99.0]}$ \\
			& Perceived Genuineness & 0.9$_{[0.3,1.5]}$ & 99.9$_{[99.7,100.0]}$ \\
			& Prosodic Attunement & 1.1$_{[0.4,1.9]}$ & 99.0$_{[98.4,99.6]}$ \\
			& Vocal Warmth & 0.3$_{[0.0,0.7]}$ & 99.8$_{[99.5,100.0]}$ \\
			\hline
			
			Qwen3.0 & Emotional Reaction & 50.5$_{[47.3,53.7]}$ & 86.0$_{[83.8,88.2]}$ \\
			& Exploration & 49.7$_{[46.6,52.8]}$ & 81.6$_{[79.2,84.1]}$ \\
			& Interpretation & 42.3$_{[39.1,45.4]}$ & 68.6$_{[65.7,71.5]}$ \\
			& Perceived Genuineness & 47.0$_{[43.8,50.1]}$ & 89.7$_{[87.7,91.5]}$ \\
			& Prosodic Attunement & 39.4$_{[36.4,42.5]}$ & 88.7$_{[86.6,90.7]}$ \\
			& Vocal Warmth & 53.8$_{[50.6,56.9]}$ & 89.9$_{[87.9,91.7]}$ \\
			\hline
			Gemini-2.5-Pro & Emotional Reaction
			& 87.3$_{[85.4,89.2]}$
			& 98.4$_{[97.6,99.2]}$ \\
			
			& Exploration
			& 87.5$_{[85.4,89.5]}$
			& 98.2$_{[97.4,99.0]}$ \\
			
			& Interpretation
			& 83.7$_{[81.4,85.9]}$
			& 94.7$_{[93.4,96.0]}$ \\
			
			& Perceived Genuineness
			& 80.0$_{[77.9,82.5]}$
			& 98.5$_{[97.8,99.2]}$ \\
			
			& Prosodic Attunement
			& 75.5$_{[73.0,78.1]}$
			& 97.1$_{[96.0,98.1]}$ \\
			
			& Vocal Warmth
			& 79.3$_{[76.9,81.8]}$
			& 98.4$_{[97.6,99.1]}$ \\
			\hline
			
		\end{tabular}
		
	}
	\caption{
		Exact Accuracy and Within-1 Accuracy on the full evaluation set using majority-vote labels. Values in brackets denote 95\% bootstrap confidence intervals estimated from 1000 resamples.
	}
	\label{tab:main_results}
\end{table*}

\begin{figure*}[htbp]
	\centering
    \small
	\includegraphics[width=1\linewidth]{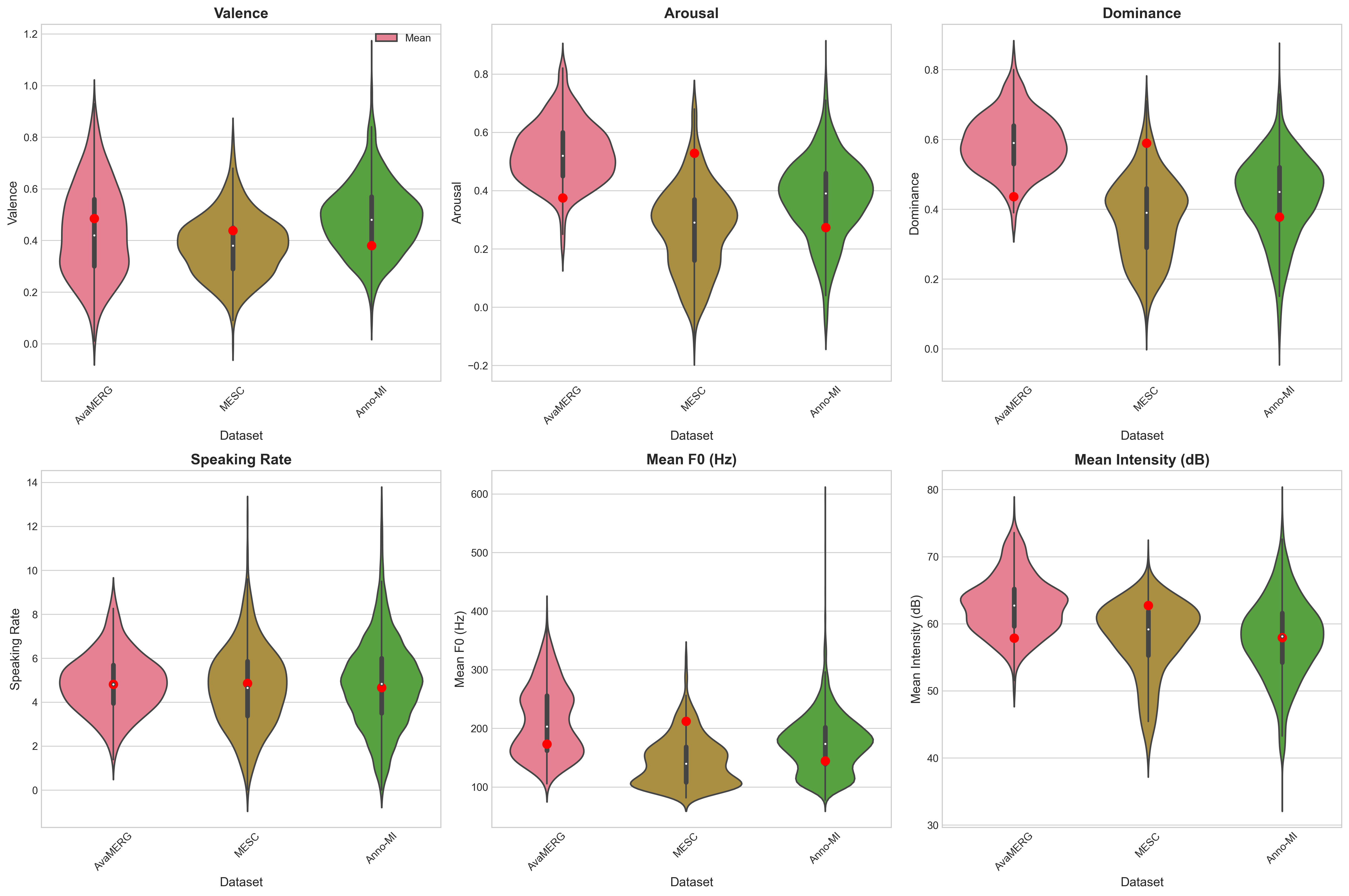}
	\caption{Distribution of acoustic features across human-annotated vocal empathy scores (0–2) on the a portion of the gold evaluation set ($n=379$). Violin plots illustrate how prosodic properties such as pitch variability, intensity, and speaking rate vary with perceived Vocal Warmth, Perceived Genuineness, and Prosodic Attunement. Observable distributional shifts across score levels indicate that the annotated vocal empathy dimensions correspond to measurable acoustic patterns rather than arbitrary labels.}
	\label{fig:violinplots}
\end{figure*}

\end{document}